%% file: main_arxiv_new.tex
\documentclass[10pt]{article}
\usepackage{synophsis_arxiv}

\input{math_commands.tex}

\usepackage{amsmath}
\usepackage{amssymb}
\usepackage{booktabs}
\usepackage{graphicx}
\graphicspath{{figures/}}

\usepackage{multirow}
\usepackage{placeins}

\usepackage{hyperref}
\hypersetup{colorlinks=true,linkcolor=synlink,citecolor=synlink,urlcolor=synlink,
  pdftitle={SynOphsis: Unified Ophthalmic Image and Volume Generation Across Modalities and Dimensions}}
\usepackage{url}
\newcommand{\ulnum}[1]{\setbox0\hbox{#1}\leavevmode\rlap{\vrule width\wd0 height -0.55pt depth 0.95pt}\box0}
\let\mathunderline\underline
\renewcommand{\underline}[1]{\ifmmode\mathunderline{#1}\else\ulnum{#1}\fi}
\newcommand{\cmark}{\textcolor{green!60!black}{\(\checkmark\)}}
\newcommand{\nmark}{/}

\synlogorow{%
  \synlogo{21pt}{logos/uw}\hspace{30pt}%
  \synlogo{15pt}{logos/microsoft}\hspace{30pt}%
  \synlogo{17pt}{logos/recursion}\hspace{30pt}%
  \synlogo{14pt}{logos/washu}}

\begin{document}
\addtocontents{toc}{\protect\setcounter{tocdepth}{-1}}

\begin{synhead}
\syntitle{\synbrand: Unified Ophthalmic Image and Volume\\ Generation Across Modalities and Dimensions}
\synauthors{%
Yuekai Xu\textsuperscript{1,*}, Zixuan Liu\textsuperscript{1,*,\textdagger}, Aaron Honjaya\textsuperscript{1},
Yue Wu\textsuperscript{2}, Linda Shapiro\textsuperscript{1}, Naoto Usuyama\textsuperscript{3},
Sheng Zhang\textsuperscript{3},\\ Guanghui Qin\textsuperscript{4}, Tristan Naumann\textsuperscript{3},
Aaron Lee\textsuperscript{5}, Hoifung Poon\textsuperscript{4}, Sheng Wang\textsuperscript{1,\textdagger}}
\synaffiliations{%
\textsuperscript{1}Paul G.\ Allen School of Computer Science \& Engineering, University of Washington\\
\textsuperscript{2}Department of Ophthalmology, University of Washington \quad \textsuperscript{3}Microsoft \quad
\textsuperscript{4}Recursion \quad \textsuperscript{5}Washington University in St.\ Louis}
\input{sections_arxiv/abstract}
\synlinks{%
\synlink[synlink]{\faGlobe}{Project Page}{https://zucksliu.github.io/SynOphsis-page/}
\synlink{\faGithub}{Code}{https://github.com/ZucksLiu/SynOphsis}
\synlink{\raisebox{-0.14em}{\includegraphics[height=0.92em]{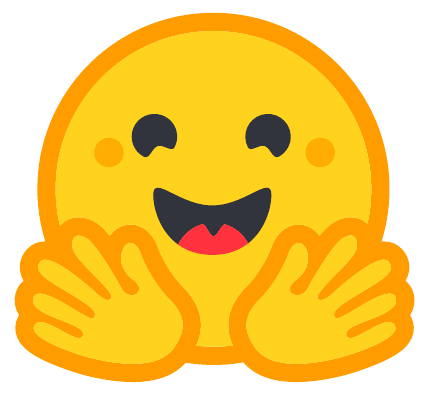}}}{Demo}{https://huggingface.co/spaces/zucksliu/SynOphsis}}
\end{synhead}
\makeatletter
\begingroup\renewcommand\thefootnote{}\let\@footnotetext\H@@footnotetext\footnotetext{\textsuperscript{*}Equal contribution.
\textsuperscript{\textdagger}Corresponding authors. Contact: \texttt{\{yuekai,zucksliu,swang\}@cs.washington.edu}}\endgroup
\makeatother

\input{sections_arxiv/introduction}
\input{sections_arxiv/related_work}
\input{sections_arxiv/method}
\input{sections_arxiv/experiments}
\input{sections_arxiv/results}
\input{sections_arxiv/conclusion}

\bibliography{references}
\bibliographystyle{unsrtnat}

\newpage
\appendix
\synappendixcontents
\newpage
\input{sections_arxiv/appendix}
\input{sections_arxiv/statements}

\end{document}

%% file: math_commands.tex
\usepackage{amsmath,amsfonts,bm}

\def\eqref#1{equation~\ref{#1}}

\def\1{\bm{1}}

\DeclareMathAlphabet{\mathsfit}{\encodingdefault}{\sfdefault}{m}{sl}
\SetMathAlphabet{\mathsfit}{bold}{\encodingdefault}{\sfdefault}{bx}{n}

%% file: sections_arxiv/abstract.tex
\begin{abstract}
An ophthalmic examination records several 2D modalities, an OCT volume and the en-face image registered to it.
Clinicians often read several of these images together.
However, existing generative models handle one modality or dimensionality at a time, and none generates a volume together with its en-face image.
We present SynOphsis, a unified ophthalmic generative model built on a joint token space for 2D images and 3D volumes.
Shape-specific patch embedders place the latents of one frozen autoencoder on a common token grid, so a single stochastic-interpolant transformer denoises a volume and its en-face image as one self-attention sequence.
Conditioning is thus a mask over this sequence, so any subset of the images can condition the others.
One checkpoint therefore covers eleven 2D modalities, three volume protocols, completion from sparse observations, and generation conditioned on a paired image, modality and device, and we show text conditioning qualitatively.
In contrast, each conditioning baseline carries a module built only for one task family.
On the tasks these baselines support, SynOphsis keeps their volumetric reconstruction accuracy, and joint tokenization adds under $0.01\%$ of the parameters.
Our SiT-based 3D-aware architecture also improves volume generation, and given the same observed B-scans, SynOphsis exceeds the retrained 3D latent diffusion baseline by $3.39$~dB PSNR on average.
On held-out internal OCT volumes, SynOphsis lowers FVD from that baseline's $56.2$ to $32.9$, near the real-data floor of $29.5$.
A volume and en-face image that SynOphsis generates together show the same eye, matching through their vessels with AUROC $0.896$, against $0.973$ for acquired pairs.
A disease classifier trained only on SynOphsis volumes matches one trained on as many acquired volumes in five of six evaluations.
Adding SynOphsis volumes raises the classifier's internal AUROC from about $0.59$ to $0.76$--$0.83$ when acquired volumes are scarce.
\end{abstract}

%% file: sections_arxiv/introduction.tex
\section{Introduction}

A single ophthalmic examination often images one eye with several modalities.
Color fundus photography, autofluorescence, angiography, and infrared reflectance each record a 2D projection of the retina.
Optical coherence tomography (OCT) records a 3D volume as a stack of cross-sectional B-scans, under a thin protocol with tens of B-scans, a thick one with hundreds, or as OCT angiography (OCTA).
Each volume usually has a registered en-face image, its device and field of view, and a free-text clinical description.
The clinical question and the available instruments decide which modalities accompany the volume, and clinical assessment often reads several of these images together.
A generative model can augment scarce data~\citep{pakdelmoez2024controllablestylegan,wang2025minim} or complete a sparsely sampled acquisition~\citep{devente2024enface}, but an examination usually needs these modalities generated together.
A diagnostic model that reads a volume with its en-face image~\citep{liu2024octcube,chang2026ophmae} needs synthetic pairs that show the same retina.

However, existing ophthalmic generative models handle one modality or one dimensionality at a time.
Fundus photographs~\citep{go2023fundusdiffusion,ning2025retinalogos}, OCT B-scans~\citep{wu2024octddpm}, and OCT volumes~\citep{huang2024caldm} each have their own generative models, and so does each translation between two modalities~\citep{tavakkoli2020fundus2angio,shi2023cfp2fa,chen2024cfp2icga,badhon2025oct2octa,liu2025fundus2oct}.
Most of these models are conditioned on a segmentation mask or a disease grade of the generated image~\citep{go2023fundusdiffusion,wu2024octddpm,pakdelmoez2024controllablestylegan}.
Covering an examination this way takes one model per modality and one per translation direction, and the models share no representation.
As a result, each new modality needs a new model, and paired generation across modalities is out of reach.
For example, an OCT scanner records a volume and its en-face image in one acquisition, yet none of these models generates the two together.
This leaves consistent generation across modalities and dimensionalities as an open challenge.

\begin{figure}[t]
    \centering
    \includegraphics[width=0.92\linewidth]{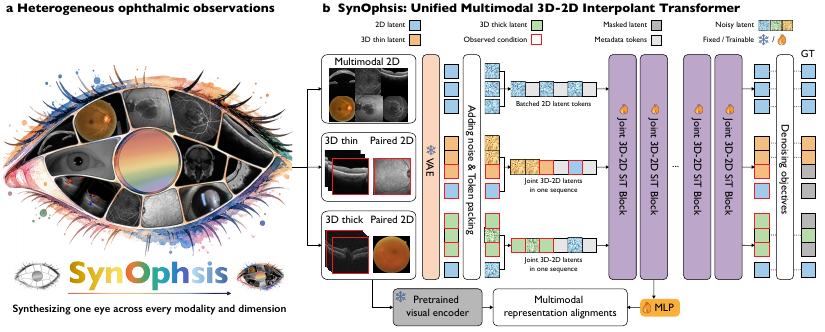}
    \caption{\textbf{Unified generation across the modalities and dimensions of one eye.}
    \textbf{(a)}~One eye, observed through eleven 2D modalities, thin and thick OCT volumes, OCTA volumes, and free-text and device metadata.
    Existing models each cover one modality or dimensionality.
    \textbf{(b)}~SynOphsis covers all of them with one backbone.
    A frozen VAE encodes every input, and shape-specific patch embedders place the latents on a common token grid.
    The paired en-face tokens follow the volume tokens in the same sequence, so one stack of SiT blocks denoises this joint sequence in every task.}
    \label{fig:overview}
\end{figure}

We therefore build SynOphsis to explore how one model can cover an examination (Figure~\ref{fig:overview}).
The key idea of SynOphsis is a joint token space in which one model learns a shared representation of 2D images and 3D volumes.
A frozen autoencoder maps every modality into one latent space, and shape-specific patch embedders place 2D images, thin volumes and thick volumes on one token grid.
A volume's en-face image is then written into the \emph{same} self-attention sequence as the volume.
Thus, inputs of different dimensionality become sequences that differ only in length and in their 2D or 3D type embeddings.
A single Scalable Interpolant Transformer (SiT)~\citep{ma2024sit} learns to denoise every such sequence, so a volume and its en-face image are generated together along one trajectory.
Because every input is part of this sequence, conditioning becomes a mask over its latent values, and any subset of them can flexibly serve as the condition for the others.
In contrast, existing conditional generators add a dedicated module for each kind of input, such as a ControlNet branch~\citep{zhang2023addingconditionalcontroltexttoimage} or cross-attention to an encoded image~\citep{rombach2022highresolution}.
Changing the given images changes only the mask, so other work can build on SynOphsis as a base model.

\begin{table}[t]
\caption{Generation modes of each method.
The first two rows give each mode's input and output.
SynOphsis supports all seven modes with one backbone. $^{\dagger}$Our 3D SiT with a task-specific module.}
\label{tab:generation-capabilities}
\centering
{\scriptsize
\setlength{\tabcolsep}{3pt}
\renewcommand{\arraystretch}{0.9}
\begin{tabular}{@{}lcccccccc@{}}
\toprule
Method & 2D & 3D & Sparse 3D & 2D$\to$3D & Sparse 3D $+$ 2D & 3D$\to$2D & Paired & One backbone \\
\midrule
\textit{Given} & -- & -- & B-scans & en-face & B-scans $+$ en-face & B-scans & -- & \\
\textit{Generated} & 2D image & volume & volume & volume & volume & en-face & both & \\
\midrule
2D LDM & \cmark & \nmark & \nmark & \nmark & \nmark & \cmark & \nmark & \nmark \\
3D LDM & \nmark & \cmark & \cmark & \cmark & \nmark & \nmark & \nmark & \nmark \\
SiT-B Ctrl$^{\dagger}$ & \nmark & \cmark & \cmark & \nmark & \nmark & \nmark & \nmark & \nmark \\
SiT-B Inpaint$^{\dagger}$ & \nmark & \cmark & \cmark & \cmark & \cmark & \nmark & \nmark & \nmark \\
\textbf{SynOphsis} & \cmark & \cmark & \cmark & \cmark & \cmark & \cmark & \cmark & \cmark \\
\bottomrule
\end{tabular}
}
\end{table}

\begin{figure}[t]
    \centering
    \includegraphics[width=0.91\linewidth]{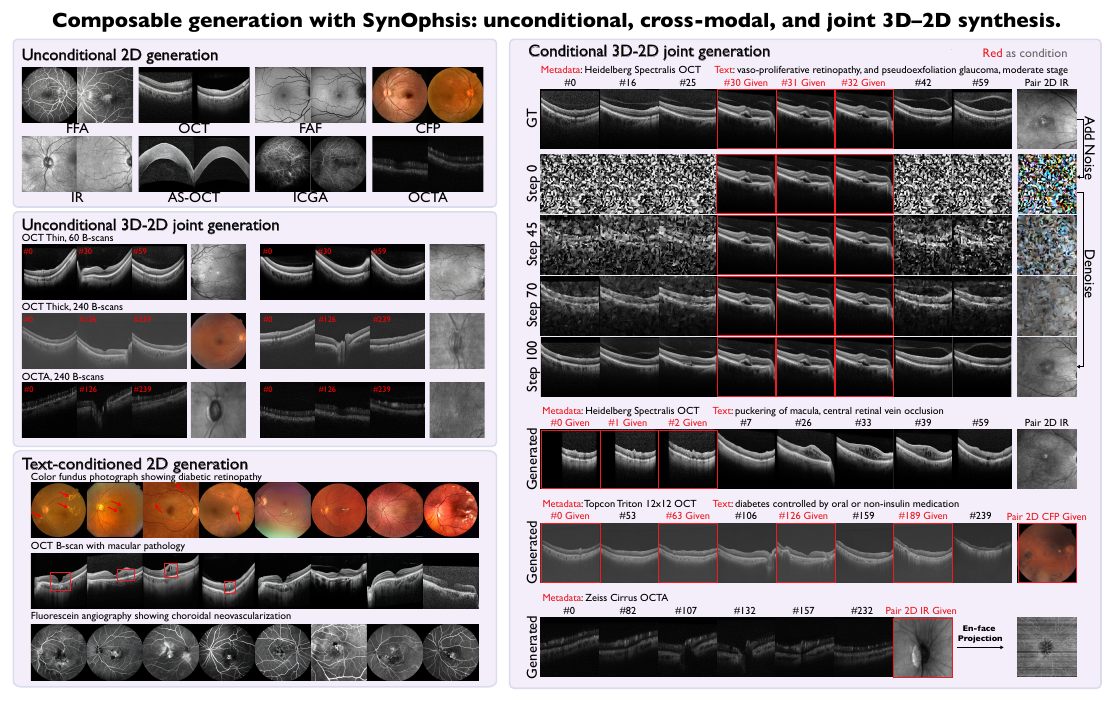}
    \caption{\textbf{Generation modes of one SynOphsis model.}
    Every panel comes from the same SynOphsis model under a different conditioning pattern, with no task-specific head or fine-tuning.
    \textbf{Unconditional 2D:} eight modalities.
    \textbf{Unconditional joint 3D--2D:} a volume and its paired en-face image generated together, for thin and thick OCT and for OCTA.
    \textbf{Text-conditioned 2D:} from a clinical description alone.
    \textbf{Conditional joint 3D--2D:} the given inputs (\textcolor{red}{red}) are a few B-scans, the en-face image or both, with device and text metadata, and the model generates the rest.
    The upper block shows the sampling trajectory, and the lower rows vary the device and the given inputs.}
    \label{fig:capabilities}
\end{figure}

As a result, seven generation modes follow from this one interface.
Without a task-specific head, the same weights unconditionally generate eleven 2D modalities, sample a thin or thick volume together with its en-face image, complete a volume and its en-face image from a few B-scans, and generate 2D images from clinical text alone (Figure~\ref{fig:capabilities}).
No published method covers more than three of these modes (Table~\ref{tab:generation-capabilities}), so each mode has its own baselines.
New combinations of given and generated images use the same tokens and masking, so SynOphsis can also be fine-tuned for new tasks, such as generation between 2D modalities (Appendix~\ref{sec:app_cross2d}).
In summary, we make three contributions:
\begin{itemize}
\item \textbf{Unified ophthalmic generation as masked completion.}
We present SynOphsis, a unified generative model that casts multimodal generation as masked completion over a shared token sequence, in which the observations differ in modality, dimensionality and acquisition geometry.
Because available modalities vary from eye to eye, any subset of them can be the condition or the target without changing the model, so one model serves many applications.
\item \textbf{Joint 3D--2D tokenization on a 3D-aware interpolant transformer.}
We extend the interpolant transformer from 2D images to thin and thick OCT volumes on one token grid, train it with one multimodal, multidimensional recipe, and place a volume and its en-face image in one self-attention sequence.
The pair is thus sampled along one trajectory, or either one is generated from the other, and the joint tokens add only $0.002\%$ of XL's parameters.
A pair generated together by SynOphsis-XL shows the same eye, matching through its vessels with AUROC $0.896$ on $178$ held-out eyes, against $0.973$ for acquired pairs.
\item \textbf{Evaluation from image fidelity to clinical utility.}
Unconditionally, SynOphsis-XL leads the latent diffusion baselines in 25 of 28 benchmark-by-feature-space cells and lowers held-out internal FVD from the 3D LDM's $56.2$ to $32.9$.
On the tasks task-specific variants support, SynOphsis-B matches their reconstruction accuracy and, given the same B-scans, exceeds the 3D LDM by $3.39$~dB PSNR on average.
For a disease classifier, SynOphsis-XL volumes alone match as many acquired ones in five of six evaluations, while 3D LDM volumes match $5$ to $25$ per class.
With five acquired volumes per class, SynOphsis-XL volumes raise macro AUROC by $0.18$--$0.25$ internally and $0.30$--$0.39$ externally.
\end{itemize}

%% file: sections_arxiv/related_work.tex
\section{Related Work}
\label{sec:related_work}

\textbf{Ophthalmic image generation.}
Existing ophthalmic generative models are organized by modality.
In 2D, most models condition on information derived from the image being generated, such as a vessel mask, a layer map, a severity grade, a caption or the gradient of a disease classifier~\citep{go2023fundusdiffusion,ning2025retinalogos,pakdelmoez2024controllablestylegan,wu2024octddpm,ilanchezian2023counterfactuals}.
Two recent models extend 2D generation beyond a single modality.
EyeDiff~\citep{chen2026eyediff} fine-tunes a text-conditioned natural-image latent diffusion model on $42{,}048$ images from fourteen ophthalmic modalities, and a retinal video model generates the angiographic sequence from one fundus photograph~\citep{zhang2026ffavideo}.
Both work only in 2D.
SynOphsis trains on a similar range of 2D modalities with $4.75$ million images (Appendix~\ref{sec:app_data}), aligns to an encoder pretrained on ophthalmic data, and also generates OCT volumes.
In 3D, CA-LDM~\citep{huang2024caldm} is the closest work and generates high-resolution OCT volumes by cascaded latent diffusion on a non-holistic autoencoder extended from Medical Diffusion.
CA-LDM releases no weights and was trained on a different corpus, so we compare against Medical Diffusion retrained on our data (Appendix~\ref{sec:app_related}).
Neither of the two generates the en-face image acquired with the volume.
A separate line of work translates one acquired modality into another~\citep{tavakkoli2020fundus2angio,shi2023cfp2fa,chen2024cfp2icga}, for example a fundus photograph into a fluorescein or indocyanine green angiogram (Appendix~\ref{sec:app_related}).
Each of these models fixes its input and output before training, so it serves only the task it was trained for.

\textbf{Joint generation in medical imaging.}
Across medical imaging, generative models already cover several modalities or produce several outputs at once.
MedM2G generates CT, MRI and X-ray within one model~\citep{zhan2024medm2g}, and MINIM spans OCT, fundus photography, chest X-ray and chest CT from text~\citep{wang2025minim}.
MedSyn~\citep{xu2024medsyn} samples a CT volume with its anatomical structure volumes, a slice-based latent diffusion model samples multimodal brain MRI with its multi-label masks~\citep{kebaili2025multimodalmri}, and DualDiT samples an OCT B-scan with its layer mask from one concatenated latent~\citep{garciatorres2026dualdit}.
In all three, every output lies on the grid of one scan, as an annotation or another contrast, so the outputs can share one representation.
An OCT volume and its en-face image, by contrast, differ in dimensionality and geometry.

\textbf{Cross-dimensional generation.}
Generation across 2D and 3D has so far been explored only in a few single-task settings.
Make-A-Volume~\citep{zhu2023makeavolume} inserts volumetric layers into a trained 2D slice-wise model for cross-modality brain MRI and adapts it to one volume shape.
\Citet{devente2024enface} are the closest to our setting and condition a 3D diffusion model on the en-face image to \emph{upsample} an OCT volume.
Other diffusion models generate a volume from a color fundus photograph~\citep{liu2025fundus2oct,liu2025aptos3doct}, which is acquired separately from the volume.
In both cases the 2D image is given, and none of these models generates the volume and the 2D image together.
The work of de Vente et al. is direct prior art for our task of completing a sparse volume with its en-face image.
No implementation is released, so we compare against our own cross-attention variant (Appendix~\ref{sec:app_related}).
In analysis, OCTCube-M~\citep{liu2024octcube} and OphMAE~\citep{chang2026ophmae} represent a volume jointly with its en-face image and benefit from doing so.
In generation, to our knowledge, no published model samples an OCT volume and its en-face image along a single trajectory.

\textbf{Volumetric diffusion backbones and conditioning.}
Volumetric medical generation is built mostly on latent diffusion~\citep{rombach2022highresolution}.
Medical Diffusion~\citep{khader2023medicaldiffusion} applies it to several volumetric modalities and is our 3D baseline.
SiT~\citep{ma2024sit} combines the DiT backbone~\citep{peebles2023dit} with the continuous-time transport of stochastic interpolants~\citep{albergo2023interpolants} and flow matching~\citep{lipman2023flowmatching}.
ControlNet~\citep{zhang2023addingconditionalcontroltexttoimage} attaches a control branch to a frozen backbone, and SparseCtrl~\citep{guo2023sparsectrl} applies one to sparse temporal conditioning.
No such module exists for a volumetric SiT, so we implement a SparseCtrl-style control branch and cross-attention to the en-face image on our backbone.

\textbf{Representation alignment and domain-specific encoders.}
REPA~\citep{yu2024repa} showed that aligning intermediate activations of a diffusion transformer to a frozen self-supervised encoder such as DINOv2~\citep{oquab2024dinov2} accelerates training.
In a specialized domain the encoder matters more, and ophthalmology has its own encoders.
RETFound~\citep{zhou2023retfound} and FLAIR~\citep{silvarodriguez2025flair} are pretrained on retinal and fundus images, MIRAGE~\citep{morano2025mirage} on OCT with scanning laser ophthalmoscopy, and OCTCube-M~\citep{liu2024octcube} is the only one of these that represents a whole volume.
We follow REPA and align to a DINOv3~\citep{simeoni2025dinov3} encoder pretrained on ophthalmic data, and extend the alignment to volume tokens.

%% file: sections_arxiv/method.tex
\section{SynOphsis: Masked Completion over Joint 3D--2D Tokens}
\label{sec:method}

\begin{figure}[t]
    \centering
    \includegraphics[width=0.85\linewidth]{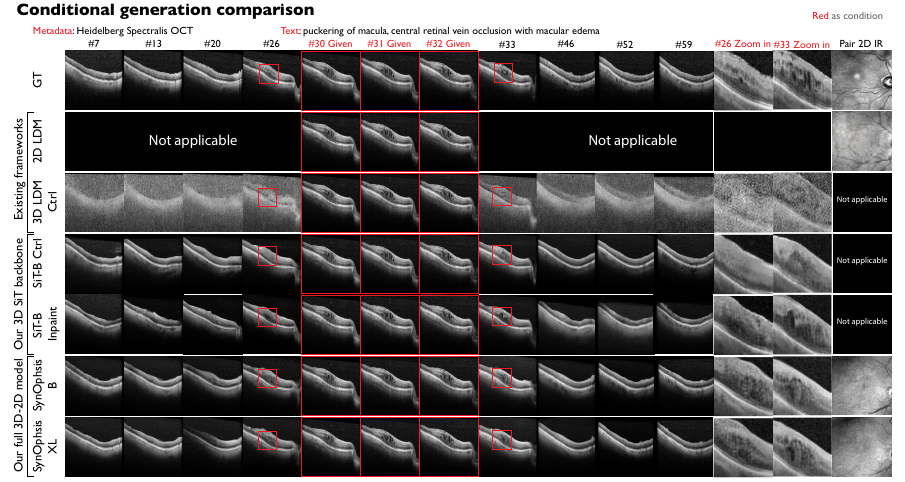}
    \caption{\textbf{Conditional generation from one observed latent slice.}
    A thin OCT volume with macular puckering and central retinal vein occlusion (Heidelberg Spectralis, $7.5\times8.9$~mm, 60 B-scans).
    B-scans \#30 to \#32 (one latent slice, red) are given, and each method generates the rest.
    The next two columns magnify \#26 and \#33, and the last shows each method's paired infrared image.
    Rows are grouped by provenance, and \emph{Not applicable} marks an output a method cannot generate.}
    \label{fig:qual_cond}
\end{figure}

\subsection{\texorpdfstring{A 3D-Aware SiT on a Shared Token Grid}{A 3D-Aware SiT on a Shared Token Grid}}

SynOphsis models an examination with one generative framework that covers every modality and dimensionality.
Every sample is encoded into a latent, turned into 2D, 3D or paired 3D--2D tokens, and denoised by a shared SiT~\citep{ma2024sit} (Figure~\ref{fig:overview}b).
Shape-specific patch embedders map images and thin and thick volumes onto one token grid, so this 3D-aware SiT serves all three shapes and sees volumetric structure from its first layer.
Because the sequence admits tokens of different dimensionality, a volume and its paired en-face image occupy the \emph{same} self-attention sequence, with no encoder between them.
In joint generation the two are therefore sampled along one trajectory.

\textbf{Interpolant formulation.}
Let \(z_0\) be the latent of a sample \(x\).
For \(t\in[0,1]\) with signal and noise coefficients \(\alpha_t,\sigma_t\) and \(\epsilon\sim\mathcal{N}(0,I)\), we take \(z_t=\alpha_t z_0+\sigma_t\epsilon\) and, following SiT, train \(f_\theta\) to predict the velocity target \(u_t=\dot{\alpha}_t z_0+\dot{\sigma}_t\epsilon\); the linear path used throughout gives \(\alpha_t=1-t\), \(\sigma_t=t\) and \(u_t=\epsilon-z_0\).
With \(\mathcal{T}(\cdot)\) our joint tokenization, \(\gamma(t,y)\) an adaptive vector formed from the diffusion time and structured metadata \(y\), and \(c\) an optional text context, the prediction is
\begin{equation}
\hat{u}_\theta = f_\theta(\mathcal{T}(\bar z_t), \gamma(t,y), c),
\end{equation}
where \(\bar z_t=z_t\) in unconditional generation.
Conditioning enters as a mask on the latent values of the same sequence.
For a binary mask \(m\), one for observed elements and zero for generated ones,
\begin{equation}
\tilde{z}_t = m \odot z_0 + (1-m) \odot z_t,
\end{equation}
so that \(\bar z_t=\tilde z_t\).
Observed tokens stay clean and visible to attention, and the loss covers only the generated tokens, so conditioning on any subset of images is one choice of \(m\) with the same weights.

Thin and thick volumes are standardized to 60 and 240 B-scans, and branch-specific patch sizes along the B-scan axis place both on the same grid of $20\times16\times16$ tokens.
A 2D image uses the same $16\times16$ spatial grid, so all shapes share positional embeddings and the backbone.
Masks act on whole latent slices of three B-scans each.
Each branch adds positional and type embeddings to a patch embedding.
A paired en-face image \(p\) shares the 2D patch embedder \(E_{2D}\) and carries two more embeddings, \(e^{pair}_{m_p}\) for its modality and \(e^{obs}_{o_p}\) for whether it is given, so its token at patch \(\rho\) is
\begin{equation}
X^{p}_{\rho} = E_{2D}(z^p)_{\rho} + \pi^{sp}_{\rho} + e^{type}_{2D} + e^{pair}_{m_p} + e^{obs}_{o_p},
\label{eq:paired-token}
\end{equation}
with \(\pi^{sp}_{\rho}\) the spatial positional embedding (Appendix~\ref{sec:app_method} gives the embeddings of every branch).

\subsection{Joint Tokens and Masked Conditioning}

All tokens pass through one SiT backbone with adaLN-Zero blocks, and time and metadata enter through additive conditioning \(\gamma(t,y)=e_t(t)+e_y(y)\).
Our \(e_y\) extends SiT's class embedding to discrete ophthalmic labels and continuous acquisition metadata, and text enters through an optional cross-attention branch.
For a volume and its en-face image, the backbone receives the joint sequence
\begin{equation}
X^{\mathrm{joint}}=[X^{3D,\tau};X^{p}],
\qquad \tau\in\{\mathrm{thin},\mathrm{thick}\}.
\label{eq:joint-token-sequence}
\end{equation}
Both portions keep their positional embeddings, and self-attention updates them together at every layer, so the backbone treats the volume and its en-face image as one sample.
In the joint generators of Section~\ref{sec:related_work}, all outputs lie on the grid of one scan.
Here the volume and the en-face image differ in dimensionality, and the shared grid with the type embeddings brings them into one sequence.
At the output we split the sequence again, and a 3D head predicts the velocity of the volume while the 2D head shared with 2D images predicts the velocity of the en-face image.
Joint tokenization adds three embedding tables, $0.002\%$ of the XL backbone (Appendix~\ref{sec:app_baselines}).

Every conditional task in this paper is one choice of \(m\), and the mask applies alike to 2D tokens, latent slices of a volume and paired en-face tokens.
Sparse completion observes a subset of latent slices, generation from the en-face image observes the en-face tokens, and joint generation observes neither.
One model therefore covers the whole task family, and switching tasks changes the mask and adds no module, because the en-face tokens are already part of the sequence (Appendix~\ref{sec:app_tasks}).

\subsection{Cross-Dimensional Alignment and Training Objective}

\input{tables/uncond_results}

\textbf{Cross-dimensional representation alignment.}
Following REPA~\citep{yu2024repa}, we align an intermediate SiT representation of the noisy latent with the features of the clean sample from a frozen ophthalmic DINOv3-Large encoder~\citep{simeoni2025dinov3}.
With \(s_i\) the normalized projection of this representation at patch \(i\) and \(q_i\) the normalized teacher feature under stop-gradient, the alignment term is the patchwise negative cosine similarity \(-\mathbb{E}[(1/N)\sum_i s_i^\top q_i]\).
For a volume, the 3D teacher applies the same architecture to each group of three consecutive B-scans and has its own weights.

We extend this alignment in two ways.
A \textbf{masked normalization} weights the patch average by a generated-token weight, so clean observed slices do not become alignment targets.
The \textbf{cross-dimensional term} averages the projected 3D tokens along each B-scan's depth into an en-face feature map, and aligns this map with the teacher's encoding of the paired image (Appendix~\ref{sec:app_method}).

\textbf{The objective.}
The primary term is the interpolant loss on generated tokens.
With \(r\) a validity mask for non-padded slices, \(a=r\odot(1-m)\) the generated mask, \(i\) the index and \(\delta>0\) a stabilizer,
\begin{equation}
\mathcal{L}_{diff}=\mathbb{E}_{t,\epsilon}\Big[\textstyle\sum_i a_i\lVert \hat u_{\theta,i}-u_{t,i}\rVert^2 \big/ \big(\sum_i a_i+\delta\big)\Big],
\end{equation}
over the branches a sample generates.
The objective adds the alignment terms,
\begin{equation}
\mathcal{L}
= \mathcal{L}_{diff}
+ \lambda_{same}\mathcal{L}_{rep}^{same}
+ \lambda_p\mathcal{L}_{rep}^{p}
+ \lambda_{cross}\mathcal{L}_{rep}^{3D \rightarrow 2D},
\end{equation}
where \(\mathcal{L}_{rep}^{same}\) averages the active 2D and 3D terms, each against its own teacher's encoding, and \(\mathcal{L}_{rep}^{p}\) aligns the tokens of the paired en-face image with the 2D teacher's encoding of that image.
All three coefficients are $0.5$, and \(\lambda_{cross}\) is inactive without a paired target (Appendices~\ref{sec:app_method} and~\ref{sec:app_impl}).

%% file: tables/uncond_results.tex
\begin{table}[t]
\centering
\caption{Unconditional generation; lower is better throughout. Each model has a
Standard row and a DINO row, the latter in our ophthalmic DINOv3-Large feature
space: FID for 2D, FVD for 3D. LDM is the 2D latent-diffusion baseline in the 2D
blocks and the 3D one in the 3D block. Table~\ref{tab:app_floor} gives the OCT floors from
two disjoint samples of real data. Bold is best in column, underline
second; $n{=}1000$ per non-OCT modality. Kermany-T and -H are the Kermany test and healthy
splits; OCTA-enf is OCTA en-face.
$^{\dagger}$These rows are our ablation, our extension of SiT to volumes with
the joint tokens removed; published SiT and REPA generate neither.}
\label{tab:uncond_results}
{\scriptsize
\setlength{\tabcolsep}{2.2pt}
\renewcommand{\arraystretch}{0.80}
\begin{tabular}{@{}llccccccc@{}}
\toprule
 & & \multicolumn{5}{c}{\textit{2D OCT: FID}} & \multicolumn{2}{c}{\textit{3D OCT: FVD}} \\
\cmidrule(lr){3-7}\cmidrule(l){8-9}
Model & Feature & OCTDL & OCTID & Kermany-T & Kermany-H & Internal OCT & AI-READI & Internal OCT 3D \\
\midrule
LDM & Standard & 119.6 & 125.7 & 103.2 & 167.4 & 66.8 & \textbf{51.0} & 56.2 \\
 & DINO & 12.99 & 12.15 & 7.87 & 14.38 & 4.17 & 6.46 & 7.65 \\
SiT-B$^{\dagger}$ & Standard & 104.3 & 116.9 & 78.8 & 126.5 & 57.4 & 59.6 & 36.0 \\
 & DINO & \textbf{11.04} & \textbf{9.55} & \underline{7.36} & \textbf{9.59} & 1.62 & 3.08 & 1.12 \\
\textbf{SynOphsis-B} & Standard & 94.1 & \textbf{101.5} & \underline{68.2} & \textbf{110.7} & 40.1 & 59.2 & 35.1 \\
 & DINO & 11.85 & \underline{10.15} & \textbf{7.24} & \underline{10.08} & \underline{1.37} & \textbf{1.76} & \textbf{1.07} \\
SiT-XL$^{\dagger}$ & Standard & \underline{86.2} & 121.5 & \textbf{67.3} & 115.7 & \underline{30.3} & \underline{51.7} & \underline{35.0} \\
 & DINO & 12.16 & 10.76 & 7.39 & 10.75 & \textbf{1.24} & \underline{2.32} & \underline{1.10} \\
\textbf{SynOphsis-XL} & Standard & \textbf{82.7} & \underline{116.6} & 73.1 & \underline{112.9} & \textbf{29.9} & 52.2 & \textbf{32.9} \\
 & DINO & \underline{11.55} & 13.10 & 7.43 & 10.44 & \textbf{1.24} & 2.53 & 1.12 \\
\midrule[0.08em]
 & & \multicolumn{7}{c}{\textit{2D non-OCT ophthalmic: FID}} \\
\cmidrule(l){3-9}
Model & Feature & CFP & FAF & FFA & ICGA & IR/SLO & OCTA & OCTA-enf \\
\midrule
LDM & Standard & 39.2 & 58.9 & 60.8 & 55.9 & 55.5 & 37.2 & 71.7 \\
 & DINO & 6.67 & 3.82 & 8.95 & 7.41 & 5.31 & 6.16 & \textbf{7.24} \\
SiT-B$^{\dagger}$ & Standard & 43.9 & 68.4 & 61.3 & 66.3 & 68.0 & 58.8 & 87.6 \\
 & DINO & 8.72 & 5.69 & 14.24 & 13.45 & 7.82 & 7.78 & 16.04 \\
\textbf{SynOphsis-B} & Standard & 35.2 & 75.2 & 67.7 & 81.8 & 91.2 & 59.9 & 105.9 \\
 & DINO & 7.21 & 4.07 & 11.37 & 11.21 & 5.63 & 7.04 & 17.18 \\
SiT-XL$^{\dagger}$ & Standard & \textbf{22.5} & \textbf{29.1} & \textbf{30.5} & \textbf{35.9} & \textbf{30.1} & \textbf{23.6} & \textbf{48.8} \\
 & DINO & \textbf{4.17} & \underline{2.09} & \textbf{4.90} & \underline{3.82} & \underline{2.39} & \textbf{4.40} & \underline{7.62} \\
\textbf{SynOphsis-XL} & Standard & \underline{22.9} & \underline{30.1} & \underline{30.9} & \underline{36.6} & \underline{30.3} & \underline{24.2} & \underline{55.2} \\
 & DINO & \underline{4.32} & \textbf{2.00} & \underline{4.98} & \textbf{3.69} & \textbf{2.16} & \underline{4.68} & 7.77 \\
\bottomrule
\end{tabular}
}
\end{table}

%% file: sections_arxiv/experiments.tex
\section{Experimental Setup}
\label{sec:experiments}

\textbf{Datasets.}
\label{sec:experiments_data}Our OCT volumes come from two sources.
AI-READI~\citep{aireadi2024rethinking,owsley2025crosssectional} contributes mainly thick volumes, and an \textbf{internal ophthalmology cohort}, collected retrospectively at the University of Washington, contributes mainly thin ones.
Volumes with a 2D image of the same eye from the same visit train joint 3D--2D generation.
Appendix~\ref{sec:app_data} gives the provenance, the ethics and data-use terms, and the modality composition.

\textbf{Latent space, teacher and training.}
\label{sec:experiments_training}We train every SiT-based model in the latent space of a frozen Stable Diffusion VAE~\citep{rombach2022highresolution} at $256\times256$, encoding each group of three neighboring B-scans as one latent slice (Appendix~\ref{sec:app_latent}).
The alignment teachers are ophthalmic DINOv3-Large encoders~\citep{simeoni2025dinov3}, one for 2D inputs and one that applies the same architecture to groups of B-scans.
SynOphsis-B and -XL share one multimodal, multidimensional training recipe (Appendix~\ref{sec:app_impl}).
Appendices~\ref{sec:app_dino} and~\ref{sec:app_eval} give the encoder's pretraining and the sampler.

\input{tables/cond_3d_v4}

\textbf{Baselines.}
\phantomsection\label{sec:experiments_baselines}We compare against two kinds of baseline.
\emph{External baselines} are existing generators retrained on our data.
They are a 2D ophthalmic latent diffusion model (LDM)~\citep{rombach2022highresolution} with a cross-attention conditional variant, and a 3D LDM built from the public code of Medical Diffusion~\citep{khader2023medicaldiffusion} with a ControlNet variant for observed slices and a cross-attention variant for the en-face image.
The 3D LDM represents non-cascaded volumetric latent diffusion, and the cascaded refinement of CA-LDM is outside our comparison (Appendices~\ref{sec:app_related} and~\ref{sec:app_baselines}).

\emph{Internal variants} keep our 3D-aware SiT and change only how conditioning enters.
The SiT-B and SiT-XL rows of Table~\ref{tab:uncond_results} are this backbone with the joint tokens removed, trained with the same data and recipe.
\textbf{SiT-B Ctrl} adds a 3D control branch whose output enters through zero-initialized residual projections, as in SparseCtrl~\citep{guo2023sparsectrl}, and \textbf{SiT-B Inpaint} keeps the observed latent slices clean and receives the DINOv3 features of the paired en-face image as cross-attention context.
Both are trained at B scale, and neither generates the en-face image.
Every method in Tables~\ref{tab:cond_results} and~\ref{tab:cond_2d_results} receives the same OCT cases, observation presets, clinical text and acquisition metadata, so differences between the rows come from the models alone.
\phantomsection\label{sec:experiments_floor}For every distributional metric, we also score two disjoint samples of held-out real data against each other.
The floor is the value that a generator matching the real distribution reaches on average at that sample size (Table~\ref{tab:app_floor}).

%% file: tables/cond_3d_v4.tex
\begin{table}[t]
\centering
\caption{Conditional generation, the generated volume. D-LPIPS is
$10^3\!\times$DINO-LPIPS, and higher PSNR and lower D-LPIPS are better, bold best
and underline second in column. $^{\dagger}$Our 3D SiT with a task-specific module.
A slash marks a mode a method cannot generate. SSIM is in Table~\ref{tab:app_cond_ssim}.}
\label{tab:cond_results}
\renewcommand{\arraystretch}{0.80}
{\scriptsize
\setlength{\tabcolsep}{2.0pt}
\renewcommand{\arraystretch}{0.80}
\begin{tabular}{@{}llccccccc@{\hspace{0.55em}}ccccccc@{}}
\toprule
 & & \multicolumn{7}{c}{\textit{Thin OCT}} & \multicolumn{7}{c}{\textit{Thick OCT}} \\
\cmidrule(lr){3-9}\cmidrule(l){10-16}
Model & Metric & Mid & Span & First & Last & 2D & 2D+Mid & 2D+Sparse & Mid & Span & First & Last & 2D & 2D+Mid & 2D+Sparse \\
\midrule
3D LDM Ctrl & PSNR & 15.49 & 16.84 & 14.46 & 14.87 & / & / & / & 19.46 & 21.65 & 19.28 & 18.81 & / & / & / \\
 & D-LPIPS & 8.8 & 6.1 & 13.1 & 10.8 & / & / & / & 7.1 & 4.7 & 8.3 & 9.3 & / & / & / \\
\midrule
3D LDM Cross & PSNR & / & / & / & / & 12.64 & / & / & / & / & / & / & 16.74 & / & / \\
 & D-LPIPS & / & / & / & / & 25.1 & / & / & / & / & / & / & 13.2 & / & / \\
\specialrule{0.08em}{1pt}{1pt}
SiT-B Ctrl$^{\dagger}$ & PSNR & 19.14 & 20.98 & 17.60 & 17.86 & / & / & / & \underline{22.89} & \underline{25.41} & 21.55 & 21.64 & / & / & / \\
 & D-LPIPS & 2.2 & \underline{1.3} & 3.8 & 3.0 & / & / & / & \underline{2.1} & \underline{1.5} & 4.1 & 4.6 & / & / & / \\
\midrule
SiT-B Inpaint$^{\dagger}$ & PSNR & 19.18 & 21.24 & \underline{17.81} & 17.86 & 13.87 & 19.20 & \underline{23.88} & 22.71 & 25.24 & 21.68 & 21.62 & \underline{19.67} & \underline{22.71} & \underline{24.59} \\
 & D-LPIPS & 2.0 & \textbf{1.2} & 3.3 & 3.0 & 9.0 & 1.9 & \textbf{0.5} & 2.6 & 1.8 & 4.1 & 5.1 & 8.0 & 2.6 & \underline{0.5} \\
\specialrule{0.08em}{1pt}{1pt}
\textbf{SynOphsis-B} & PSNR & \underline{19.24} & \underline{21.48} & 17.70 & \underline{18.04} & \underline{14.15} & \underline{19.45} & 23.83 & 22.57 & 25.33 & \underline{21.93} & \underline{21.71} & \textbf{19.94} & \underline{22.71} & 23.54 \\
 & D-LPIPS & \underline{1.9} & \textbf{1.2} & \underline{3.2} & \underline{2.7} & \underline{8.4} & \underline{1.7} & \textbf{0.5} & 2.5 & 1.6 & \underline{3.7} & \underline{4.2} & \underline{6.8} & \underline{2.3} & 0.7 \\
\midrule
\textbf{SynOphsis-XL} & PSNR & \textbf{19.59} & \textbf{21.74} & \textbf{17.83} & \textbf{18.28} & \textbf{14.17} & \textbf{19.78} & \textbf{24.29} & \textbf{23.25} & \textbf{26.36} & \textbf{22.24} & \textbf{21.96} & \textbf{19.94} & \textbf{23.46} & \textbf{26.83} \\
 & D-LPIPS & \textbf{1.7} & \textbf{1.2} & \textbf{2.9} & \textbf{2.6} & \textbf{8.3} & \textbf{1.5} & \textbf{0.5} & \textbf{1.5} & \textbf{0.9} & \textbf{2.5} & \textbf{3.3} & \textbf{6.5} & \textbf{1.3} & \textbf{0.3} \\
\bottomrule
\end{tabular}
}
\end{table}

%% file: sections_arxiv/results.tex
\section{Results}
\label{sec:results}

\subsection{Unconditional Generation Across Modalities and Protocols}
\label{sec:results_uncond}

\begin{table}[t]
\begin{minipage}[t]{0.485\linewidth}
\centering
\caption{Paired en-face output for the four slice-conditioned tasks of Table~\ref{tab:cond_results}, on thin and thick volumes. Higher PSNR and lower D-LPIPS are better, bold best and underline second in each row and metric. No SiT-B variant or 3D LDM generates the en-face image, which the 2D LDM generates from the observed B-scans without generating the volume. D-LPIPS as in Table~\ref{tab:cond_results}.\strut}
\label{tab:cond_2d_results}
\input{tables/cond_2d_v4}
\end{minipage}\hfill
\begin{minipage}[t]{0.485\linewidth}
\centering
\caption{Same-eye consistency on $178$ held-out eyes. AUROC scores how well an en-face image finds its own volume among other eyes' volumes from its device and scan region. R@$k$ is the percentage of own volumes ranked in the top $k$. Acquired pairs reach $0.973$, $79.2$ and $90.4$, and chance $0.5$, $2.2$ and $11.2$. Joint tasks are given no image or Mid. Bold best, underline second.\strut}
\label{tab:consistency}
\input{tables/consistency_v4}
\end{minipage}
\end{table}
Before any conditioning, one model has to generate eleven 2D modalities and three volume protocols without losing quality.
Table~\ref{tab:uncond_results} scores every model in the standard feature spaces (Inception-v3~\citep{szegedy2016rethinking} for images, R3D-18~\citep{tran2018closer} for volumes) and in our ophthalmic DINOv3 space.
In the Inception features, every SiT-based model leads the LDM on all five 2D OCT benchmarks, including the external OCTDL~\citep{kulyabin2024octdl} and OCTID~\citep{gholami2020octid} (Appendix~\ref{sec:app_eval}).
In the ophthalmic features they lead in all $20$ model-by-benchmark cells except SynOphsis-XL on OCTID.
On internal B-scans, SynOphsis-XL lowers FID from the LDM's $66.8$ to $29.9$ and the ophthalmic distance from $4.17$ to $1.24$, against floors of $21.3$ and $0.72$.

The two volume cohorts have nearly equal floors, $29.5$ on Internal and $28.5$ on AI-READI.
On internal volumes, SynOphsis-XL lowers FVD from the LDM's $56.2$ to $32.9$, within $3.4$ of that floor, and SynOphsis-B lowers the ophthalmic distance from $7.65$ to $1.07$, level with the floor of $1.078$.
On AI-READI, all five models score between $51.0$ and $59.6$ and none comes within $22$ of the floor, so standard FVD does not separate them.
R3D-18 is trained on Kinetics-400 video, and its floor of $28.5$ at $n{=}100$ is more than three times the spread across the five models (Appendix~\ref{sec:app_floors}), but the other two metrics separate them.
In the ophthalmic features, every SiT-based model is two to four times below the LDM's $6.46$.
SynOphsis-B is lowest at $1.76$ and SynOphsis-XL at $2.53$, and R3D-18 KID gives $98.6$ for SynOphsis-XL against the LDM's $246.1$ (Table~\ref{tab:app_oct_extra}).
On OCTA, SynOphsis reproduces the vertical flow striation in the volume and the optic nerve head in the en-face image, and SynOphsis-XL leads the 3D LDM by $1.36$ to $2.46$~dB on the four slice-conditioned tasks (Appendix~\ref{sec:app_octa}).
Unconditional gains do not depend on the encoder we align to.
In four ophthalmic encoders from other groups, SynOphsis-XL leads the LDM baseline in $20$ of $21$ benchmark-encoder pairs on FID and $15$ on KID (Appendix~\ref{sec:app_uncond}).
Appendix~\ref{sec:app_failures} shows a conditional failure case.

The other 2D modalities have far fewer training images, since OCT takes $56.8\%$ of the 2D training set (Table~\ref{tab:app_data2d}).
On these seven modalities, SynOphsis-XL lowers the 2D LDM's Inception FID by $23\%$ to $49\%$ and its ophthalmic distance by $24\%$ to $59\%$ on six (Figures~\ref{fig:qual_uncond} and~\ref{fig:app_showcase_2d}).
Against SiT-XL, SynOphsis-XL scores within $9.6\%$ on every modality in the ophthalmic features and within $3.4\%$ on six of seven in Inception.
On OCTA en-face the Inception gap is $13\%$.
At B scale the two metrics disagree.
SynOphsis-B is up to $29\%$ better than SiT-B in the ophthalmic features and up to $34\%$ worse in Inception.
We hypothesize that the joint sequence and its loss terms use part of the B-scale model's capacity, since the gap narrows at XL.
Overall, SynOphsis-XL leads the LDM baselines in $25$ of $28$ cells across all fourteen benchmarks and stays within $4.4\%$ of SiT-XL on average.

\subsection{Flexible Conditional Generation by Masking}
\label{sec:results_cond}
The conditional tasks test the masking interface with one set of weights and a different mask per task.
Mid, Span, First and Last observe latent slices at different positions, 2D (the 2D-to-3D task) observes the paired en-face image alone, and 2D+Mid and 2D+Sparse add the middle slice or a sparse set of slices to that image (Appendix~\ref{sec:app_tasks}).
We compare the LDM baselines, the SiT-B variants and SynOphsis-B, and add SynOphsis-XL to measure scale.
Table~\ref{tab:cond_results} reports the PSNR and D-LPIPS (DINOv3-Large perceptual distance) of the generated volume, and Table~\ref{tab:cond_2d_results} the same for the en-face output.
\Citet{devente2024enface} generate a volume from observed slices and the en-face image together but release no code, so on the combined tasks we compare against SiT-B Inpaint.

Task difficulty follows how much of the volume's interior the given slices constrain, and every method shows the same ordering.
For SynOphsis-XL on thin volumes, three spread slices (Span) give $2.15$~dB more than the middle slice alone (Mid), and a single slice at one end (First or Last) gives $1.3$ to $1.8$~dB less, consistent with extrapolating from that end (Appendix~\ref{sec:app_budget} varies their number).
The 2D-to-3D task gives no B-scan and is the hardest.
On thin volumes SynOphsis-XL reaches $8.3$ D-LPIPS against $25.1$ for 3D LDM Cross.
PSNR, however, stays between $12.6$ and $14.2$~dB for all methods, because no observed B-scan ties the output to the scanned eye (Appendix~\ref{sec:app_2a}).

\begin{figure}[t]
\begin{minipage}[t]{0.485\linewidth}
\vspace{0pt}
\centering
\parbox[c][1.74in][c]{\linewidth}{\centering\includegraphics[width=\linewidth]{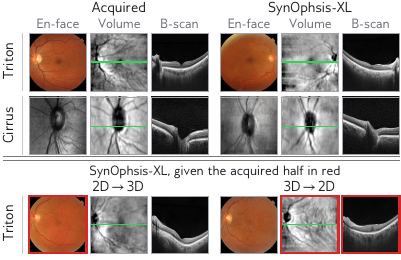}}
\caption{Joint and cross-dimensional generation with SynOphsis-XL, each shown as the en-face image, the volume's en-face projection and its B-scan at the green line. Upper rows set an acquired pair beside one generated with no image. Every en-face image ranks its own volume first among other eyes' volumes from its device.}
\label{fig:joint_pairs}
\end{minipage}\hfill
\begin{minipage}[t]{0.485\linewidth}
\vspace{0pt}
\centering
\parbox[c][1.74in][c]{\linewidth}{\centering\includegraphics[width=\linewidth]{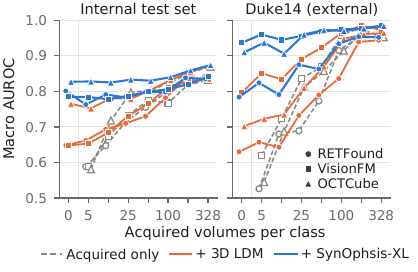}}
\caption{Classifier macro AUROC (mean of three seeds) against acquired training volumes per class, for the encoders RETFound, VisionFM and OCTCube. Each generator adds $100$ volumes per class, and at $0$ acquired volumes the classifier trains on these alone. Dashed lines use acquired volumes only.}
\label{fig:utility_curve}
\end{minipage}
\end{figure}

The two internal variants isolate how conditioning enters, since they share the backbone, data and budget of SynOphsis-B (Section~\ref{sec:experiments_baselines}).
On the eight slice-conditioned cells, both variants exceed 3D LDM Ctrl by $2.27$ to $4.40$~dB. SiT-B Ctrl, which shares its ControlNet-style conditioning, averages $3.28$~dB above it, and SynOphsis-B $3.39$~dB.
Most of this gap therefore comes from our volumetric SiT design, which differs from the 3D LDM in transport, backbone, autoencoder, objective and scale (Appendix~\ref{sec:app_baselines}).
The choice of conditioning mechanism matters an order of magnitude less, with the two variants within $-0.18$ to $+0.26$~dB on these cells.
Scale adds $0.58$~dB on average over the fourteen cells, from nothing on thick 2D to $3.29$~dB on thick 2D+Sparse.

We next ask whether one generalist checkpoint matches the task-specific variants on the tasks they support, while covering the tasks they cannot.
On these tasks, SynOphsis-B matches SiT-B Inpaint with an average PSNR $0.03$~dB higher.
At equal capacity, the added tasks therefore cost no reconstruction accuracy.
SynOphsis-XL is best in all fourteen cells under both metrics.
The same checkpoint also generates the paired en-face image, and among the baselines only the 2D LDM does (Table~\ref{tab:cond_2d_results}, Figure~\ref{fig:qual_cond} and Appendix~\ref{sec:app_cases}).
Both SynOphsis models lead the 2D LDM on every task and protocol, at XL scale by $0.3$ to $1.9$~dB on thin and $3.4$ to $4.5$~dB on thick volumes.
Fine-tuned to generate any subset of an eye's 2D images from the rest, SynOphsis-B has a higher PSNR than a 2D LDM fine-tuned on the same data in all $61$ one-to-one directions on AI-READI (Appendix~\ref{sec:app_cross2d}).

\subsection{Joint Generation Consistency and Clinical Utility of SynOphsis}
\label{sec:results_consistency}
\textbf{Consistency of joint generation.}
A volume and its en-face image are useful together only if they show the same eye, which distribution metrics do not test.
We compare the vessels of the two images at the position the scanner recorded and score how well each en-face image picks out its own volume among other eyes' volumes from the same device and scan region (Table~\ref{tab:consistency}, Appendix~\ref{sec:app_xmodal_eye}).
On $178$ held-out eyes, the pairs that SynOphsis-XL generates with no image given reach an AUROC of $0.896$, against $0.973$ for acquired pairs (Figure~\ref{fig:joint_pairs}).
Writing a given image into the same sequence also carries its anatomy into the output.
Given an en-face image, SynOphsis-B generates a volume that matches it at $0.729$, against $0.657$ for SiT-B Inpaint, which shares its backbone, data and budget.

\textbf{Generated volumes as training data.}
We test the clinical utility of the generated volumes by training a four-class classifier (normal, drusen, epiretinal membrane, macular edema) on them.
The classifier fine-tunes one of three pretrained OCT encoders, RETFound~\citep{zhou2023retfound}, VisionFM~\citep{qiu2024visionfm} or OCTCube~\citep{liu2024octcube}, and is tested on $725$ held-out internal volumes whose patients are in no training set and on the external Duke14 set~\citep{srinivasan2014fully}.
Trained only on $100$ volumes per class that SynOphsis-XL generates from a disease name, the classifier reaches the macro AUROC of one trained on $100$ acquired volumes per class, within $-0.021$ to $+0.018$ (Figure~\ref{fig:utility_curve}).
This holds for all three encoders on the internal test set and for VisionFM and OCTCube on Duke14.
Trained on the same number of volumes from the 3D LDM, the classifier reaches only the macro AUROC of $5$ to $25$ acquired volumes per class.
Added to acquired volumes, SynOphsis-XL's volumes also train a better classifier than the 3D LDM's, with a higher macro AUROC for every encoder and test set up to $50$ acquired volumes per class (Figure~\ref{fig:utility_curve}).
The gain is largest when acquired volumes are scarce, and with five per class SynOphsis-XL's volumes raise macro AUROC by $0.18$ to $0.25$ internally and $0.30$ to $0.39$ on Duke14.
These gains exceed the 3D LDM's by $0.08$ to $0.13$ and $0.11$ to $0.21$ (Appendix~\ref{sec:app_utility}).
Furthermore, with no acquired volume of a fifth disease, central serous chorioretinopathy or Stargardt disease, $100$ SynOphsis-XL volumes raise that disease's internal AUROC from $0.40$--$0.74$ to $0.89$--$0.97$, and each value lies within $0.042$ of a classifier trained on all its acquired volumes (Appendix~\ref{sec:app_utility_train}).
We further study glaucoma, a diagnosis outside the four classes, with $100$ seeds per generator under a healthy and a glaucoma prompt (Appendix~\ref{sec:app_utility_case}).
In acquired volumes, glaucoma thins the ganglion cell and inner plexiform layers by $1.12$ and $0.92$ healthy standard deviations, and the glaucoma prompt thins them by $1.95$ and $1.70$ in SynOphsis-XL's volumes and by $0.30$ and $0.19$ in the 3D LDM's (Figure~\ref{fig:app_utility_glaucoma}).

%% file: tables/cond_2d_v4.tex
{\scriptsize
\setlength{\tabcolsep}{2pt}
\renewcommand{\arraystretch}{0.98}
\begin{tabular*}{\linewidth}{@{\extracolsep{\fill}}llcccccc@{}}
\toprule
 & & \multicolumn{2}{c}{2D LDM} & \multicolumn{2}{c}{\textbf{SynOphsis-B}} & \multicolumn{2}{c}{\textbf{SynOphsis-XL}} \\
\cmidrule(lr){3-4}\cmidrule(lr){5-6}\cmidrule(l){7-8}
 & Task & PSNR & D-LPIPS & PSNR & D-LPIPS & PSNR & D-LPIPS \\
\midrule
Thin & Mid & 13.28 & 19.9 & \underline{14.31} & \underline{17.2} & \textbf{14.42} & \textbf{14.8} \\
 & Span & 13.50 & 18.8 & \underline{14.64} & \underline{15.0} & \textbf{15.12} & \textbf{12.7} \\
 & First & 12.54 & 19.4 & \underline{14.03} & \underline{16.8} & \textbf{14.46} & \textbf{15.0} \\
 & Last & 13.52 & 20.3 & \underline{13.72} & \underline{16.6} & \textbf{13.85} & \textbf{14.6} \\
\midrule
Thick & Mid & 14.92 & 21.0 & \underline{18.63} & \underline{13.6} & \textbf{19.43} & \textbf{12.3} \\
 & Span & 15.41 & 22.0 & \underline{18.42} & \underline{13.3} & \textbf{19.88} & \textbf{11.9} \\
 & First & 15.50 & 22.5 & \underline{17.81} & \underline{15.0} & \textbf{18.92} & \textbf{12.8} \\
 & Last & 15.68 & 23.2 & \underline{18.18} & \underline{13.8} & \textbf{19.15} & \textbf{13.1} \\
\bottomrule
\end{tabular*}
}

%% file: tables/consistency_v4.tex
{\scriptsize
\setlength{\tabcolsep}{2pt}
\renewcommand{\arraystretch}{0.80}
\begin{tabular*}{\linewidth}{@{\extracolsep{\fill}}llcccc@{}}
\toprule
 & & \multicolumn{2}{c}{Joint} & & \\
\cmidrule(lr){3-4}
Model & Metric & None & Mid & 2D$\to$3D & 3D$\to$2D \\
\midrule
3D LDM Cross & AUROC & / & / & 0.643 & / \\
 & R@1 & / & / & 5.1 & / \\
\addlinespace[1pt]
SiT-B Inpaint & AUROC & / & / & 0.657 & / \\
 & R@1 & / & / & 1.7 & / \\
\addlinespace[1pt]
\textbf{SynOphsis-B} & AUROC & 0.756 & 0.806 & \underline{0.729} & 0.888 \\
 & R@1 & 7.9 & 9.6 & \underline{8.4} & 32.0 \\
 & R@5 & 33.1 & 37.1 & 34.8 & 56.2 \\
\addlinespace[1pt]
\textbf{SynOphsis-XL} & AUROC & \textbf{0.896} & \textbf{0.887} & \textbf{0.809} & \textbf{0.955} \\
 & R@1 & \textbf{34.3} & \textbf{36.5} & \textbf{12.9} & \textbf{60.1} \\
 & R@5 & \textbf{64.0} & \textbf{59.0} & \textbf{38.2} & \textbf{78.7} \\
\bottomrule
\end{tabular*}
}

%% file: sections_arxiv/conclusion.tex
\section{Conclusion}

We presented SynOphsis, a unified generative model that covers an ophthalmic examination with one set of weights.
We place a volume and its en-face image in one self-attention sequence, sample the pair along a single trajectory, and condition by masking latent values in that sequence, so any combination of given B-scans and en-face image uses the same weights.
The joint tokens add under $0.01\%$ of the parameters, and SynOphsis-B keeps the volumetric reconstruction accuracy of task-specific variants with the same backbone, data and budget.
We align an intermediate representation to a frozen ophthalmic encoder with a loss weighted to the generated tokens, and align the en-face projection of the volume tokens with the encoder's features of the paired en-face image.

We evaluated the model unconditionally on eleven 2D modalities and three volume protocols, conditionally on seven tasks for thin and thick volumes, and as classifier training data.
On the internal cohort SynOphsis-XL comes within $3.4$ FVD of the floor.
Only the joint models generate a volume with its en-face image, and a pair SynOphsis-XL generates together matches with AUROC $0.896$, against $0.973$ for acquired pairs.
Our 3D-aware SiT also improves volume generation, and given the same B-scans, SynOphsis-B exceeds the 3D LDM by $3.39$~dB PSNR on average.
A classifier trained only on SynOphsis-XL volumes matches one trained on as many acquired volumes in five of six evaluations, and generated volumes help most when acquired ones are scarce.

One checkpoint therefore covers a family of tasks that no architecture we compare against supports.
Because a new combination of given and generated images is one more mask over the same weights, we intend SynOphsis as a base for ophthalmic generation beyond the tasks measured here.

%% file: sections_arxiv/appendix.tex
\section{Method details}
\label{sec:app_method}

We give the token construction and the alignment terms of Section~\ref{sec:method} in full.
Relative to SiT, the 3D-aware SiT changes the patch embedders, adds positional embeddings along the B-scan axis and a 3D output head, and extends the class embedding to ophthalmic metadata; the token construction below gives these parts.

\paragraph{Token construction.}
We write \(C\) for the latent channel count, \(D\) for the number of B-scans, \(H,W\) for the in-plane size, and a subscript \(z\) for the VAE latent dimensions.
A volume of \(D\times H\times W\) pixels thus has latent \(C\times D_z\times H_z\times W_z\), and the 2D case omits \(D\).
Let \(d\) be the width of the 3D-aware SiT, \(\rho\) index spatial patches and \(k\) index token groups along the B-scan axis.

Before flattening into a sequence, a 2D input has shape \(1\times16\times16\times d\) and either thin or thick 3D input has shape \(20\times16\times16\times d\).
Thin and thick volumes are standardized to 60 and 240 B-scans.
The VAE encodes them as 20 and 80 latent slices.
The thin and thick branches take patch sizes of one and four latent slices along the B-scan axis, so both give the same \(G_D=20\) token groups.
With $32\times32$ latents and a spatial patch size of two, every branch shares the grid \(G_H=G_W=16\) and the width \(d\).
A 2D image contributes $256$ tokens, a volume $5{,}120$, and a paired en-face image another $256$.
The sparse masks act on whole latent slices, and each latent slice covers three neighboring B-scans.

For a 2D latent \(z^{2D}\in\mathbb{R}^{C\times H_z\times W_z}\), with \(\pi^{sp}_{\rho}\) the spatial positional embedding and \(e^{type}_{2D}\) the type embedding,
\begin{equation}
X^{2D}_{\rho} = E_{2D}(z^{2D})_{\rho} + \pi^{sp}_{\rho} + e^{type}_{2D},
\end{equation}
giving \(X^{2D}\in\mathbb{R}^{N_{2D}\times d}\).
Modality identity and other structured attributes enter separately, through the metadata embedding \(y\).

For a volumetric latent, with \(\pi^{D}_{k}\) the positional embedding along the B-scan axis and \(\tau\) the branch label,
\begin{equation}
X^{3D,\tau}_{k,\rho}
= E^{\tau}_{3D}(z^{3D})_{k,\rho}
+ \pi^{D}_{k} + \pi^{sp}_{\rho} + e^{type}_{3D},
\qquad \tau \in \{\text{thin}, \text{thick}\}.
\end{equation}
The 3D-aware SiT uses separate 3D patch embeddings for the thin and thick branches because their patch sizes along the B-scan axis differ, while both produce the common \(20\times16\times16\) grid.

A paired en-face image \(p\) uses the same \(E_{2D}\) and carries two further embeddings, \(e^{pair}_{m_p}\) for its en-face modality \(m_p\) and \(e^{obs}_{o_p}\) for whether it is observed or generated,
\begin{equation}
X^{p}_{\rho}
= E_{2D}(z^p)_{\rho}
+ \pi^{sp}_{\rho} + e^{type}_{2D} + e^{pair}_{m_p} + e^{obs}_{o_p}.
\end{equation}
The 2D head predicts the velocity of a 2D-only sequence, and the 3D head of the 3D-aware SiT predicts the velocity of a 3D-only sequence.
Both heads predict the velocity of a paired sequence.
The paired en-face image passes through the 2D head as an ordinary 2D sample.

\paragraph{The alignment objective.}
Let \(\ell_{\mathrm{rep}}\) be the selected SiT layer, \(i\) index aligned tokens, \(b\in\{2D,3D\}\) the branch, \(g_b\) its trainable projection head and \(\phi_b\) its frozen teacher.
With \(\operatorname{norm}\) the \(\ell_2\) normalization and \(\operatorname{sg}\) a stop-gradient,
\begin{equation}
s_i=\operatorname{norm}\!\left(g_b(F_{\ell_{\mathrm{rep}}}(\bar z_t)_i)\right),
\qquad
q_i=\operatorname{sg}\!\left(\operatorname{norm}(\phi_b(x_0)_i)\right),
\end{equation}
and the REPA objective is the patchwise negative cosine similarity \(\mathcal{L}_{\mathrm{REPA}}=-\mathbb{E}\big[\tfrac{1}{N}\sum_i s_i^\top q_i\big]\).
Only the SiT representation and the projection head are optimized.

\textbf{Masked normalization.}
For sparse inpainting we replace the uniform patch average with a weighted one.
Let \(w_i\in[0,1]\) be the generated-token weight and \(\delta>0\) a stabilizer:
\begin{equation}
\mathcal{A}_{w}(s,q)
=-\frac{\sum_i w_i s_i^\top q_i}{\sum_i w_i+\delta}.
\end{equation}
The weight is one for a valid generated token and zero for an observed or padded token.
Resizing the mask along the B-scan axis or in the plane gives fractional weights.
For paired 2D inpainting the sample-level keep or drop indicator is broadcast over all paired 2D spatial tokens.
A sample whose weights are all zero gets a weighted average of zero.
A uniform average would include the clean observed slices in the alignment targets, and the weights keep these slices out.

One shared \(g_{2D}\) serves ordinary and paired 2D tokens and one shared \(g_{3D}\) serves thin and thick volumes.
Writing \(F_{\ell_{\mathrm{rep}}}^{2D}\), \(F_{\ell_{\mathrm{rep}}}^{3D}\), \(F_{\ell_{\mathrm{rep}}}^{p}\) for the token subsequences, \(w^{2D},w^{3D},w^p\) for their weights, and \(\bar\phi_{3D}^{chunk}\) for the chunked DINOv3 features after thick-volume pooling, the same-branch losses are
\begin{align}
\mathcal{L}_{rep}^{2D}
&=\mathcal{A}_{w^{2D}}\!\left(
\operatorname{norm}(g_{2D}(F_{\ell_{\mathrm{rep}}}^{2D})),
\operatorname{sg}(\operatorname{norm}(\phi_{2D}(x_0^{2D})))
\right),\\
\mathcal{L}_{rep}^{3D}
&=\mathcal{A}_{w^{3D}}\!\left(
\operatorname{norm}(g_{3D}(F_{\ell_{\mathrm{rep}}}^{3D})),
\operatorname{sg}(\operatorname{norm}(\bar\phi_{3D}^{chunk}(x_0^{3D})))
\right),\\
\mathcal{L}_{rep}^{p}
&=\mathcal{A}_{w^{p}}\!\left(
\operatorname{norm}(g_{2D}(F_{\ell_{\mathrm{rep}}}^{p})),
\operatorname{sg}(\operatorname{norm}(\phi_{2D}(p)))
\right).
\end{align}
For thin volumes the 20 DINO groups match the 20 transformer token groups along the B-scan axis directly.
For thick volumes the 80 DINO groups are average-pooled in fours to give 20.
The corresponding weights expand the validity and inpainting masks of the latent slices over spatial tokens.

\textbf{The cross-dimensional term.}
Let \(B\) be the minibatch size, \(G_D=20\) the common number of token groups along the B-scan axis and \(d_e\) the frozen encoder width.
The projected 3D tokens are reshaped,
\begin{equation}
S^{3D}
=\operatorname{reshape}\!\left(g_{3D}(F_{\ell_{\mathrm{rep}}}^{3D})\right)
\in\mathbb{R}^{B\times G_D\times G_H\times G_W\times d_e},
\end{equation}
averaged over the height-token axis and bilinearly resized to the paired 2D grid,
\[\bar S^{3D\rightarrow 2D}=\operatorname{Resize}(\operatorname{Mean}_{G_H}(S^{3D})),\]
then flattened into paired-2D token order.
With \(w^{cross}\) the product of the resized 3D validity mask, the paired-2D spatial mask and the paired-sample availability indicator,
\begin{equation}
\mathcal{L}_{rep}^{3D\rightarrow 2D}
=\mathcal{A}_{w^{cross}}\!\left(
\operatorname{norm}(\bar S^{3D\rightarrow 2D}),
\operatorname{sg}(\operatorname{norm}(\phi_{2D}(p)))
\right).
\end{equation}
REPA has no counterpart of this term.
The term ties the representation of the volume to the representation of the paired en-face image through the frozen teacher.
In our early runs this term quickly and visibly improved the agreement between a generated volume and the en-face image generated with it.
Appendix~\ref{sec:app_cross_ablation} reports an ablation that sets $\lambda_{cross}$ to zero.

\section{Evaluation protocol}
\label{sec:app_protocol}

\subsection{Sampling and evaluation}
\label{sec:app_eval}

For SynOphsis and the SiT variants, every benchmark number and every case figure comes from the SDE sampler at $100$ integration steps.
Unconditional and conditional generation alike use this sampler at a guidance scale of $1$ over the full noise interval.
The 2D and 3D LDM baselines sample with DDIM at $100$ steps.
Two sets of text-conditioned samples are guided.
The text-conditioned 2D panel of Figure~\ref{fig:capabilities} uses a guidance scale of $1.5$, and the SynOphsis-XL volumes generated from disease names in Appendix~\ref{sec:app_utility} use a scale of $2$.
Guidance would do little on the conditional tasks, because the conditioning there is structural.
The observed latents of the B-scans or of the en-face image enter the model directly, so there is no null conditioning to extrapolate away from.
The guidance scale would act only on the metadata and the text, and the conditional tasks hold both fixed.
Unconditional generation could use guidance, since the models are trained with the metadata and the text each dropped at probability $0.1$.
We draw the unconditional samples without guidance as well.

\paragraph{Sample counts.}
Every benchmark metric compares a generated set against a reference set of the same size.
The reference set comes from held-out data and never from the training data of any model.
The generator runs once per reference item.
The two sets therefore match in count and in the conditioning metadata of the reference items.
Every generated item enters the metric, and Table~\ref{tab:app_eval_counts} gives the counts.
One evaluation script computes the metrics of our models and of the baselines in Table~\ref{tab:uncond_results} from one set of features.

Two 2D OCT benchmarks are smaller than their split by construction.
Internal OCT 2D is a fixed draw of $1{,}000$ images from a much larger test split.
Kermany-H is a fixed draw of $100$ images of normal eyes from the Kermany collection~\citep{kermany2018identifying}.
Both draws are made once and reused for every model.
The volume benchmarks are fixed draws of $100$ volumes each from their test splits, and the metric floors below are measured at that size.

The AI-READI splits are partitioned by participant, so both eyes and every visit of a participant fall on the same side.
We checked the partition, because an image-level split in ophthalmology lets the fellow eye and repeat visits cross it.

\begin{table}[t]
\centering
    \caption{Generated and reference items per benchmark.
    The two sets are always equal in size, with one generated item for each reference item.}
\label{tab:app_eval_counts}
{\footnotesize
\renewcommand{\arraystretch}{0.88}
\begin{tabular}{@{}llr@{}}
\toprule
Benchmark & Kind & Items \\
\midrule
OCTDL & 2D OCT & $1{,}618$ \\
Kermany-T & 2D OCT & $1{,}000$ \\
Internal OCT 2D & 2D OCT & $1{,}000$ \\
OCTID & 2D OCT & $572$ \\
Kermany-H & 2D OCT & $100$ \\
\midrule
CFP, FAF, FFA, ICGA, IR, MRI, OCTA, OCTA en-face, External & 2D & $1{,}000$ each \\
AS-OCT & 2D & $746$ \\
\midrule
Internal OCT 3D (thin), AI-READI 3D (thick), OCTA 3D & volume & $100$ each \\
\bottomrule
\end{tabular}
}
\end{table}

OCTDL and OCTID are external collections and were assembled differently from the internal benchmark.
OCTID comes from one site~\citep{gholami2020octid} and is organized by disease category.
In contrast, the internal benchmark is an unselected split of a clinical series.
This difference is the likeliest reason OCTID and the internal benchmark behave differently in Table~\ref{tab:uncond_results}.

\paragraph{Metric definitions.}
FID~\citep{heusel2017gans} uses Inception-v3~\citep{szegedy2016rethinking} pool3 features.
FVD~\citep{unterthiner2018fvd} was defined on I3D features, and we compute FVD from the penultimate feature of a Kinetics-400 R3D-18~\citep{tran2018closer}.
Inception-v3 and R3D-18 are taken from torchvision.
The DINO-prefixed variants replace the Inception-v3 and R3D-18 features with the final-layer features of our ophthalmic DINOv3-Large encoder.
These DINOv3 features are mean-pooled over patch tokens and computed under the same preprocessing used in training.
Precision, recall, density and coverage (PRDC) use the same two feature sets.
Precision and recall follow the k-nearest-neighbor definition of \citet{kynkaanniemi2019improved}, and density and coverage follow \citet{naeem2020reliable}.
DINO-LPIPS is the mean squared difference between the DINOv3 features of a generated image and the features of the corresponding acquired image.
For a volume, DINO-LPIPS compares the features that the 3D teacher extracts from the whole generated volume and from the whole acquired volume, observed slices included.
D-LPIPS is DINO-LPIPS scaled by $10^{3}$ so that the column fits one decimal.

\paragraph{Metric floors.}
\label{sec:app_floors}
The distances in Table~\ref{tab:uncond_results} have a floor above zero, because two samples of \emph{real} data are already some distance apart at these sample sizes.
We measure the floor by scoring two separate samples of held-out real data against each other.
Each sample is as large as the benchmark, except on OCTDL and OCTID, where it is half the benchmark.
Table~\ref{tab:app_floor} gives the result.

On Internal OCT volumes the DINO metric sits at its floor.
Real against real is $1.078$ and the SynOphsis models score $1.07$ to $1.12$.
These scores lie on both sides of the real-data value.
The SynOphsis models are therefore at the floor on this benchmark, and their differences from one another are not measurable.
In the standard feature space the same benchmark still has room.
The floor in that space is $29.5$, against $32.9$ to $35.1$ for the SynOphsis models and $56.2$ for the 3D LDM.
On AI-READI both spaces have room, and the SynOphsis models lie farther from the floor than on the internal volumes.

Inception-v3 and R3D-18 are trained on natural images and on Kinetics-400 video, and neither is trained on ophthalmic data.
Other groups have reported the limits of these metrics on natural and on medical images.
\citet{jayasumana2024rethinkingfid} find that Inception FID misranks generators and that the Inception features violate the normality assumption of the FID estimator.
\citet{deo2025metrics} find that the standard image-quality scores move little when a medical image is altered in a clinically meaningful way.
On color fundus and OCT, \citet{wu2026fidretinal} find FID and its variants misaligned with the performance of the downstream classification and segmentation tasks that the synthetic data is meant to serve.
At $n{=}100$ the floor is large in absolute terms.
Kermany-H has a floor of $83.6$ in Inception space, and the AI-READI volumes have a floor of $28.5$.
On these two benchmarks the floor exceeds every difference between models in the same space.
We report the ophthalmic space beside every standard column for that reason, and Appendix~\ref{sec:app_uncond} repeats the unconditional evaluation in four encoders trained by other groups.

\begin{table}[t]
\centering
    \caption{Real against real. Two samples of held-out real data are scored against each other in the same two feature spaces as Table~\ref{tab:uncond_results}. For the two Kermany benchmarks, one sample comes from the training split of the Kermany release and the other from its test split. Both splits are held out from the training of every model. ``Per side'' is the number of items in each sample. The floor is directly comparable to the model rows when this number equals the benchmark's own $n$. For OCTDL and OCTID, each sample holds half the benchmark, because the test split is too small for two full samples. These two floors are over-estimates, because the distances fall as $n$ grows.}
\label{tab:app_floor}
{\footnotesize
\renewcommand{\arraystretch}{0.88}
\begin{tabular}{@{}lrrrr@{}}
\toprule
Benchmark & Per side & Benchmark $n$ & Standard & DINO \\
\midrule
Internal OCT 3D & $100$ & $100$ & $29.48$ & $1.078$ \\
AI-READI 3D & $100$ & $100$ & $28.51$ & $0.905$ \\
OCTA 3D & $100$ & $100$ & $19.22$ & $0.871$ \\
\midrule
Internal OCT 2D & $999$ & $1{,}000$ & $21.28$ & $0.721$ \\
Kermany-T & $1{,}000$ & $1{,}000$ & $39.87$ & $2.131$ \\
Kermany-H & $100$ & $100$ & $83.56$ & $5.017$ \\
OCTDL & $809$ & $1{,}618$ & $22.41$ & $0.403$ \\
OCTID & $286$ & $572$ & $36.60$ & $0.891$ \\
\bottomrule
\end{tabular}
}
\end{table}

\paragraph{Autoencoder reconstruction ceiling.}
\label{sec:app_vae}
SynOphsis and the SiT variants decode through the same frozen VAE.
A round trip through this VAE therefore bounds their reconstruction numbers, and Table~\ref{tab:app_vae_recon} measures that bound.
The LDM baselines decode through their own autoencoders (Appendix~\ref{sec:app_baselines}).
On each protocol, the best task of SynOphsis-XL sits two to five decibels below the bound.
Its PSNR is $24.29$~dB on thin against a ceiling of $28.08$, $26.83$~dB on thick against $31.85$, and $23.81$~dB on OCTA against $25.72$.

The two columns disagree on OCTA.
By PSNR the OCTA volume is the worst of the three, at $25.72$~dB against $31.85$ for the thick structural volume.
By LPIPS the same volume is the best, at $0.136$ against $0.198$.
The OCTA reconstruction error is twice as large in magnitude and smaller perceptually.
This pattern is consistent with an autoencoder that loses noise-like content and keeps the structure.
The one row poor on both metrics is the OCTA en-face image.

\input{tables/app_vae_recon}

\subsection{Conditional task definitions}
\label{sec:app_tasks}

The seven tasks in Table~\ref{tab:cond_results} are named by what they observe.
Mid is the middle latent slice, Span the first, middle and last, First the first alone and Last the last alone.
In the tables, 2D denotes the 2D-to-3D task, which gives the paired en-face image and no slice.
2D+Mid adds the middle slice to that image, and 2D+Sparse adds a sparse subset of slices.

Figures~\ref{fig:app_cond_budget} and~\ref{fig:app_cond_budget_paired} and Table~\ref{tab:app_budget} vary how many B-scans are observed and where they sit.
Observed B-scans come in threes, since three neighbors form one latent slice, so a budget is always a multiple of three.
A block is contiguous at the center of the volume and a spread places the same number of groups evenly across it.
The figures give the budget as a count out of sixty, and the table reports both placements at $12$ and $30$.

\section{Unconditional generation}
\label{sec:app_extra}

\label{sec:app_uncond}

\begin{figure}[!htbp]
    \centering
    \includegraphics[width=1.0\linewidth]{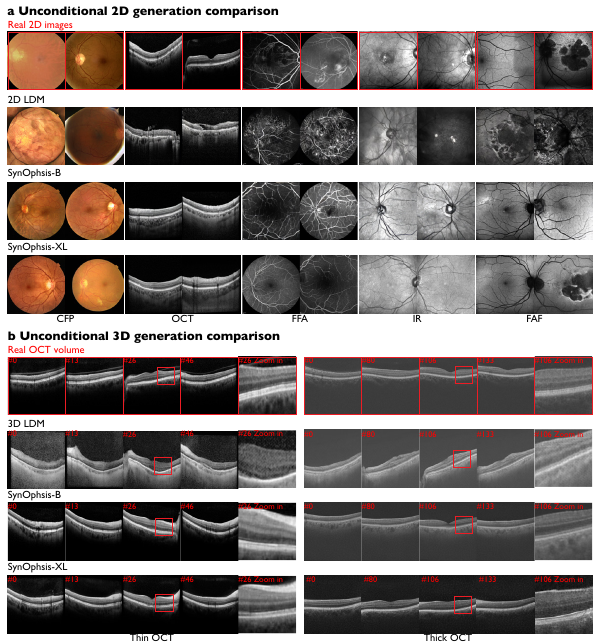}
    \caption{ \textbf{Unconditional ophthalmic generation, against real data and the baselines.}
    Every row is unconditional. \textbf{(a)}~2D generation across five modalities (CFP, OCT, FFA, IR and FAF), with two samples each.
    Rows are real images, the 2D LDM baseline, SynOphsis-B and SynOphsis-XL.
    \textbf{(b)}~3D OCT for one thin and one thick volume.
    Each volume is shown as four of its B-scans, and a fifth column magnifies the marked region.
    Rows are a real volume, the 3D LDM baseline, and our two model sizes.
    The real rows show how close each generator comes to an acquired eye.
    Figure~\ref{fig:app_showcase_3d} separately shows coverage across acquisition devices and fields of view (three vendors, $3\times3$ to $12\times12$~mm), since the 3D LDM baseline has no per-device samples to compare against. }
    \label{fig:qual_uncond}
\end{figure}

\begin{figure}[!htbp]
    \centering
    \includegraphics[width=\linewidth]{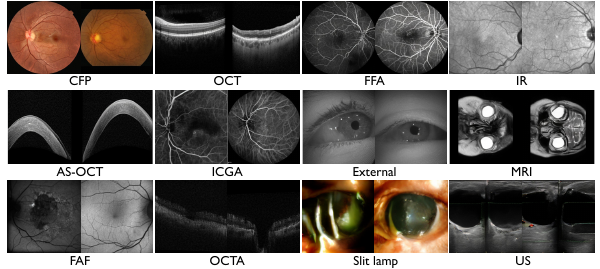}
    \caption{\textbf{Unconditional 2D generation results of SynOphsis-XL across twelve modalities.}
    Each modality shows two independent samples side by side.
    One model with one set of weights and no per-modality head generates all twelve modalities.
    The retinal columns are scored in Table~\ref{tab:uncond_results}, and anterior-segment OCT, the external eye photograph and the orbital MRI are scored in Table~\ref{tab:app_uncond_nonretinal}.
    Slit lamp and ultrasound together make up under $0.05$\,\% of the training corpus and have too few images to score.
    They are shown as evidence of breadth, since the model reaches them without being specialized for them.}
    \label{fig:app_showcase_2d}
\end{figure}

\begin{figure}[!htbp]
    \centering
    \includegraphics[width=\linewidth]{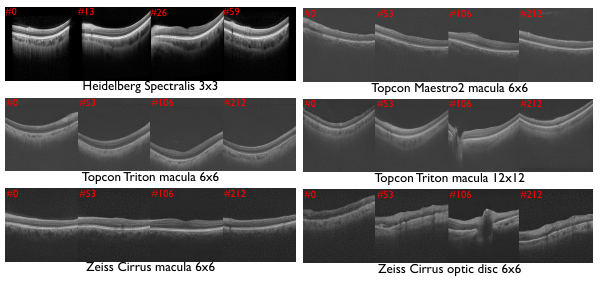}
    \caption{\textbf{Unconditional 3D OCT generation results of SynOphsis-XL across devices and fields of view.}
    Each panel shows four B-scans spanning one volume.
    The six volumes cover six acquisition settings from three vendors, on both the thin and the thick protocol.
    Fields of view range from $3\times3$ to $12\times12$~mm, and the optic disc is imaged alongside the macula.
    The frame indices differ between the panels because thin volumes are standardized to 60 B-scans and thick volumes to 240.
    All six volumes come from one model that takes the acquisition geometry as an input.}
    \label{fig:app_showcase_3d}
\end{figure}

Figure~\ref{fig:qual_uncond} compares samples with real data and the baselines.
Figures~\ref{fig:app_showcase_2d} and~\ref{fig:app_showcase_3d} show more unconditional samples than the compact comparison in Figure~\ref{fig:qual_uncond}.
Every image in these two figures is generated by SynOphsis-XL with no image given, while Figure~\ref{fig:qual_uncond} also shows real images and the baselines.
Samples are chosen by a ranking of contrast, structure and coverage, because the first samples drawn are often unrepresentative.

Figure~\ref{fig:app_showcase_2d} covers \emph{twelve} 2D modalities, with two independent samples of each.
Ten of them are among the eleven modalities that our tables score.
Table~\ref{tab:uncond_results} scores seven of these ten, and Table~\ref{tab:app_uncond_nonretinal} scores the other three (anterior-segment OCT, external eye photography and orbital MRI).
The remaining two, slit lamp and ultrasound, are shown for breadth.
All twelve come from one model with one set of weights and no per-modality head.

Text-conditioned 2D generation appears in the capability panel of Figure~\ref{fig:capabilities}.
That panel gives one prompt for each of three modalities.
Each prompt produces an image of the modality named in its text.
Scoring these images would need a text-conditioned baseline on the same modalities (Appendix~\ref{sec:limitations}).

\paragraph{Non-retinal modalities.}
Table~\ref{tab:app_uncond_nonretinal} complements Table~\ref{tab:uncond_results} with anterior-segment OCT, external eye photography and orbital MRI.
These three modalities lie furthest from retinal imaging (Appendix~\ref{sec:app_data}), and Table~\ref{tab:uncond_results} keeps to the seven retinal modalities so that its columns compare like for like.
The three non-retinal modalities are evaluated exactly as the seven retinal ones (same samples, same held-out splits, same two feature spaces).
They are also sparse in the training mixture, at $0.84\%$ of the 2D images for anterior-segment OCT, $1.27\%$ for external eye photography and $0.24\%$ for orbital MRI.
SynOphsis-XL is best of the five on all three modalities in both feature spaces.
Against the 2D LDM, SynOphsis-XL lowers FID from $184.4$ to $133.5$ on anterior-segment OCT, from $91.1$ to $44.4$ on external eye photography and from $145.1$ to $79.7$ on orbital MRI.

\input{tables/app_uncond_nonretinal}

\paragraph{KID and PRDC.}
We report FID in the main text because the baselines report it, but FID is a biased estimator at these sample sizes.
Table~\ref{tab:app_uncond_kid} gives Kernel Inception Distance~\citep{binkowski2018demystifying} on the same generated samples in the same two feature spaces.
KID reproduces the FID ordering of the five models exactly on $14$ of the $20$ modality-by-feature-space cells.
On five of the other six cells, KID only swaps neighboring models.
In four of these five cells, the swapped pair is the two XL models.
The exception among the six cells is AS-OCT in our feature space.
There FID ranks SynOphsis-XL first and KID ranks SiT-B first.
All five models lie between $13.2$ and $15.1$, so neither ordering separates them.
In Inception features an XL model is best on all ten modalities under both metrics.

\input{tables/app_uncond_kid}

Table~\ref{tab:app_uncond_prdc} reports the mean precision, recall, density and coverage over the same ten modalities.
The ranking largely survives.
The two XL models take the first two places on all four quantities in Inception features and on three of the four in our features.
In our features the 2D LDM baseline has the highest recall, at $0.612$.
The split between fidelity and diversity, however, changes with the feature space.
Averaged over the ten non-OCT modalities, SynOphsis-XL scores precision $0.637$ and recall $0.679$ in Inception features.
In our features SynOphsis-XL scores precision $0.590$ and recall $0.490$, so our encoder judges the same samples markedly less diverse.
The gap is larger on CFP alone, at $0.79/0.79$ in Inception features against $0.92/0.40$ in our features.
On OCT the gap reverses, and SynOphsis-XL scores $0.43/0.54$ on OCTDL in Inception features and $0.10/0.90$ in our features (Table~\ref{tab:app_oct_extra}).
Our features thus give high precision on CFP and high recall on OCTDL.
\input{tables/app_uncond_prdc}
Precision and recall depend on the feature space as well as on the samples, so a reading of fidelity against diversity in one embedding does not transfer to another.

Table~\ref{tab:app_prdc_permod} shows the disagreement modality by modality.
The disagreement lies in precision and recall, so the table reports both for the two XL models.
Columns are ordered from the most retinal modality to the least.
The gap between the Standard and DINO rows varies from modality to modality.
On CFP our encoder reads far lower recall ($0.40$ against $0.79$), and on OCTA the two feature spaces agree closely.
Our encoder reads markedly lower precision on AS-OCT at the same or higher recall.

\input{tables/app_prdc_permod}

\paragraph{KID, precision and recall on OCT.}
Table~\ref{tab:app_oct_extra} complements Table~\ref{tab:uncond_results} with KID, precision and recall on the OCT benchmarks and the volumes.
KID and FID disagree on these splits.
The full five-model ordering matches on only three of the ten benchmark-by-space cells.
The best model changes on three cells, which are Kermany-H in both spaces and OCTID in our space.
On all three, KID ranks a SynOphsis model first.
In Inception features a SynOphsis model is best on four of the five 2D splits under FID and on four under KID.
However, in the ophthalmic space SiT-B is best on three of the five splits under FID and on one under KID.
KID is unbiased at these sample sizes and FID is not, so KID is the better-founded number where the two differ.
On the volumes KID separates the models more sharply than FVD.
SynOphsis-XL scores $98.6$ in KID on AI-READI against $246.1$ for the 3D LDM baseline.
The KID ratio is $0.40$, and FVD gives $52.2$ against $51.0$ for the same two models.
On OCTA volumes the two feature spaces disagree (Table~\ref{tab:app_octa_uncond}).
In R3D-18 features the 3D LDM has the lowest FVD, and in the ophthalmic features the SiT-based models are lower.
Every model stays far above the real-data floor in both spaces.

\input{tables/app_oct_extra}
\input{sections_arxiv/tables/app_octa_uncond}

\paragraph{Unconditional metrics in independent encoders.}
The DINO-prefixed columns elsewhere in the paper are computed in an encoder that we trained.
Independent evaluation can fail to reproduce gains measured inside the feature space that a model was aligned to~\citep{wakefield2026steerable}.
We therefore repeated the unconditional evaluation with four ophthalmic foundation models that other groups trained on their own data.
The four models are RETFound~\citep{zhou2023retfound} in its masked-autoencoder and its DINOv2-pretrained~\citep{oquab2024dinov2} releases, VisionFM~\citep{qiu2024visionfm} and FLAIR~\citep{silvarodriguez2025flair}.
Each model serves in turn as the feature extractor for FID and KID.
FLAIR is trained on a public fundus assembly that also supplies part of our color fundus photographs (Appendix~\ref{sec:app_data}).
Our color fundus photographs may therefore share images with the training data of FLAIR.
The four encoders give 21 benchmark-by-encoder combinations.
We report them by what is generated, for the non-OCT modalities (Table~\ref{tab:app_foundation_fid}), the 2D OCT benchmarks (Table~\ref{tab:app_foundation_fid_oct}) and the volumes (Table~\ref{tab:app_foundation_fid_3d}).

SynOphsis-XL leads the LDM baseline in 20 of the 21 combinations on FID and 15 on KID, and SynOphsis-XL leads SynOphsis-B in 19 of 21 on both.
The lead over the LDM baselines is therefore visible in encoders that no model was aligned to.
Against the plain SiT of the same size, SynOphsis-XL leads in 11 of 21 on FID and 10 on KID.
In these encoders the two models are close to parity, as in our own feature space.

\input{sections_arxiv/tables/app_foundation_fid}

\FloatBarrier

\section{Conditional generation}
\label{sec:app_cond}

\subsection{Conditional distances under independent encoders}
\label{sec:app_cond_indep}

Table~\ref{tab:cond_results} measures perceptual distance in the ophthalmic DINOv3 space that SynOphsis is aligned to.
Because a gain measured in the feature space that a model was aligned to can vanish in other encoders (Appendix~\ref{sec:app_uncond}), Table~\ref{tab:app_cond_indep} repeats the comparison in RETFound~\citep{zhou2023retfound} and VisionFM~\citep{qiu2024visionfm}.
Other groups trained these two OCT encoders on their own data, and Appendix~\ref{sec:app_uncond} also uses them.
For each generated volume we take the cosine distance between its features and the features of its acquired volume.
We average this distance over ten evenly spaced B-scans and compare the average with each baseline case by case.
A setting counts as significant when the $95\%$ bootstrap interval of the paired difference lies entirely on one side of zero.
The interval comes from $2{,}000$ resamples of the cases.
Over the combinations of task, protocol and encoder, SynOphsis-XL is significantly closer to the acquired volume than 3D LDM Ctrl in $16$ of $16$ and than 3D LDM Cross in $4$ of $4$.
SynOphsis-XL is also significantly closer than SiT-B Inpaint in $24$ of $28$ and than SiT-B Ctrl in $10$ of $16$.
The two SiT-B variants are our backbone at B scale with a task-specific module.
Against these task-specific models, SynOphsis-XL is significantly farther from the acquired volume in only one of the $44$ settings, so it stays competitive with them.

\begin{table}[!htb]
\centering
\caption{Conditional generation compared in RETFound and VisionFM, two OCT encoders trained by other groups.
Each row compares SynOphsis-XL with one other model over the settings that both models can run, and a setting is one combination of task, protocol and encoder.
In each cell, the number before the slash counts the settings in which SynOphsis-XL's volumes are significantly closer to the acquired volume, the number after the slash counts the settings compared, and the number in brackets, shown when it is above zero, counts the settings in which SynOphsis-XL's volumes are significantly farther.
A difference is significant when its $95\%$ bootstrap interval over the cases lies on one side of zero.
For example, 13/28 (1) in the per-B-scan column of the SynOphsis-B row comes from the 28 settings that SynOphsis-XL and SynOphsis-B share.
In 13 of them SynOphsis-XL's volumes are significantly closer to the acquired volume, in one they are significantly farther, and in the other 14 the interval of the difference includes zero.
Distance is one minus the cosine similarity of the encoder features of a generated and an acquired volume.
The per-B-scan columns compare the two volumes at ten evenly spaced B-scans and average the distance, and the mean-feature columns compare the mean B-scan features of the two volumes.
The matched columns first give each generated volume the intensity mean and standard deviation of its acquired volume.}
\label{tab:app_cond_indep}
{\footnotesize
\input{tables/app_cond_indep}
}
\end{table}

\subsection{Conditional case studies}
\label{sec:app_cases}

\begin{figure}[!htbp]
    \centering
    \includegraphics[width=\linewidth]{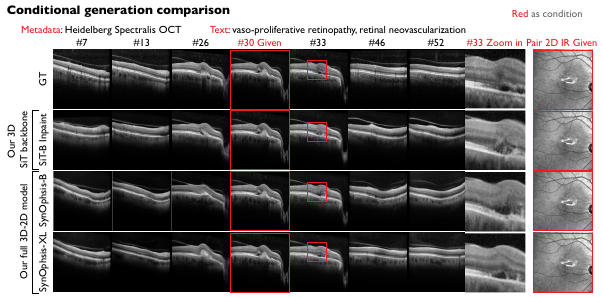}
    \caption{\textbf{Severe case, one observed latent slice and the infrared image.}
    Vasoproliferative retinopathy with retinal neovascularization, on a Heidelberg Spectralis volume.
    B-scans \#30 to \#32 and the paired infrared image are given, and the rest of the volume is generated.
    These three B-scans form one latent slice.
    The figure shows \#30 of these B-scans, and the given images are in red.
    The zoom column magnifies \#33, where the methods disagree most.
    The rows compare our 3D-aware SiT under cross-attention inpainting (SiT-B Inpaint) with SynOphsis-B and SynOphsis-XL.
    At \#33 SynOphsis-B and SynOphsis-XL keep the raised neovascular complex closer to the ground truth than SiT-B Inpaint.}
    \label{fig:qual_cond_severe}
\end{figure}

\begin{figure}[!htbp]
    \centering
    \includegraphics[width=\linewidth]{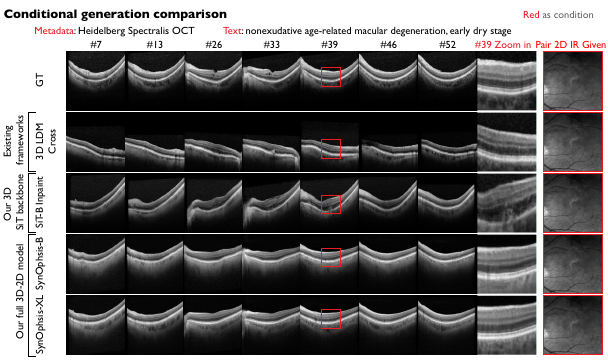}
    \caption{\textbf{Near-normal case, the paired en-face image as the only image given.}
    Nonexudative age-related macular degeneration, early dry stage, on a Heidelberg Spectralis volume.
    \emph{No B-scan is given}.
    This setting is the 2D-to-3D task.
    The infrared en-face image at the right is the only image given, so every column is generated.
    The pathology is mild and the conditioning is weak.
    Three of the four methods keep the curved retinal contour of the ground truth, but 3D LDM Cross generates a flat retina.}
    \label{fig:qual_cond_normal}
\end{figure}

\begin{figure}[!htbp]
    \centering
    \includegraphics[width=\linewidth]{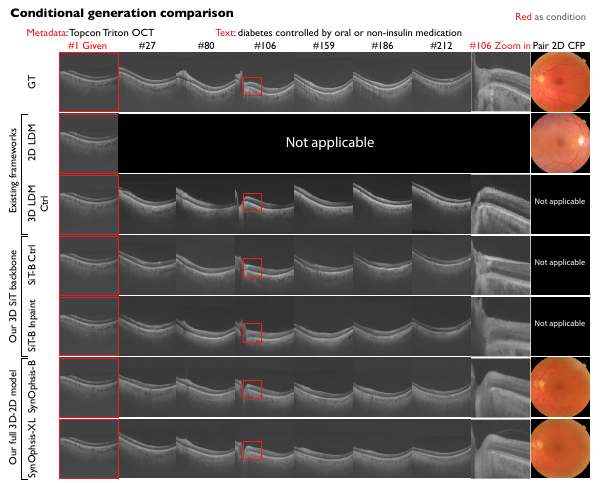}
    \caption{\textbf{Thick OCT volume, the first latent slice observed.}
    A Topcon Triton acquisition standardized to the thick protocol.
    B-scans \#0 to \#2 are given, and the figure shows \#1.
    The columns run to \#212.
    The model extrapolates across the whole volume from one end.
    First and Last both start from one end and are the hardest slice-conditioned tasks in Table~\ref{tab:cond_results}.
    The rows include the external baselines 2D LDM and 3D LDM Ctrl.
    \emph{Not applicable} marks an output that a method cannot generate.
    2D LDM cannot generate the volume, and 3D LDM Ctrl and the SiT-B variants cannot generate the paired en-face image.
    Only the joint-token models produce the volume and its color fundus photograph together.}
    \label{fig:qual_cond_thick}
\end{figure}

Figure~\ref{fig:qual_cond} in the main text shows a case with macular puckering and central retinal vein occlusion.
The three figures below vary what the model is given.
The inputs are one observed latent slice and the infrared image of a severe case (Figure~\ref{fig:qual_cond_severe}), the paired en-face image alone (Figure~\ref{fig:qual_cond_normal}), and the first latent slice of a thick volume (Figure~\ref{fig:qual_cond_thick}).
From that first slice the model extrapolates across the whole thick volume.

All four figures share a layout.
Each column is one B-scan, and its header gives the frame index.
Given frames are drawn in red and labeled \emph{Given}.
The label sits on the en-face panel when no frame is given.
Rows are methods grouped by provenance, and \emph{Not applicable} marks an output that a method cannot generate.
The zoom columns magnify the frames where the methods disagree most, and the last column shows the given or generated paired en-face image.
Across the three cases below, the joint-token models lead the conditioning baselines.
Absolute quality still falls with lesion size, and Figure~\ref{fig:app_cond_extrap} shows a larger lesion that every method, SynOphsis included, reconstructs only in part (Appendix~\ref{sec:app_failures}).

\subsection{Effect of the observation budget}
\label{sec:app_budget}

\begin{figure}[!htbp]
    \centering
    \includegraphics[width=\linewidth]{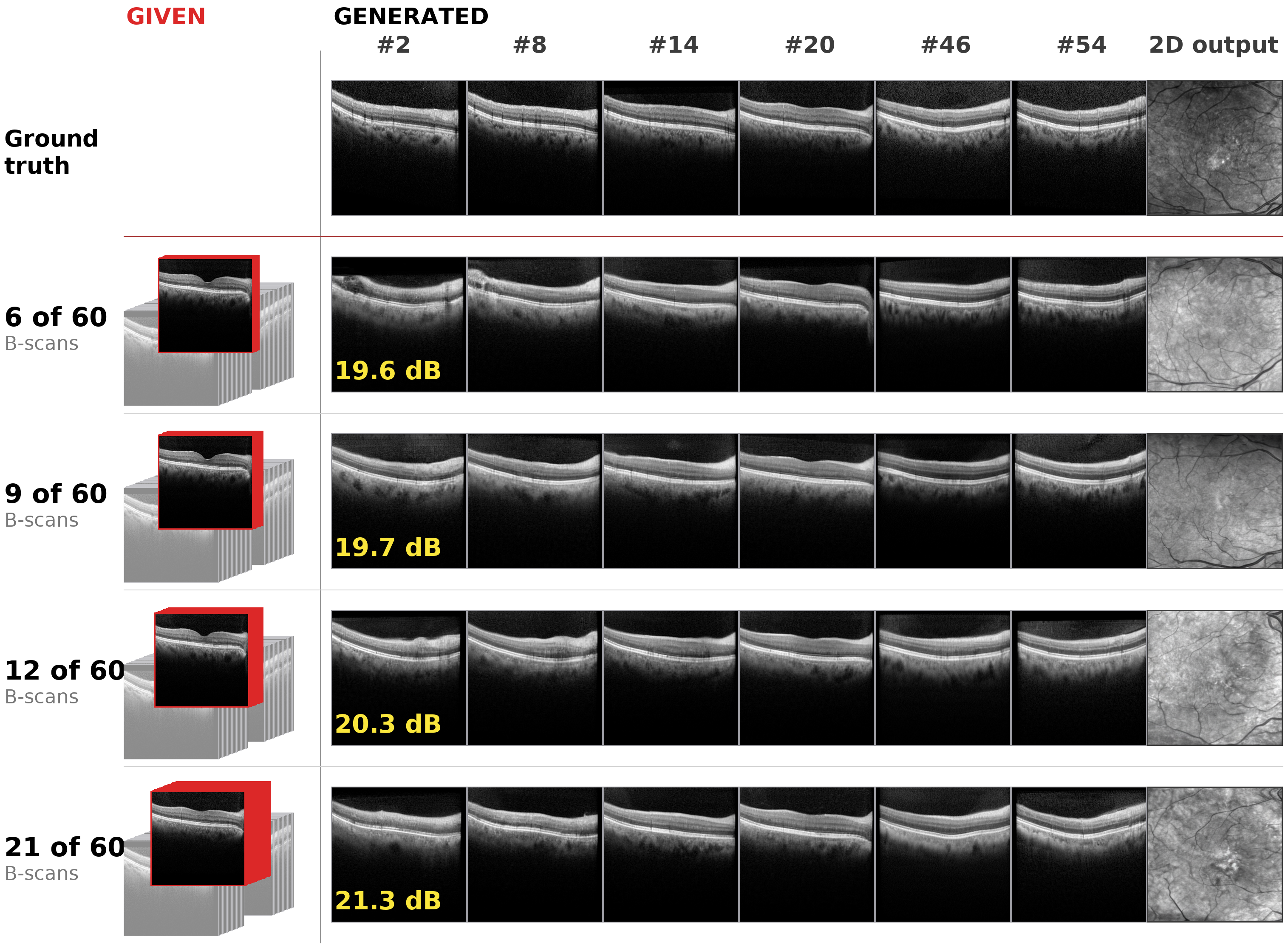}
    \caption{\textbf{Growing the observed fraction of the volume.}
    The vertical rule splits what the model was given from what it produced.
    Each row gives SynOphsis-XL a contiguous block of B-scans at the center of the volume.
    From row to row the block grows outward from 6 to 21 of 60 B-scans.
    The deck on the left draws the volume and lifts the given B-scans out of it in red.
    Everything right of the rule is generated.
    The generated side holds six peripheral B-scans and the paired en-face image.
    The six B-scans are the same in every row and are unobserved in all rows.
    The model generates the paired en-face image because none was given to it.
    The ground-truth en-face image is in the same column of the top row.
    PSNR is over all unobserved B-scans of this case.
    The case is a thin OCT volume from the internal data on a Heidelberg Spectralis.
    The volume is generated from the observed B-scans alone, with no text condition and no paired en-face image.
    The case carries a clinical diagnosis of type~2 diabetes mellitus with proliferative diabetic retinopathy without macular edema, bilateral.
    The volume shown is the right eye.}
    \label{fig:app_cond_budget}
\end{figure}

\begin{figure}[!htbp]
    \centering
    \includegraphics[width=\linewidth]{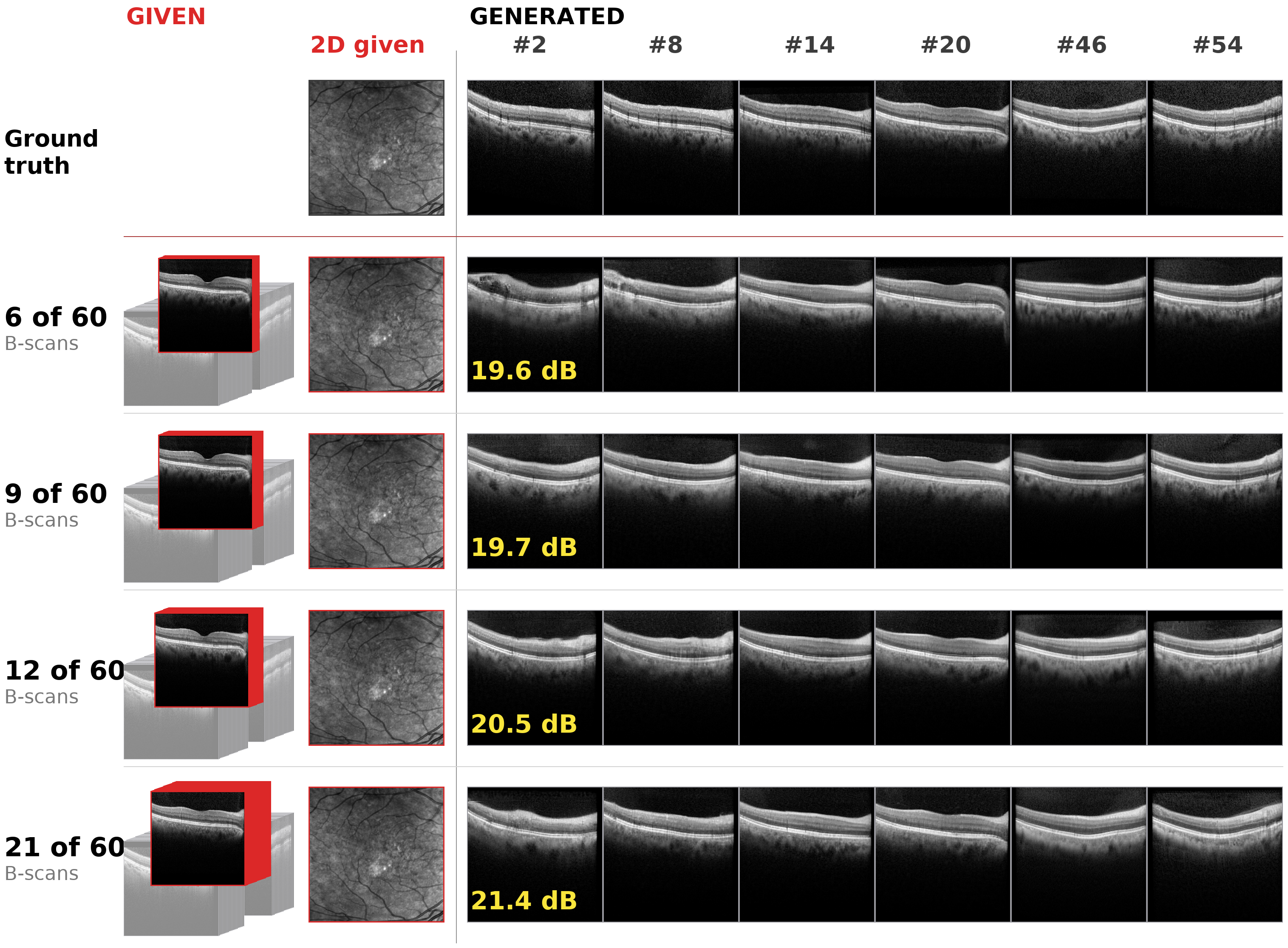}
    \caption{\textbf{The same budgets, with the paired en-face image also given.}
    The case, budgets and shown B-scans are the same as in Figure~\ref{fig:app_cond_budget}.
    The infrared en-face image acquired with the volume is given as one more input.
    A red border marks this image beside each deck on the given side of the rule.
    This en-face image conditions the sampler, and nothing is generated in its column.
    Because the en-face image is given, the generated side holds only B-scans.
    Comparing the two figures row by row shows what the paired en-face image adds to the B-scans.
    Over the 14 cases run for these figures, the en-face image adds $+0.14$ to $+0.23$~dB at each budget.
    Same device, data source and absence of a text condition as Figure~\ref{fig:app_cond_budget}.}
    \label{fig:app_cond_budget_paired}
\end{figure}

Figures~\ref{fig:app_cond_budget} and~\ref{fig:app_cond_budget_paired} vary how much of the volume is given while holding the case and the shown B-scans fixed.
Only SynOphsis-XL is drawn, to show what changes with the input.
Each row carries the input it was given, so the growing red band is the variable.

Per-case PSNR is noisy, so we ran 14 cases for Figures~\ref{fig:app_cond_budget} and~\ref{fig:app_cond_budget_paired}.
Over these 14 cases, SynOphsis-XL goes from 19.32 to 19.92~dB as the budget grows from 6 to 21 of 60 B-scans.
SynOphsis-B goes from 18.97 to 19.70~dB over the same budgets.
However, individual cases depart from this trend.
One case loses 1.8~dB at the largest budget.
The numbers printed in the figures therefore illustrate single cases.
Table~\ref{tab:app_budget} sweeps the same setting over \emph{100 volumes} with 3D conditioning only.
The observed B-scans form a central block at seven budgets and are spread across the volume at four budgets.

The budget alone changes PSNR little.
PSNR rises by $1.76$~dB when the budget grows fourteenfold from 3 to 42 of 60 B-scans.
\emph{Placement} changes PSNR much more.
With twelve observed B-scans, PSNR is $20.14$~dB when they form a central block and $22.82$~dB when they are spread through the volume ($+2.68$).
With thirty B-scans the two placements give $20.88$ and $24.91$~dB ($+4.03$).
A block at the center leaves both ends to extrapolate, and extrapolation is the harder half of the problem.
Spreading the same evidence turns that extrapolation into interpolation.
The presets in Appendix~\ref{sec:app_tasks} therefore vary the placement of the slices as well as their count.

In the 2D-to-3D task of Appendix~\ref{sec:app_2a}, the model is given the en-face image and zero B-scans.
This task is the end of the budget axis in Figure~\ref{fig:app_cond_budget_paired}.
However, the 2D-to-3D outputs were sampled on a different set of cases.
A zero-B-scan row in that figure would therefore change the eye as well as the budget.
Table~\ref{tab:cond_results} gives that task separately, over a hundred volumes per protocol.
Giving the paired en-face image as well adds $+0.14$ to $+0.23$~dB at every budget.
This gain is small beside the effect of the budget itself.
The en-face image constrains the volume in the plane, while most of what the unobserved B-scans hold is depth structure.

\input{tables/cond_budget}

\subsection{Volume generation from the en-face image alone}
\label{sec:app_2a}

The 2D-to-3D task removes the B-scans entirely.
The model is given the paired en-face image and nothing of the volume, and must produce every B-scan.
No part of the output is anchored to an observed slice, so the task asks for a plausible eye consistent with that en-face image.
By reconstruction metrics, the task scores low.
Table~\ref{tab:cond_results} puts SynOphsis-XL at $14.17$~dB on the thin protocol and $19.94$~dB on the thick protocol.
In contrast, on the tasks where B-scans are observed, SynOphsis-XL reaches $17.8$--$24.3$~dB on thin and $22.0$--$26.8$~dB on thick.
On the 2D-to-3D task, SynOphsis-XL still leads every baseline on both protocols over $100$ volumes each.
The margin over SiT-B Inpaint is $0.30$~dB on thin and $0.28$~dB on thick.
Both PSNR margins are small, so we report the task as a capability of the masking interface.

\begin{figure}[!htbp]
    \centering
    \includegraphics[width=\linewidth]{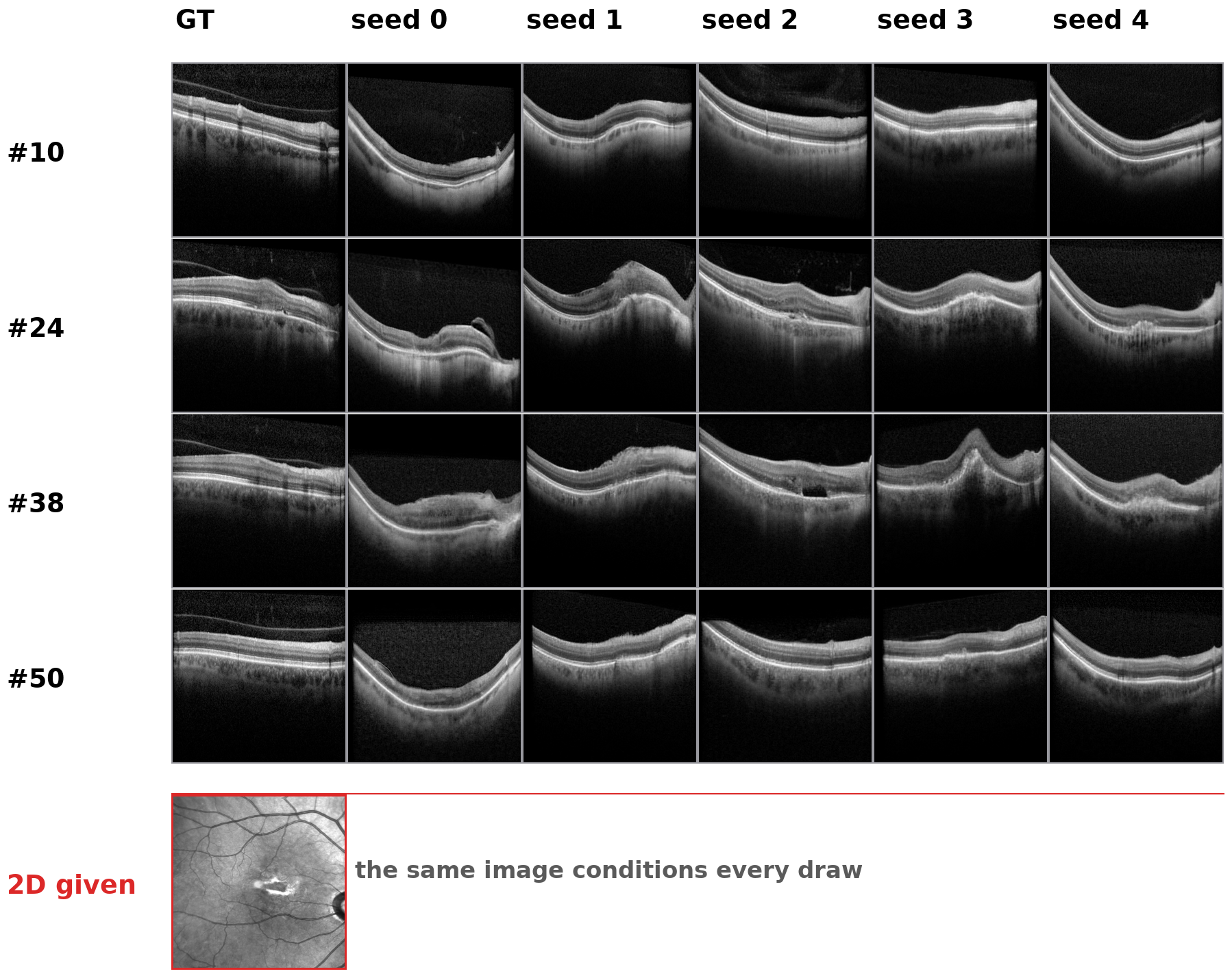}
    \caption{\textbf{Five draws from one en-face image.}
    The columns run the 2D-to-3D task and differ only in the seed.
    The first column is the ground truth, and the conditioning image is at the bottom.
    No B-scan is given, so the volume is underdetermined.
    The draws are alternative plausible volumes.
    Thin OCT, Heidelberg Spectralis, no text condition.}
    \label{fig:app_diversity}
\end{figure}

\paragraph{Per-volume spread and paired tests.}
\label{sec:app_dispersion}
The volume-to-volume spread of each cell is larger than most margins between methods.
Its standard deviation is $1.4$ to $2.3$~dB (Table~\ref{tab:app_cond_dispersion}), and the margin between methods is below $0.5$~dB on eleven of the fourteen cells.
We therefore test the margins pairwise, on the same volumes.
Against the strongest other method in each cell, SynOphsis-XL's margin is significant on twelve of the fourteen.
The two exceptions are the 2D-to-3D task on both protocols, in which no B-scan is observed and the input does not determine the volume.

\input{tables/app_cond_dispersion}
\input{sections_arxiv/tables/app_cond_ssim.tex}

\subsection{OCTA}
\label{sec:app_octa}

OCTA is trained as one more 240-B-scan protocol and evaluated with the rest.
An OCTA volume is darker than a structural OCT volume and records blood flow.
Little of the layered reflectivity of structural OCT therefore remains in OCTA.
Like acquired OCTA, generated Zeiss OCTA carries the vertical flow striation of the modality and is darker.
Over forty generated volumes of each, the mean intensity is $0.058$ for OCTA against $0.251$ for structural OCT (Figure~\ref{fig:capabilities}).
The paired en-face image shows an optic nerve head inside a vessel arcade.

Table~\ref{tab:app_cond_octa} reports the volumes over the same seven tasks and the same evaluation as Table~\ref{tab:cond_results}.
SynOphsis-XL leads 3D LDM Ctrl by $1.36$ to $2.46$~dB on the four slice-conditioned tasks and leads SiT-B Inpaint on both combined tasks.
On the 2D-to-3D task, SynOphsis-XL scores $18.58$~dB and trails 3D LDM Cross at $19.09$~dB.
This task is the only OCTA task in which no B-scan is observed.

\input{tables/app_cond_octa}

Table~\ref{tab:app_octa_paired} reports the paired en-face output beside the thick structural case.
The table covers the four tasks that produce a paired en-face image.
Averaged over the four tasks, SynOphsis-XL leads 2D LDM by $2.95$~dB and $0.14$ SSIM and ties it on D-LPIPS.
SynOphsis-XL's OCTA PSNR is on average $1.06$~dB below its thick structural PSNR, and its OCTA SSIM is above its structural SSIM on every task.

\input{tables/app_octa_paired}

\subsection{Sampler and guidance choices}
\label{sec:app_sampling}

\paragraph{Repeated draws from one input.}
Figure~\ref{fig:app_diversity} draws the 2D-to-3D task five times from one en-face image and varies only the seed.
Because the task gives only the en-face image, the PSNR in Appendix~\ref{sec:app_2a} measures how close one of many plausible draws comes to the volume that happened to be scanned.
The draws differ in the retinal contour and in the fine structure, and each keeps the layered structure of a retina.

\paragraph{Sampler and guidance.}
The sampler makes little difference.
Over eight paired volumes the mean absolute difference between the ODE and SDE outputs is $0.061$ on $[0,1]$ intensities, and the anatomy, curvature and position are the same in each pair.

Guidance changes the images monotonically.
Against the scale-$1$ output, the mean absolute difference is $0.047$, $0.070$ and $0.090$ at scales $1.5$, $2$ and $3$.
We measure the intensity range of a volume from its first to its ninety-ninth percentile.
Over the same span of scales, this range widens from $0.802$ to $0.938$.
Those changes in appearance carry only weakly into the metrics.
Table~\ref{tab:app_cfg_sweep} sweeps the scale for SynOphsis-XL on 2D OCT and on thin volumes.
The unconditional branch receives the encoding of the empty string.
The model was trained with this encoding as its null condition.
All four 2D columns are best at scale $1$.
The four volumetric columns are best at four different scales.
The best scale for the volumes therefore depends on the metric, and we leave the choice of scale to further work.
Scale $1$ is the default, and we report every benchmark number at scale $1$ for our models and the baselines alike.

\input{tables/app_cfg_sweep}

\subsection{Failure cases}
\label{sec:app_failures}

\begin{figure}[!htbp]
    \centering
    \includegraphics[width=0.72\linewidth]{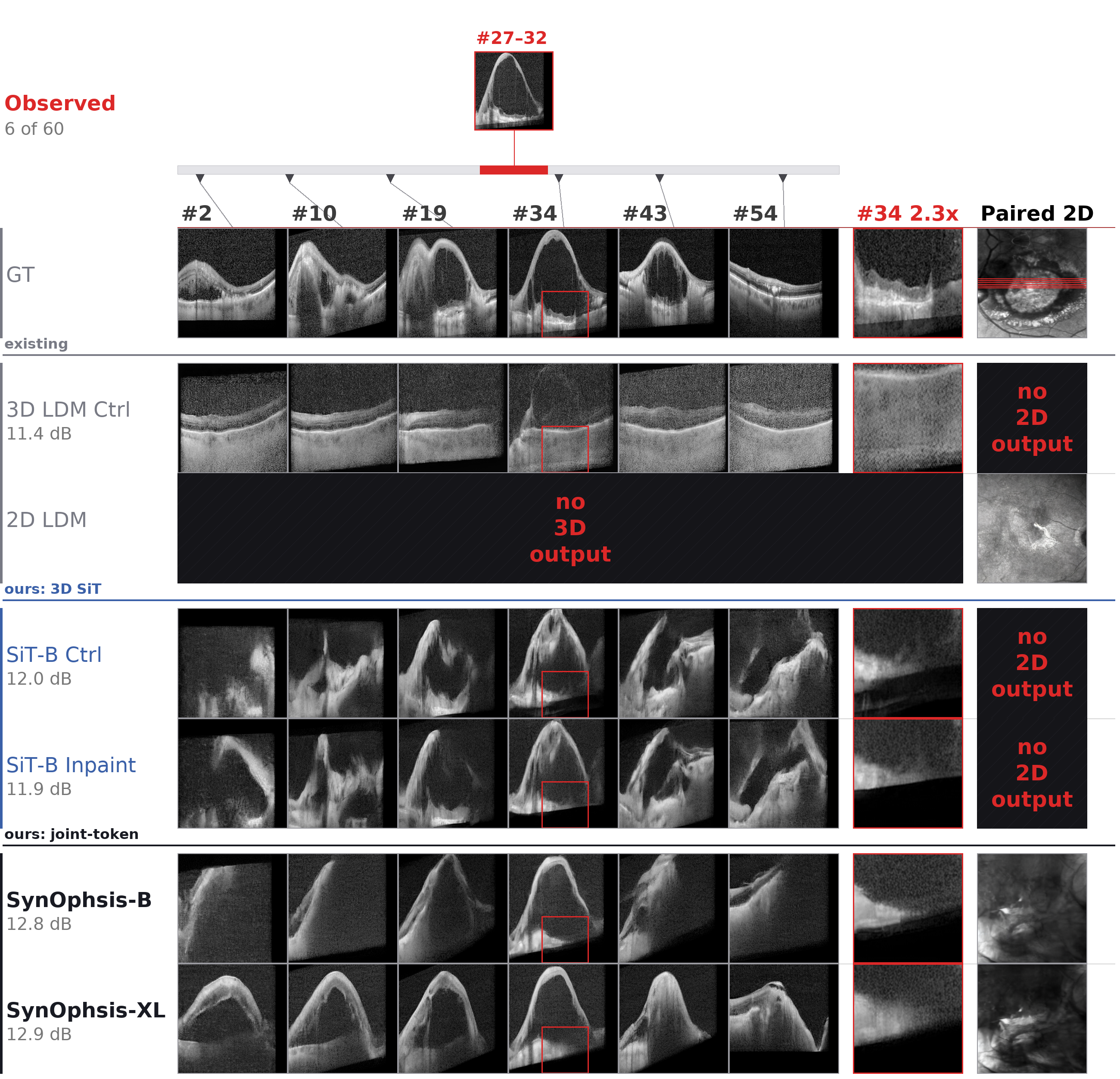}
    \caption{\textbf{Failure case, six contiguous B-scans observed.}
    Exudative age-related macular degeneration with an inactive scar, on a Heidelberg Spectralis volume.
    B-scans \#27 to \#32 are given as a contiguous block at the center and are drawn in red.
    The model therefore extrapolates toward both ends.
    The number under each method's name is its PSNR over the unobserved B-scans of this volume.}
    \label{fig:app_cond_extrap}
\end{figure}

\paragraph{Extrapolation beyond the observed B-scans.}
The model has to extrapolate to the ends when the observed B-scans cover only part of the volume.
Table~\ref{tab:cond_results} measures the cost directly.
First and Last observe only the first or only the last latent slice and score $17.83$ and $18.28$~dB on the thin protocol against $19.59$ for Mid.
That loss of $1.3$ to $1.8$~dB comes from where the evidence sits, since each task observes one latent slice.
On the thick protocol, Mid scores $23.25$~dB and is also above First at $22.24$ and Last at $21.96$.
Figure~\ref{fig:app_cond_extrap} shows extrapolation on a severe case.
With six contiguous B-scans observed at the center, every method degrades toward the ends.
The case has a large dome-shaped elevation with an internal cavity.
Every method, SynOphsis included, departs from the ground truth inside the cavity.
The joint-token models still keep a plausible retinal contour where the SiT-B variants break up.

\FloatBarrier

\section{Consistency of joint generation}
\label{sec:app_consistency}

\subsection{Agreement between a generated volume and the en-face image generated with it}
\label{sec:app_xmodal}

Figures~\ref{fig:qual_cond_thick} and~\ref{fig:xmodal_joint} show examples of volumes and the en-face images generated with them.
To test across a whole set whether the two halves of a pair describe one eye, we measure the agreement between them.
Averaging each B-scan of a volume along its depth axis gives the en-face projection of the volume.
On a real acquisition this projection correlates with the en-face image acquired with the volume, since both show the same retina.
For each of the $100$ held-out cases, we therefore correlate the generated en-face image against the en-face projection of all $100$ generated volumes and record the position of the case's own volume in the resulting ranking.
An en-face output unrelated to the volume beside it gives a median position of $50.5$, and an output showing the same eye gives a position near the top.
The same measurement on real data correlates each acquired en-face image against the en-face projection of all $100$ real volumes and gives the position that a real acquisition reaches.

\input{sections_arxiv/tables/xmodal_consistency}

In Table~\ref{tab:app_xmodal}, real acquisitions reach $19.5$ of $100$.
SynOphsis-XL reaches $18.0$ under Mid and $17.5$ under Span, and SynOphsis-B reaches $21.0$ under both.
A generated volume and the en-face image generated with it therefore agree about as closely as an acquired volume and the en-face image acquired with it.
The table holds four of the seven conditions, because the other three receive the en-face image as an input.
3D LDM Ctrl, 3D LDM Cross, SiT-B Ctrl and SiT-B Inpaint generate no en-face image under any condition and therefore have no row.

Table~\ref{tab:app_xmodal} shows this agreement as a consistent trend across the set, and the trend holds for the generated pairs and the real pairs alike.
The measurement therefore supports agreement in aggregate and is coarse for single eyes, since real acquisitions place the correct volume first in only $5$ of $100$ cases.
On thin volumes the measurement is at chance even for real pairs, which reach $49.5$ of $100$ against a chance value of $50.5$, so the table reports thick volumes alone.
Appendix~\ref{sec:app_xmodal_eye} measures the agreement eye by eye on both thick and thin volumes, by placing the en-face image and the volume where the scanner recorded the scan and comparing their vessels.

\subsection{Eye-by-eye agreement between the en-face image and the volume}
\label{sec:app_xmodal_eye}

An en-face image records the fundus in the plane, and a volume records the same fundus in depth.
Both record the structures visible in the plane, such as the vessels, the optic disc, the fovea and the position of a lesion.
We therefore measure agreement in the plane, at the position the scanner recorded.
The DICOM header of each acquisition records where the OCT scan lies on the en-face image.
For thick volumes, the position is the median of the positions recorded for the same device and scan region.
Acquired and generated thick volumes both take this median position.
We resample the en-face projection of the volume onto the region of the en-face image where the scan lies.
A Frangi filter~\citep{frangi1998multiscale} extracts a vessel map from the projection and from the en-face image.
The score of the pair is the masked normalized cross-correlation of the two vessel maps.
The correlation allows a shift of up to $16$ pixels.
Vessels are the structure we score because both views show them and they can be located to a few pixels.
In joint generation the rows of the given B-scans are left out of the comparison.

We score each en-face image against every volume from the same device and scan region.
The mean score of each image and of each volume is removed from these scores.
This correction keeps an image or a volume with sharp or faint vessels from scoring high or low against every eye alike.
For each en-face image, we then take the fraction of other eyes' volumes that score below the image's own volume.
AUROC is this fraction averaged over eyes.
R@$k$ is the percentage of en-face images whose own volume ranks within the first $k$.
On acquired pairs the measure reaches AUROC $0.973$ and ranks the eye's own volume first for $79.2\%$ of en-face images, so it identifies individual eyes.
We use $178$ held-out eyes, $78$ thick (Topcon Triton $40$, Zeiss Cirrus $38$) and $100$ thin (Heidelberg Spectralis).
The thick eyes are the cases of Table~\ref{tab:app_xmodal} whose DICOM header places the scan on the en-face image.
Each thick eye is ranked within a group of $19$ to $40$ eyes from one device and region, and each thin eye is ranked among all $100$ thin eyes.
With no image given, the model still receives the device, scan region, en-face modality and text of each eye.
The volume generated together with an en-face image counts as that image's own volume.

\input{sections_arxiv/tables/app_xmodal_eye}

\begin{figure}[!htbp]
  \centering
  \includegraphics[width=0.72\linewidth]{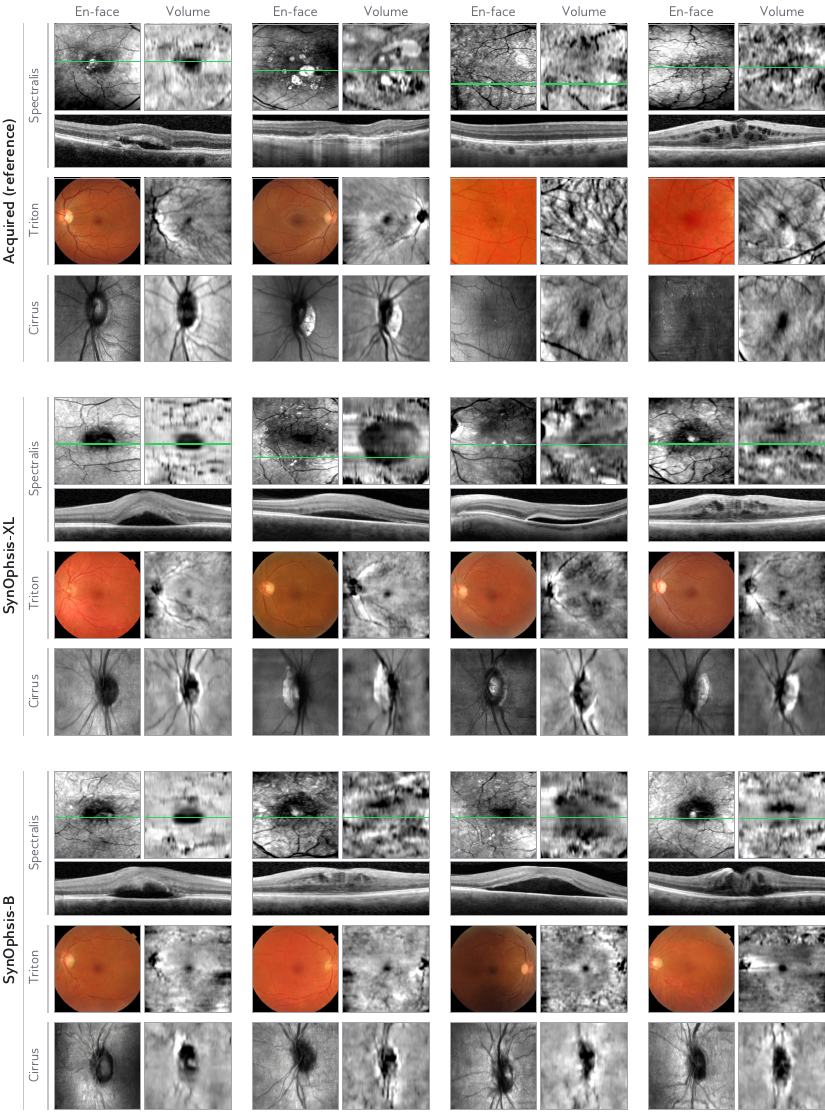}
  \caption{\textbf{En-face images and volumes generated together.} Each pair shows the en-face image of one eye (left) and the en-face projection of its volume (right).
  Both images are placed in the frame that the scanner recorded.
  The top block shows acquired pairs for reference.
  The middle and bottom blocks show pairs generated by SynOphsis-XL and SynOphsis-B under Mid.
  Both models are given the three central B-scans of the eye.
  Each block shows different eyes.
  Heidelberg Spectralis volumes are shown as the mean intensity of the outer retina.
  For these volumes, the B-scan at the green line is drawn below the pair.
  Topcon Triton and Zeiss Cirrus volumes are shown as their projection along depth.
  Eyes chosen by inspecting all $178$.}
  \label{fig:xmodal_joint}
\end{figure}

Table~\ref{tab:app_xmodal_eye} gives the result for each direction.
In joint generation, the en-face images generated by SynOphsis-XL pick out their own volumes with AUROC $0.887$ under Mid and $0.896$ with no image given.
SynOphsis-B reaches $0.806$ under Mid and $0.756$ with no image given.
Given an en-face image, SynOphsis-XL generates a volume that agrees with the image at AUROC $0.809$, and SynOphsis-B reaches $0.729$.
By comparison, SiT-B Inpaint reaches $0.657$, and 3D LDM Cross reaches $0.643$.
Given a volume, SynOphsis-XL generates an en-face image that agrees with the volume at AUROC $0.955$.
This AUROC is close to the $0.973$ of an acquired pair.

\begin{figure}[!htbp]
  \centering
  \includegraphics[width=\linewidth]{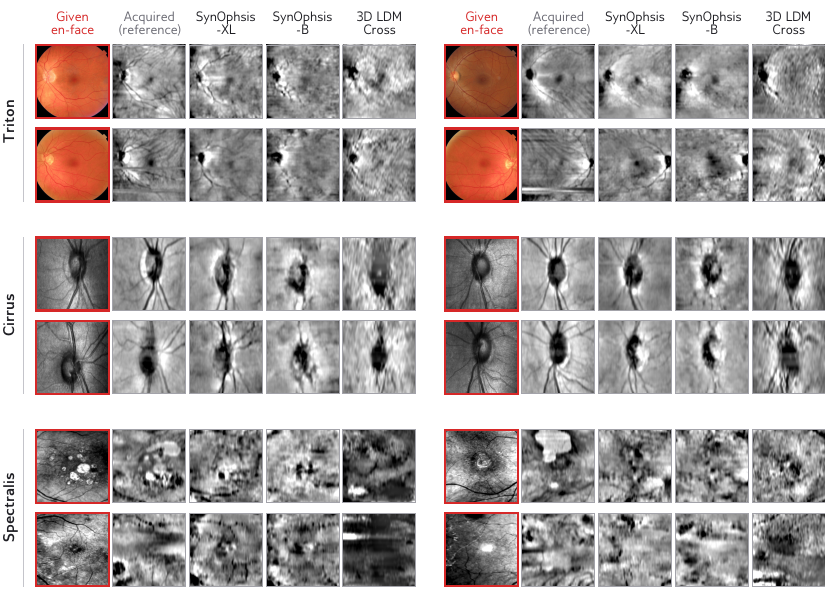}
  \caption{\textbf{Volumes generated from a given en-face image.} From left, the columns show the given en-face image (red), the volume acquired with it, and the volumes generated by SynOphsis-XL, SynOphsis-B and 3D LDM Cross.
  The acquired volume is shown for reference and is withheld from every model.
  All images are placed in the frame of the given image.
  Topcon Triton and Zeiss Cirrus volumes are shown as their projection along depth, and Heidelberg Spectralis volumes are shown as the mean intensity of the outer retina.
  Four eyes per device are shown.
  The eyes were chosen by inspecting all $178$ except the $13$ thin eyes whose 3D LDM Cross volume is nearly empty.}
  \label{fig:xmodal_2d3d}
\end{figure}

\begin{figure}[!htbp]
  \centering
  \includegraphics[width=0.8\linewidth]{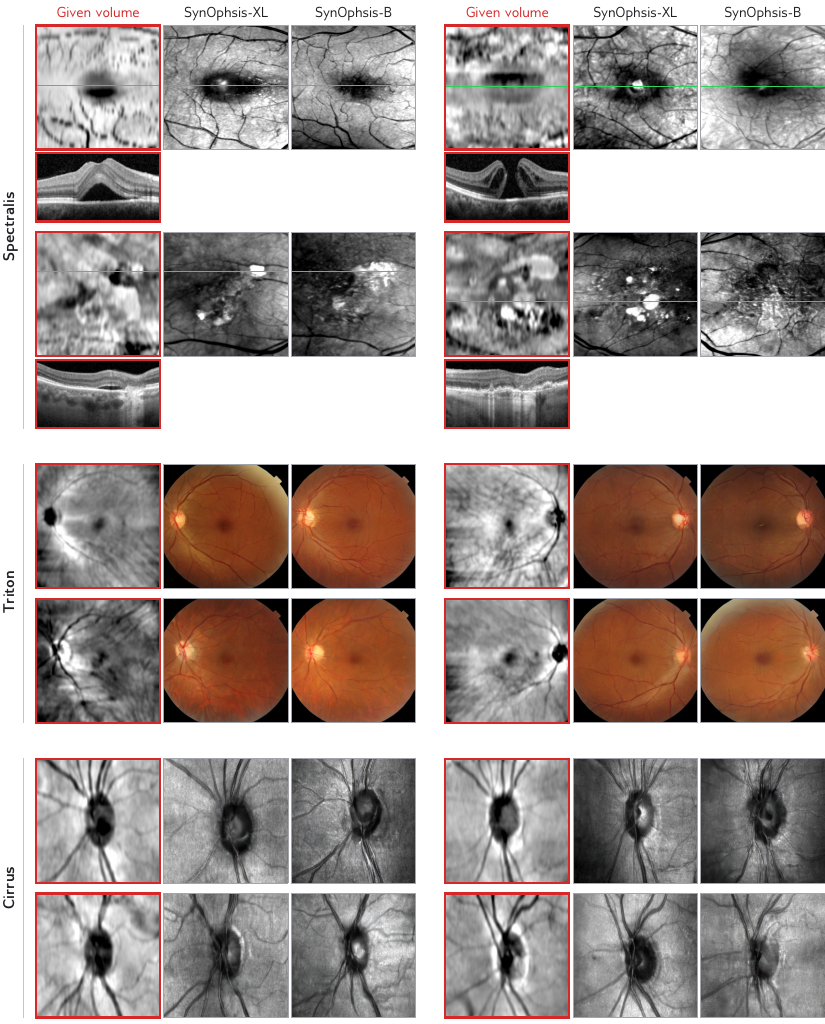}
  \caption{\textbf{En-face images generated from a given volume.} The given volume (red) and the en-face images generated from it by SynOphsis-XL and SynOphsis-B.
  Heidelberg Spectralis volumes are shown as the mean intensity of the outer retina.
  For these volumes, the B-scan at the green line is drawn below.
  Topcon Triton and Zeiss Cirrus volumes are shown as their projection along depth.
  Four eyes per device, chosen by inspecting all $178$.}
  \label{fig:xmodal_3d2d}
\end{figure}

\begin{figure}[!htbp]
  \centering
  \includegraphics[width=\linewidth]{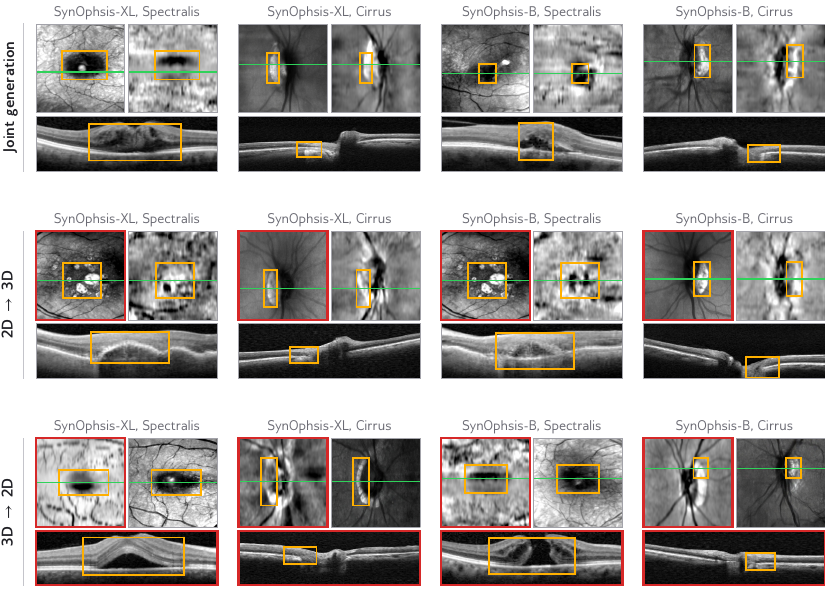}
  \caption{\textbf{Lesions at the same position in both views.} The top row shows joint generation.
  The middle row shows a volume generated from a given en-face image, and the bottom row shows an en-face image generated from a given volume.
  Given images are drawn in red.
  Amber boxes mark one region in the en-face image, in the en-face projection of the volume and in the B-scan at the green line.
  Two eyes per model, one Heidelberg Spectralis and one Zeiss Cirrus.}
  \label{fig:xmodal_lesions}
\end{figure}

Figures~\ref{fig:xmodal_joint} to~\ref{fig:xmodal_3d2d} show four eyes per device in each direction.
In joint generation (Figure~\ref{fig:xmodal_joint}) the optic disc, the fovea and the vessel arcades fall at the same place in the generated en-face image and in the generated volume, as they do in the acquired pairs shown for reference.
A volume generated from an en-face image (Figure~\ref{fig:xmodal_2d3d}) places them where the given image has them, and an en-face image generated from a volume (Figure~\ref{fig:xmodal_3d2d}) follows the vessels and lesions of the given volume.
Because the vessel measure scores vessels alone, Figure~\ref{fig:xmodal_lesions} shows lesions in each direction, and they fall at the same position in the en-face image and in the volume.
The eyes in that figure come from Heidelberg Spectralis and Zeiss Cirrus.

\FloatBarrier

\subsection{\texorpdfstring{Ablation of the cross-dimensional term}{Ablation of the cross-dimensional term}}
\label{sec:app_cross_ablation}
{\color{black}
The cross-dimensional term of Section~\ref{sec:method} is designed to tie a generated volume to its en-face image across their orthogonal planes.
To test this role directly, we train SynOphsis-B with \(\lambda_{cross}=0\) and keep the joint tokens, the other loss terms and a comparable amount of training.
The ablated model is evaluated with the same protocol as SynOphsis-B.
As an ablation it is compared with SynOphsis-B, and the 3D LDM is given for reference.
Its results are the rows marked w/o \(\lambda_{cross}\) in Tables~\ref{tab:app_octa_uncond}, \ref{tab:app_foundation_fid_3d}, \ref{tab:app_cond_ssim}, \ref{tab:app_xmodal} and~\ref{tab:app_xmodal_eye}, where they are not ranked.

\paragraph{Consistency between the two outputs.}
As expected from the direct role of the term, the 3D--2D consistency drops in every setting.
The four same-eye AUROCs of Table~\ref{tab:app_xmodal_eye} fall by $0.07$ to $0.17$, from $0.756$ to $0.637$ for joint generation with no image given, from $0.806$ to $0.640$ under the Mid condition, from $0.729$ to $0.658$ given the en-face image and from $0.888$ to $0.735$ given the volume.
The 95\% interval of each difference excludes zero.
The projection retrieval of Table~\ref{tab:app_xmodal} agrees, and the median rank of the own volume rises under all four conditions, from $21.0$, $21.0$, $24.5$ and $18.5$ to $23.0$, $26.0$, $28.0$ and $35.5$.

\paragraph{Comparison with the 3D LDM.}
The ablated model still outperforms the 3D LDM, so the 3D-aware SiT and the standard REPA alignment already bring a gain on their own.
Over the ten conditions that the 3D LDM supports, its mean SSIM is $0.503$ against $0.366$ (Table~\ref{tab:app_cond_ssim}).
Its FID is lower in three of the four cells of Table~\ref{tab:app_foundation_fid_3d}, and its 2D-to-3D consistency is $0.658$ against $0.643$ for 3D LDM Cross (Table~\ref{tab:app_xmodal_eye}).
On OCTA volumes the 3D LDM keeps the lower standard FVD, as it does against every SiT-based model (Table~\ref{tab:app_octa_uncond}).

\paragraph{Generation quality.}
Interestingly, generation quality also drops without the term.
Over the same ten conditions, the mean SSIM falls from $0.537$ to $0.503$, and the FID rises in three of the four cells of Table~\ref{tab:app_foundation_fid_3d}.
OCTA volumes are the exception, where the ablated model scores better than SynOphsis-B in both feature spaces (Table~\ref{tab:app_octa_uncond}).
This suggests that the term helps the 3D-aware SiT learn the relations within the joint sequence.
Removing the term does not change the capacity of the model, so the ablated model may in principle reach the performance of SynOphsis-B.
We nevertheless hypothesize that the term eases the optimization of the 3D-aware SiT and accelerates its convergence, possibly because the model then captures the spatial correspondence between the modalities more directly.
The ablation thus turns an effect that we had observed qualitatively in early experiments into a measured one, and it suggests that joint training across dimensionalities benefits from representation alignment guided by the paired modality.
}

\section{Conditional generation between 2D modalities}
\label{sec:app_cross2d}

\begin{figure}[!htbp]
  \centering
  \includegraphics[width=\linewidth]{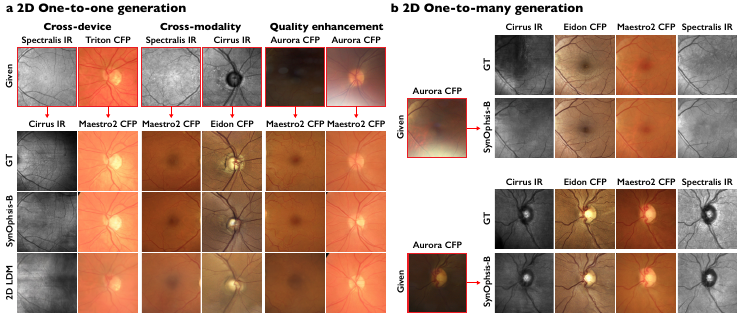}
  \caption{\textbf{Generation between 2D modalities.} (a) One-to-one generation across devices, across modalities and from a poor-quality photograph, with a macular and an optic-disc example for each.
  (b) Four images of one eye generated in one pass from one Aurora photograph, at the macula and at the optic disc.
  Given images are framed in red.
  In (a) the rows are the given image, the acquired target, SynOphsis-B and the 2D LDM.
  The rows of (b) are the acquired targets and SynOphsis-B.
  The 2D LDM generates one target per run and appears in (a) only.}
  \label{fig:app_cross2d}
\end{figure}

AI-READI acquires seven kinds of 2D image of each eye at one visit.
Color fundus photographs come from four cameras (the handheld Optomed Aurora, Topcon Maestro2, Topcon Triton and iCare Eidon), and infrared images come from three devices (Eidon, Zeiss Cirrus and Heidelberg Spectralis).
We register all seven kinds of image to a common $8.3$~mm macular field at $256\times256$.
Around the optic disc the data hold six of the seven kinds and lack the Eidon infrared image.
We register these six to the central $6$~mm of the Cirrus infrared image acquired with the optic-disc OCT.
This Cirrus infrared image is the en-face image paired with the optic-disc volumes in training.
We keep the participant split used throughout and use the eyes with at least two kinds of image.
These eyes are $1{,}719$ macular and $1{,}596$ optic-disc training eyes and $204$ macular and $188$ optic-disc test eyes.
Starting from SynOphsis-B, we fine-tune the model to generate any subset of an eye's images from any other subset.
The token sequence and the masking interface are unchanged, and the given images enter as clean tokens while the requested images are denoised.
As a baseline we fine-tune the conditional 2D LDM of the main comparisons on the same data.
The 2D LDM draws its training samples the same way and takes the given images through cross-attention.
Both models are trained first on the macular images and then on both regions.
Each training sample draws two to five of an eye's images.
At least one of these images serves as the condition, and at least one is left to be generated.
In the second stage each sample first draws the region and picks the optic disc with probability $0.6$.
Figure~\ref{fig:app_cross2d} shows examples in both regions.

We evaluate both models with PSNR, SSIM and D-LPIPS as in Tables~\ref{tab:cond_results} and~\ref{tab:app_cond_ssim}.
Each score is averaged over four samples per eye.
Intervals are $95\%$ bootstrap intervals over participants.
SynOphsis-B samples with the SDE sampler of Appendix~\ref{sec:app_eval}, and the 2D LDM samples with DDIM.
Both models use $100$ sampling steps in bfloat16.
The two references for each direction are the average image and the wrong eye.
The average image is the pixelwise mean of $600$ training images of the target camera in the same region and ignores the input.
The wrong eye scores the generated image against another participant's target image.

\input{tables/app_cross2d}

\begin{figure}[!htbp]
  \centering
  \includegraphics[width=\linewidth]{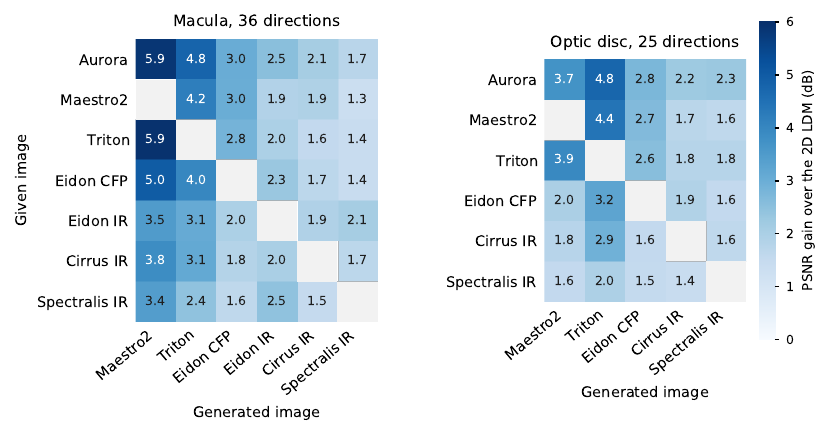}
  \caption{\textbf{PSNR gain of SynOphsis-B over the 2D LDM in every one-to-one direction.} Rows are the given image and columns are the generated image.
  The figure covers $36$ directions at the macula and $25$ around the optic disc.
  Each cell is the paired difference over the test eyes.
  SynOphsis-B has the higher PSNR in all $61$ directions, and the $95\%$ interval of every direction lies above zero.
  The handheld Aurora camera appears only as a given image.
  Gray cells mark the diagonal.}
  \label{fig:app_cross2d_all}
\end{figure}

Table~\ref{tab:app_cross2d} gives six representative directions per region.
At the macula, SynOphsis-B attains a higher PSNR than the 2D LDM in all $36$ one-to-one directions (Figure~\ref{fig:app_cross2d_all}).
The SSIM of SynOphsis-B is also higher in all $36$ directions, and its D-LPIPS is lower in $34$.
Each of these differences has an interval excluding zero.
In the other $2$ directions, the interval of the D-LPIPS difference includes zero.
These two directions generate the Eidon infrared image from the Cirrus and from the Spectralis infrared image.
Around the optic disc SynOphsis-B is better on all three metrics in all $25$ directions, and every interval excludes zero.
On color-photograph targets, SynOphsis-B exceeds the 2D LDM in PSNR by $1.6$ to $5.9$~dB at the macula and by $1.5$ to $4.8$~dB at the disc.
In all $33$ directions with a color-photograph target, SynOphsis-B also has a higher PSNR than the average image.
On macular infrared targets, SynOphsis-B has a higher PSNR than the average image in $5$ of $18$ directions.
The 2D LDM has a higher PSNR than the average image in none of these directions.
However, in D-LPIPS both models are closer to the macular infrared targets than the average image is.
The values are $6.4$ to $12.1$ for SynOphsis-B, $6.6$ to $13.3$ for the 2D LDM and $65.7$ to $87.9$ for the average image.
Around the disc SynOphsis-B has a higher PSNR than the average image in all $10$ infrared directions.
In every direction the generated image scores higher against its own eye's target than against another eye's.

From one Aurora photograph SynOphsis-B generates the Maestro2 and Eidon color photographs and the Cirrus and Spectralis infrared images in one pass (Figure~\ref{fig:app_cross2d}b).
Against generating each image alone, PSNR differs by at most $0.14$~dB (Table~\ref{tab:app_cross2d_multi}a).
The D-LPIPS difference has an interval excluding zero only for Maestro2 at the disc.
At the disc, the Maestro2 image generated in one pass has the lower D-LPIPS.
With Maestro2 as the target, the PSNR of SynOphsis-B rises by $1.9$~dB at the macula and $2.2$~dB at the disc from one to four given images (Table~\ref{tab:app_cross2d_multi}b).
The fourth image brings no measurable gain in either region.
At the macula the rise is concentrated in eyes whose first given image is infrared ($3.6$~dB).
Further images bring no measurable change at the macula when the first given image is a color photograph.
At the disc further images still add $1.4$~dB after a color photograph.

\input{tables/app_cross2d_multi}

\FloatBarrier

\section{Clinical utility of generated volumes}
\label{sec:app_utility}

We evaluate the clinical utility of volumes that SynOphsis-XL generates from a disease name.
We first test whether a generated volume shows the prompted disease, in a case study on glaucoma (Appendix~\ref{sec:app_utility_case}) and with diagnostic models trained on acquired volumes (Appendix~\ref{sec:app_utility_content}).
We then test whether such volumes can stand in for acquired volumes in the training data of a volumetric classifier with few acquired training volumes (Appendix~\ref{sec:app_utility_train}).

\subsection{Classifier, generated volumes and test sets}
\label{sec:app_utility_setup}

The classifier sorts thin OCT volumes of the internal cohort into normal, drusen, epiretinal membrane (ERM) and macular edema.
It fine-tunes one of three pretrained OCT encoders on $N$ acquired volumes per class with or without 100 generated volumes per class.
The three encoders are RETFound~\citep{zhou2023retfound}, VisionFM~\citep{qiu2024visionfm} and OCTCube~\citep{liu2024octcube}.
For each class, the classifier trains on volumes generated from a training caption that names only that disease (the prompt).
These volumes use text guidance 2 and seeds that no other class uses.
The 3D LDM baseline generates from the same captions with the defaults of its implementation.
Its implementation trains without condition dropout and samples at a guidance scale of 1, where the model draws from its text-conditional prediction.
Without condition dropout the model has no trained unconditional branch.
A guidance scale above 1 extrapolates from the unconditional branch, so we keep the default to make the comparison as fair as possible.
Conventional augmentation adds 100 copies of the acquired volumes per class.
The copies are flipped, shifted and rescaled in intensity, and noise is added to them.
The epoch is chosen by balanced accuracy on a validation split of acquired volumes, and ties are broken by validation AUROC.
The classifiers are tested on 725 held-out volumes of the internal cohort and on the 45 volumes of Duke14~\citep{srinivasan2014fully}.
The patients of these 725 volumes are absent from the training data of both the classifier and the generator.
We trained or selected no model on Duke14.
Duke14 has no ERM class, so its macro AUROC covers three classes.
We report macro AUROC averaged over three seeds, with 95\% intervals from 2000 bootstrap draws that resample the seed and the test volumes.
A difference between two classifiers is bootstrapped in the same way.
Each draw takes both classifiers at the same seed and scores both on the same resampled test volumes.

\subsection{Case study of inner retinal layer thinning in glaucoma}
\label{sec:app_utility_case}

\begin{figure}[!htbp]
  \centering
  \includegraphics{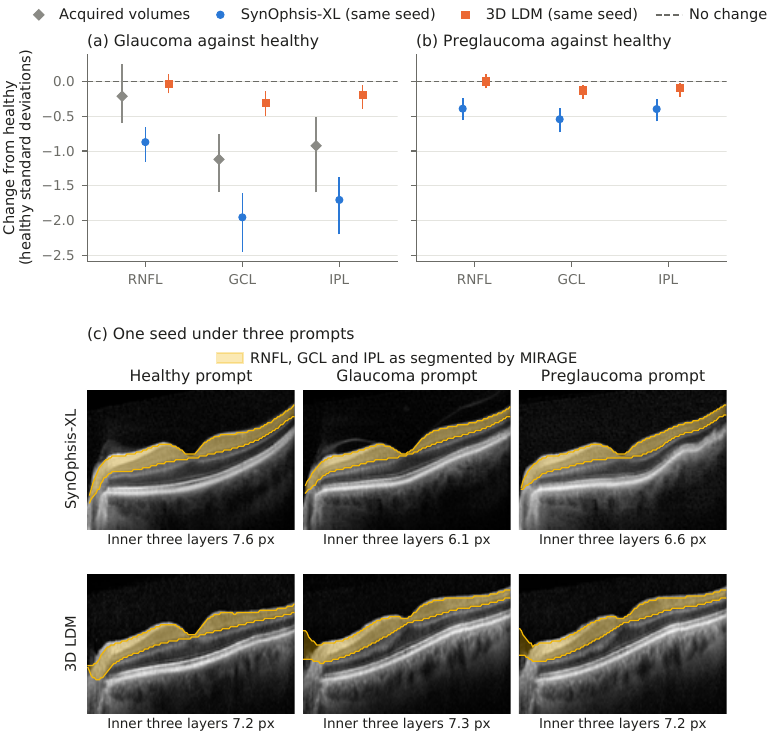}
  \caption{\textbf{Inner retinal layer thinning under a glaucoma prompt.} (a) Change in the thickness of the three innermost retinal layers from healthy, in units of the healthy group's standard deviation for that layer.
  For acquired volumes the change is between 82 glaucoma patients and 100 healthy patients of the held-out set.
  For each generator the change is between volumes generated from the same seed with the glaucoma prompt and with the healthy prompt.
  Each generator uses 100 seeds.
  Vertical lines are 95\% bootstrap intervals.
  (b) The same for the preglaucoma prompt against the healthy prompt.
  (c) The central B-scan of one seed under the three prompts.
  This seed has the median SynOphsis-XL GCL change of the 100 seeds.
  The shaded band is RNFL, GCL and IPL as segmented by MIRAGE.
  The number below each B-scan is the combined thickness of these three layers on that B-scan.
  Thickness is in pixels of MIRAGE's 128-pixel layer map.
  We name MIRAGE's layer classes by their top-to-bottom order on healthy volumes.}
  \label{fig:app_utility_glaucoma}
\end{figure}

Glaucoma is a diagnosis outside the four classes, and it thins the ganglion cell layer (GCL) and the inner plexiform layer (IPL).
We segment the central B-scans of each volume with MIRAGE~\citep{morano2025mirage} and measure the thickness of every layer.
On held-out acquired volumes, the GCL and IPL of 82 glaucoma patients are thinner on average than in 100 healthy patients.
The average difference is 1.12 healthy standard deviations for the GCL and 0.92 for the IPL.
The thickness of each layer separates the two groups with AUROC 0.79.
Switching the prompt of a seed from healthy to glaucoma thins the GCL and IPL of SynOphsis-XL's volumes by 1.95 and 1.70 standard deviations.
The same switch thins the GCL and IPL of the 3D LDM's volumes by 0.30 and 0.19 (Figure~\ref{fig:app_utility_glaucoma}a,c).
SynOphsis-XL's glaucoma volume has the thinner GCL in 97 of the 100 seeds and the thinner IPL in 95.
With a preglaucoma prompt, the three innermost layers of SynOphsis-XL's volumes thin by about a quarter to a half as much as with the glaucoma prompt.
These layers are the retinal nerve fiber layer (RNFL), the GCL and the IPL.
The three layers therefore become thinner from the healthy prompt through the preglaucoma prompt to the glaucoma prompt.
With the preglaucoma prompt the 3D LDM's three layers thin by 0.13 standard deviations or less (Figure~\ref{fig:app_utility_glaucoma}b).

\subsection{Recognition of the prompted disease by diagnostic models}
\label{sec:app_utility_content}

\begin{figure}[!htbp]
  \centering
  \includegraphics[width=\linewidth]{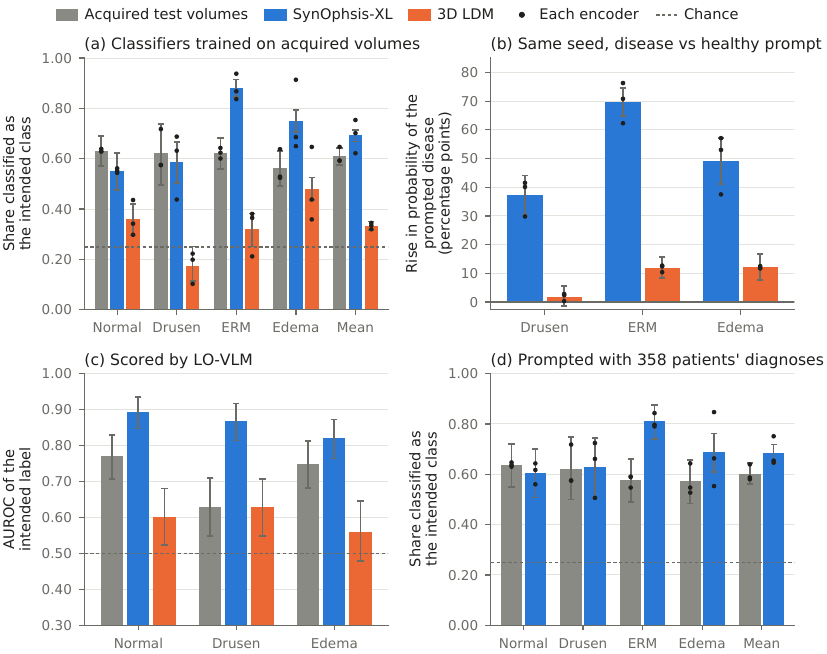}
  \caption{\textbf{Recognition of the prompted disease by diagnostic models.} (a) Share of volumes assigned to the intended class by classifiers trained on all acquired training volumes.
  The intended class is the prompt for a generated volume and the recorded diagnosis for a held-out acquired volume.
  (b) Rise in the same classifiers' probability for the prompted disease when the prompt of a seed is switched from healthy to the disease.
  The rise is averaged over 100 seeds.
  (c) AUROC of LO-VLM for the intended label against the other labels.
  This OCT vision-language model was trained by another group.
  LO-VLM has no ERM label.
  (d) The share in (a) for 358 held-out patients, for each patient's acquired volume and for a SynOphsis-XL volume generated from the patient's diagnoses.
  Bars are the mean of three encoders and dots show each encoder, except in (c), which has one model.
  The dashed line is chance, which is 0.25 for four classes and 0.5 for AUROC.
  Error bars are $95\%$ intervals of the bar from $2000$ bootstrap draws over the classifier seeds and the test volumes.
  The draws in (b) are over the $100$ seeds, and the draws in (d) are over the patients.
  Panel (c) has one model, so its draws are over the volumes alone.}
  \label{fig:app_utility_content}
\end{figure}

Classifiers trained on all 1{,}115 acquired training volumes call 62\% to 75\% of SynOphsis-XL's volumes the class they were generated for.
For the 3D LDM's volumes this share is 32\% to 35\%, and chance is 25\%.
The same classifiers call 59\% to 65\% of held-out acquired volumes their recorded diagnosis (Figure~\ref{fig:app_utility_content}a).
Each share is averaged over the four classes, and each range spans the three encoders.
Reading generated volumes with a classifier trained on acquired volumes is the GAN-test of \citet{shmelkov2018good}.
With SynOphsis-XL, switching the prompt of a seed from healthy to a disease raises these classifiers' probability of that disease by 30 to 76 percentage points.
The 3D LDM gives a rise of 0 to 13 percentage points (Figure~\ref{fig:app_utility_content}b).
For SynOphsis-XL, the two volumes of a seed are on average more similar to each other than to the volumes of other seeds.
The cosine similarity is 0.69 to 0.92 within a seed and 0.41 to 0.50 across seeds.
The prompt therefore changes the lesion and keeps the eye.
LO-VLM~\citep{haghighi2025lovlm} is an OCT vision-language model that another group trained on the public collection of \citet{kermany2018identifying} and on clinical collections of two other institutions, and it has no ERM label.
It separates SynOphsis-XL's normal, drusen and edema volumes by their prompt with AUROC 0.89, 0.87 and 0.82.
On held-out acquired volumes, LO-VLM has a lower AUROC of 0.77, 0.63 and 0.75.
For the 3D LDM's volumes, the AUROC is 0.56 to 0.63 (Figure~\ref{fig:app_utility_content}c).
For 358 held-out patients, we generate a SynOphsis-XL volume from each patient's own diagnosis list.
Averaged over the four classes, this volume is called the patient's diagnosis at least as often as the patient's acquired volume.
The shares are 65\% to 75\% for the generated volumes and 58\% to 64\% for the acquired volumes (Figure~\ref{fig:app_utility_content}d).
SynOphsis-XL's volumes also have a lower FVD than the 3D LDM's volumes in all four classes.
In each class the FVD is computed against the held-out acquired volumes of the prompted disease.
The FVD is 21.6 to 36.2 for SynOphsis-XL and 37.6 to 64.3 for the 3D LDM, and the interval of each difference excludes zero.

\subsection{Classifiers trained with generated volumes}
\label{sec:app_utility_train}

\begin{figure}[!htbp]
  \centering
  \includegraphics{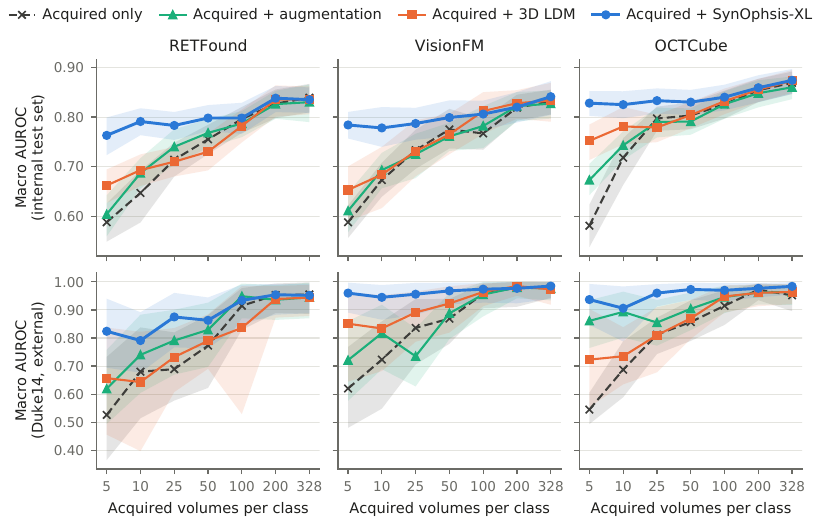}
  \caption{\textbf{Macro AUROC of the four-class classifier against the number of acquired training volumes per class}, on the internal test set (top) and the external Duke14 test set (bottom), for three pretrained encoders.
  The dashed line is a classifier trained on acquired volumes only.
  The other lines add 100 volumes per class, which are augmented copies of the acquired volumes or volumes generated by the 3D LDM or SynOphsis-XL.
  The horizontal axis is evenly spaced and not to scale.
  The last point is labeled 328 and uses all 1{,}115 acquired training volumes.
  No class has more than 328.
  Each point is the mean of three seeds.
  Shaded bands are $95\%$ intervals from $2000$ bootstrap draws over the seeds and the test set.
  The compared classifiers share seeds and test volumes, so their paired difference can exclude zero where two intervals overlap.}
  \label{fig:app_utility_n}
\end{figure}

With five acquired volumes per class, adding SynOphsis-XL's volumes raises internal macro AUROC from 0.588, 0.588 and 0.581 to 0.763, 0.784 and 0.828 for RETFound, VisionFM and OCTCube.
On Duke14 the same addition raises macro AUROC by 0.30, 0.34 and 0.39 (Figure~\ref{fig:app_utility_n}).
The gain shrinks as acquired volumes are added.
On the internal test set the gain is 0.024 to 0.043 at fifty per class and 0.001 to 0.011 at 200.
At every budget up to 200 per class, the gain is above zero with all three encoders.
With 100 acquired volumes per class, increasing the generated volumes from 100 to 400 per class raises internal AUROC by a further 0.006 to 0.010 with all three encoders.
SynOphsis-XL's volumes give a higher AUROC than the 3D LDM's volumes at every budget from five to fifty acquired volumes per class.
The difference favors SynOphsis-XL in all 24 comparisons across both test sets and all three encoders.
In 15 of these comparisons the interval of the difference excludes zero.
With five acquired volumes per class, SynOphsis-XL's volumes give a macro AUROC 0.08 to 0.13 higher than the 3D LDM's on the internal test set and 0.11 to 0.21 higher on Duke14 (Figure~\ref{fig:app_utility_n}).
Over acquired volumes alone, the 3D LDM's volumes give a gain whose interval excludes zero only at five or ten per class.
Augmentation to the same count gives a smaller gain than SynOphsis-XL's volumes in all 24 comparisons.
In 19 of these comparisons the interval of the difference excludes zero.
The generated volumes therefore add information that transformed copies of the acquired volumes do not add.

\begin{figure}[!htbp]
  \centering
  \includegraphics{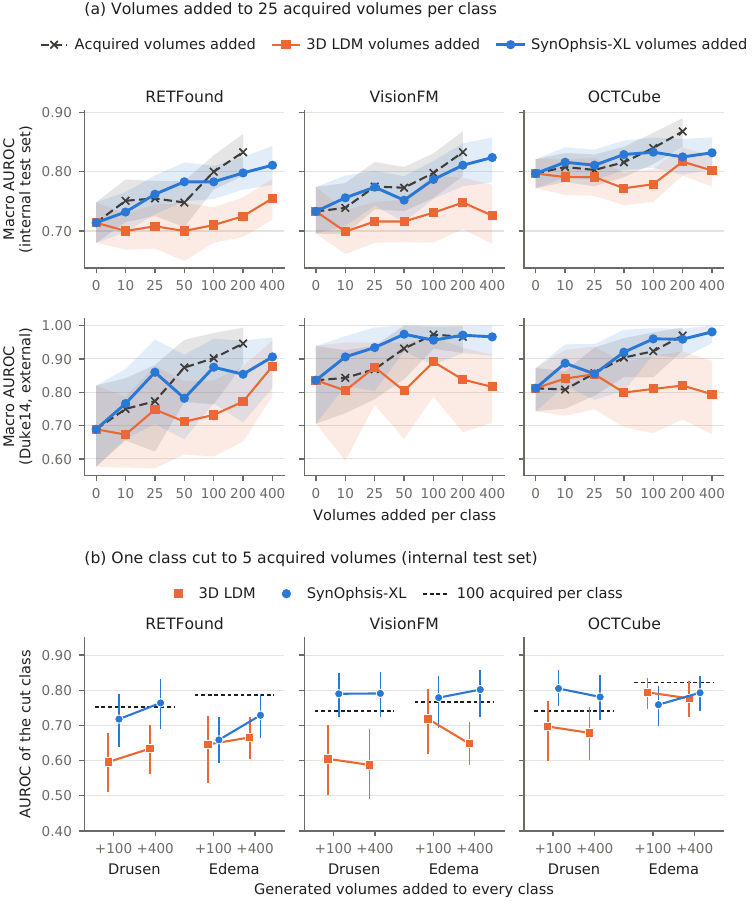}
  \caption{\textbf{Adding more volumes to a fixed acquired set.} (a) Macro AUROC of classifiers trained on 25 acquired volumes per class as more volumes are added to every class, on the internal test set (top) and Duke14 (middle).
  The added volumes are further acquired volumes (crosses, dashed), 3D LDM volumes (squares) or SynOphsis-XL volumes (circles).
  Further acquired volumes stop at 200 per class because some classes have no more.
  The horizontal axis is evenly spaced and not to scale.
  (b) AUROC of drusen or edema on the internal test set when that class is cut to five acquired volumes and every class receives 100 or 400 generated volumes.
  Squares are 3D LDM volumes and circles are SynOphsis-XL volumes.
  The dashed line is that class's AUROC in a classifier trained on 100 acquired volumes per class and no generated volume.
  Each point is the mean of three seeds.
  Shaded bands and vertical bars are $95\%$ intervals from $2000$ bootstrap draws over the seeds and the test set.
  The compared classifiers share seeds and test volumes, so their paired difference can exclude zero where two intervals overlap.}
  \label{fig:app_utility_dose}
\end{figure}

With 25 acquired volumes per class, most of the gain from SynOphsis-XL's volumes is already present at 100 generated volumes per class (Figure~\ref{fig:app_utility_dose}a).
For RETFound, VisionFM and OCTCube, internal macro AUROC is 0.732, 0.756 and 0.816 with 10 SynOphsis-XL volumes per class and rises to 0.783, 0.787 and 0.833 with 100.
From 100 to 200 or 400 per class, macro AUROC moves by $-0.020$ to $+0.037$ on either test set.
SynOphsis-XL's volumes give a higher AUROC than the 3D LDM's volumes at every count from 10 to 400 generated volumes per class.
The difference favors SynOphsis-XL in all 36 comparisons across both test sets and all three encoders.
In 23 of these comparisons the interval of the difference excludes zero.
Up to 100 per class, adding SynOphsis-XL's volumes gives about the same AUROC as adding the same number of acquired volumes.
The differences lie between $-0.092$ and $+0.087$.
Only one interval excludes zero, and it favors the generated volumes.
We then cut drusen or edema to five acquired volumes and give every class 100 or 400 SynOphsis-XL volumes.
The step from 100 to 400 changes the AUROC of the cut class by $-0.024$ to $+0.070$ on the two test sets.
At 400 per class, SynOphsis-XL's volumes give the cut class a higher AUROC than the 3D LDM's volumes in all 12 comparisons on the two test sets.
In 6 of these comparisons the interval of the difference excludes zero, and Figure~\ref{fig:app_utility_dose}b shows the internal test set.

\begin{figure}[!htbp]
  \centering
  \includegraphics[width=0.96\linewidth]{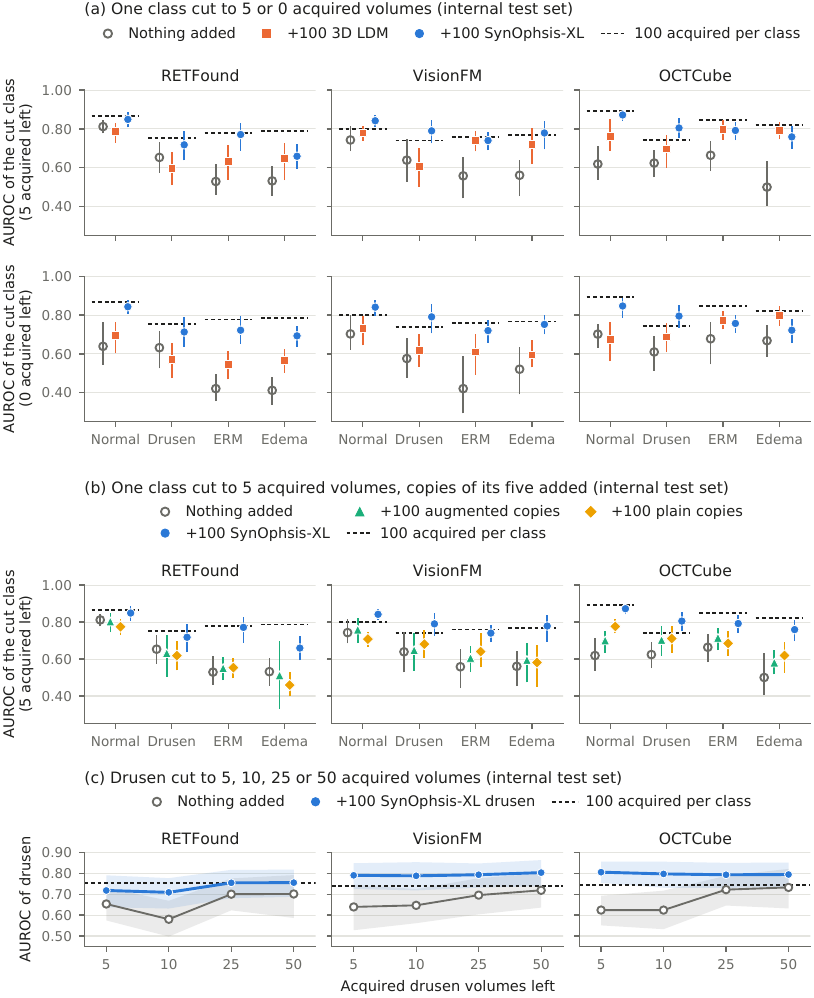}
  \caption{\textbf{One class cut to five or zero acquired volumes.} (a) AUROC of one class on the internal test set when that class is cut to five (top row) or zero (bottom row) acquired training volumes.
  The other three classes keep 100 acquired and 100 generated volumes each.
  Open circles add nothing to the cut class.
  Squares and filled circles add 100 volumes of the cut class from the 3D LDM or SynOphsis-XL.
  For the open circles, the other three classes take their generated volumes from SynOphsis-XL.
  For the squares and the filled circles, all four classes take their generated volumes from the same generator.
  (b) The cut class keeps five acquired volumes and the other three classes take SynOphsis-XL's volumes.
  Triangles and diamonds add to the cut class 100 augmented copies or 100 plain copies of its five acquired volumes.
  (c) AUROC of drusen when drusen alone is cut to 5, 10, 25 or 50 acquired volumes and the other classes are as in (b).
  The drusen class receives nothing or 100 of SynOphsis-XL's drusen volumes.
  Dashed lines mark the class's AUROC in a classifier trained on 100 acquired volumes per class and no generated volume.
  Each point is the mean of three seeds.
  Vertical bars and the shaded bands in (c) are $95\%$ intervals from $2000$ bootstrap draws over the seeds and the test set.
  The compared classifiers share seeds and test volumes, so their paired difference can exclude zero where two intervals overlap.}
  \label{fig:app_utility_rescue}
\end{figure}

We cut one class to five or zero acquired volumes while the other three keep 100 acquired and 100 generated volumes each.
Adding 100 of SynOphsis-XL's volumes to the cut class then raises its own AUROC in all 42 comparisons on the two test sets (Figure~\ref{fig:app_utility_rescue}a), and the interval excludes zero in 30.
When the 3D LDM supplies the volumes of all four classes, adding its volumes to the cut class raises the AUROC in 27 of the 42 comparisons, and the interval excludes zero in 17.
On the internal test set, the reference for the cut class is its AUROC in a classifier trained on 100 acquired volumes of every class.
After adding SynOphsis-XL's volumes, the class's AUROC lies between 0.127 below and 0.063 above this reference.
With the 3D LDM's volumes, the class's AUROC lies 0.021 to 0.230 below the reference.
When the cut class keeps five acquired volumes, adding 100 of SynOphsis-XL's volumes gives this class a higher AUROC than adding 100 augmented copies of the five volumes.
The difference favors SynOphsis-XL's volumes in all 21 comparisons on the two test sets.
In 14 of these comparisons the interval of the difference excludes zero.
Compared with adding 100 plain copies of the five volumes, SynOphsis-XL's volumes give the higher AUROC in 20 of 21 comparisons.
The interval of the difference excludes zero in 16 of these comparisons (Figure~\ref{fig:app_utility_rescue}b).
With drusen cut to 5, 10, 25 or 50 acquired volumes, adding 100 of SynOphsis-XL's drusen volumes raises drusen's AUROC on the internal test set by 0.054 to 0.181.
The AUROC rises with all three encoders in all 12 comparisons, and the interval of the difference excludes zero in 8 (Figure~\ref{fig:app_utility_rescue}c).

\begin{figure}[!htbp]
  \centering
  \includegraphics{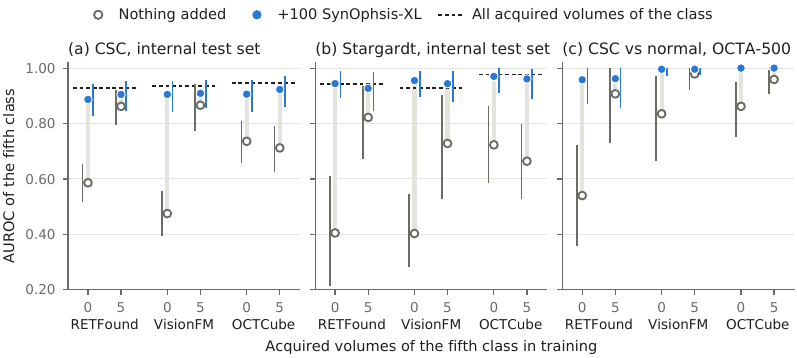}
  \caption{\textbf{AUROC of a fifth class that has zero or five acquired volumes in training.}
  The fifth class is central serous chorioretinopathy (CSC) or Stargardt disease.
  Open circles add nothing to the fifth class, and filled circles add 100 SynOphsis-XL volumes generated from its prompt.
  The other four classes keep 100 acquired and 100 generated volumes each.
  (a) CSC and (b) Stargardt disease on the internal test set.
  Stargardt AUROC is averaged over patients.
  The dashed lines in (a) and (b) are classifiers trained on every acquired volume of the fifth class, 100 acquired volumes of each other class and no generated volume.
  (c) CSC against normal on OCTA-500 (Optovue).
  Each point is the mean of three seeds.
  A gray stem joins the two circles of each setting, and the vertical bars beside them are $95\%$ intervals from $2000$ bootstrap draws over the seeds and the test set.
  The compared classifiers share seeds and test volumes, so their paired difference can exclude zero where two intervals overlap.}
  \label{fig:app_utility_fifth}
\end{figure}

Generated volumes also let the classifier recognize a disease outside the four classes.
We add central serous chorioretinopathy (CSC) or Stargardt disease as a fifth class with no acquired training volume and generate 100 SynOphsis-XL volumes from the class's prompt.
On the internal test set the generated volumes raise the fifth class's own AUROC by 0.17 to 0.43 for CSC and by 0.25 to 0.55 for Stargardt disease.
The resulting AUROC lies between 0.042 below and 0.028 above the AUROC of a classifier trained on every acquired volume of the class (Figure~\ref{fig:app_utility_fifth}a,b).
With five acquired volumes of the class, the generated volumes still raise its AUROC in all six comparisons.
Stargardt AUROC is averaged over patients, since one of its eight test patients contributes most of its volumes.

\begin{figure}[!htbp]
  \centering
  \includegraphics{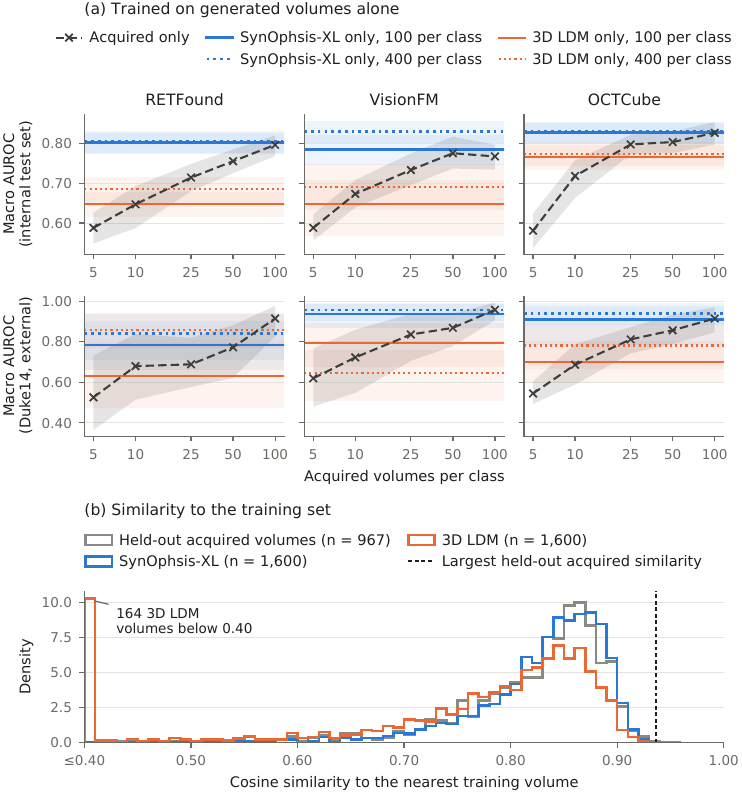}
  \caption{\textbf{Classifiers trained on generated volumes alone, and similarity to the training set.} (a) Macro AUROC of classifiers trained on 100 (solid) or 400 (dotted) generated volumes per class and no acquired volume.
  Horizontal lines show these classifiers, and crosses show classifiers trained on acquired volumes only.
  The top row is the internal test set and the bottom row is Duke14.
  (b) Cosine similarity of each volume to its nearest labeled volume in the generator's training data, for the 967 held-out acquired test and validation volumes and for generated volumes.
  Voxels are averaged to 21$\times$56$\times$56 before the comparison.
  Similarities below 0.4 are counted in the first bin, which holds 164 3D LDM volumes and no other volume.
  The dashed line marks the largest similarity of any held-out acquired volume.
  In (a), shaded bands are $95\%$ intervals from $2000$ bootstrap draws over the seeds and the test set.
  The compared classifiers share seeds and test volumes, so their paired difference can exclude zero where two intervals overlap.}
  \label{fig:app_utility_synonly}
\end{figure}

GAN-train is the counterpart of the GAN-test in \citet{shmelkov2018good}.
This protocol trains a classifier on generated volumes alone and tests it on acquired volumes (Figure~\ref{fig:app_utility_synonly}a).
On the internal test set, a classifier trained only on 100 SynOphsis-XL volumes per class matches a classifier trained on 100 acquired volumes per class.
The differences are +0.005, +0.018 and +0.000 for RETFound, VisionFM and OCTCube.
With 400 generated volumes per class the differences are +0.008, +0.063 and +0.003.
Trained on the 3D LDM's volumes alone at 100 per class, a classifier falls between classifiers trained on five and on twenty-five acquired volumes per class on both test sets.
At 400 per class the same holds on the internal test set.
To check whether the generators copy their training volumes, we measure how close each volume lies to its nearest training volume (Figure~\ref{fig:app_utility_synonly}b).
None of the 1{,}600 volumes of either generator lies closer to its nearest training volume than the closest held-out acquired volume does.

\begin{figure}[!htbp]
  \centering
  \includegraphics{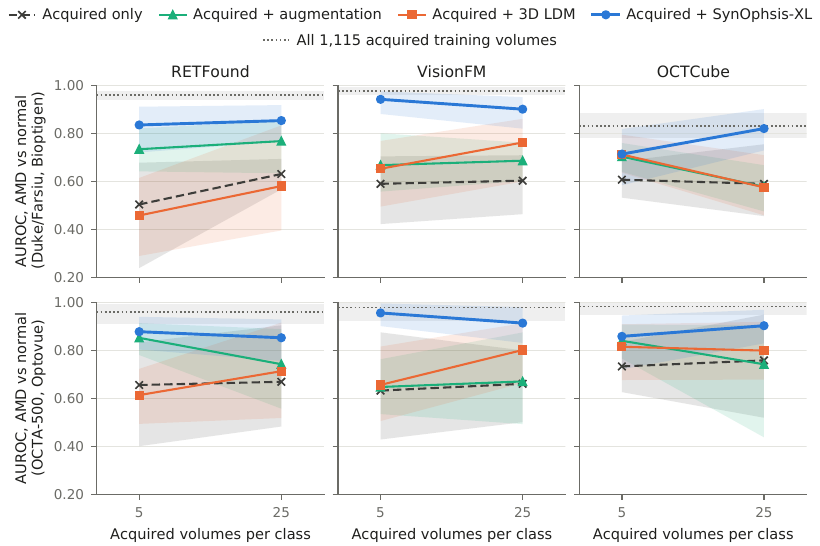}
  \caption{\textbf{AUROC for AMD against normal on Duke/Farsiu (Bioptigen, top) and OCTA-500 (Optovue, bottom).}
  These two sets come from scanners of two other vendors.
  Classifiers are trained on five or twenty-five acquired volumes per class, alone or with 100 volumes per class from augmentation, the 3D LDM or SynOphsis-XL.
  The dotted line is a classifier trained on all 1,115 acquired training volumes.
  Each point is the mean of three seeds.
  Shaded bands are $95\%$ intervals from $2000$ bootstrap draws over the seeds and the test set.
  The band around the dotted line is gray.
  The compared classifiers share seeds and test volumes, so their paired difference can exclude zero where two intervals overlap.}
  \label{fig:app_utility_ext}
\end{figure}

Because Duke14 and the internal cohort are both acquired on Heidelberg Spectralis, we also test the classifiers on two public sets from other vendors.
The two sets are Duke/Farsiu~\citep{farsiu2014quantitative} (Bioptigen; 115 normal, 269 AMD) and the 6\,mm subset of OCTA-500~\citep{li2024octa500} (Optovue; 91 normal, 43 AMD, 14 CSC).
Each classifier scores AMD against normal by its drusen logit minus its normal logit.
With five or twenty-five acquired volumes per class, adding SynOphsis-XL's volumes gives a higher AUROC than each of three alternatives in all 12 comparisons.
Against acquired volumes alone and against adding the 3D LDM's volumes, the interval of the difference excludes zero in 8 of the 12.
Against augmentation it excludes zero in 5.
The gain over acquired volumes alone is 0.11 to 0.35 (Figure~\ref{fig:app_utility_ext}).
On OCTA-500, the fifth-class classifiers trained without any acquired CSC volume separate CSC from normal with AUROC 0.96 to 1.00 when their training includes generated CSC volumes.
Without the generated CSC volumes, the AUROC is 0.54 to 0.86 (Figure~\ref{fig:app_utility_fifth}c).

\FloatBarrier

\section{Implementation details}
\label{sec:app_model_details}

\subsection{Ophthalmic DINOv3 encoder}
\label{sec:app_dino}

The representation-alignment teachers are two DINOv3-Large~\citep{simeoni2025dinov3} encoders pretrained on ophthalmic images.
One encodes 2D images and the other encodes volumes, and both stay frozen during diffusion training.

\paragraph{Pretraining corpora.}
The two teachers are pretrained on different subsets of one ophthalmic image collection, and every evaluation split used in this paper is held out from both subsets.
The 2D teacher sees $2{,}900{,}649$ images, of which $2{,}148{,}182$ are OCT B-scans, $308{,}322$ color fundus photographs, $221{,}828$ infrared photographs, $88{,}572$ fluorescein angiograms, $65{,}280$ autofluorescence images, $30{,}794$ indocyanine green angiograms and $37{,}671$ en-face OCTA projections.
It contains no OCTA volumes, no anterior-segment OCT, no MRI and no external eye or slit-lamp photography.

The 3D teacher continues from the 2D teacher on a larger subset of $15{,}614{,}117$ images that adds the volumetric material.
This subset holds $11.32$M OCT B-scans, $2.41$M OCTA frames, $1.00$M infrared photographs, $0.41$M color fundus photographs, $0.12$M fluorescein angiograms, $0.098$M corneal images, $0.081$M autofluorescence images, $0.053$M indocyanine green angiograms, $0.057$M external eye photographs, $0.042$M en-face OCTA projections, $0.011$M orbital MRI slices, $0.0067$M anterior-segment OCT B-scans, and smaller sets of iris, slit-lamp and ultrasound images.
Both subsets include images of the internal cohort and of AI-READI, as well as public per-modality datasets.
Most of these images are single OCT B-scans or OCTA frames, so one volume contributes many images.

\paragraph{Pretraining recipe.}
The 2D ophthalmic run continues the public DINOv3 ViT-L/16 checkpoint pretrained on LVD-1689M, and the 3D run continues the 2D teacher.
Both runs train all weights.
The objective is the standard DINOv3 pairing of a DINO head and a separate iBOT head.
Each head has $131{,}072$ prototypes, a $384$-dimensional bottleneck and three layers of hidden width $2{,}048$.
The objective also uses Sinkhorn--Knopp centering, a KoLeo regularizer at weight $0.1$, and iBOT masking of half the samples at a mask ratio drawn in $[0.1, 0.5]$.
Each image gives two global crops at $256\times256$ over scale $[0.32, 1.0]$ and eight local crops at $112\times112$ over $[0.05, 0.32]$.
Horizontal flips are disabled, because laterality is part of the anatomy and a mirrored image of a right eye resembles a left eye.
AdamW runs at a peak learning rate of $5\times10^{-5}$, weight decay $0.04$, layerwise decay $0.9$, patch-embedding learning-rate multiplier $0.2$, gradient clipping at $10$, EMA momentum $0.994$ and teacher temperature warming from $0.04$ to $0.07$, in bfloat16.

\paragraph{The 3D teacher.}
The 3D teacher uses the same ViT-L/16 architecture as the 2D teacher and applies it to groups of B-scans.
A volume \(B\times1\times D\times H\times W\) is reshaped to \(BD/3\times3\times H\times W\), so each group of three consecutive B-scans occupies the three input channels of one ordinary 2D forward pass.
The per-group patch tokens are flattened back along the B-scan axis.
This groupwise reshaping gives the alignment loss one token axis to work along.
If the 3D teacher returns \(N\) patch tokens per group of three B-scans, the features are reshaped as \(B\times(D/3)\times N\times d_e\) and the group and patch axes flattened into \(B\times((D/3)N)\times d_e\).
The 3D teacher's weights come from a separate DINOv3 pretraining run, so the two teachers share the architecture and differ in their weights.
That run initializes from the 2D teacher's weights and continues on a larger subset of the same collection, with the same objective and schedule.

\subsection{Latent space and preprocessing}
\label{sec:app_latent}

\paragraph{Latent space.}
SynOphsis and the SiT variants operate in the latent space of the frozen, MSE-fine-tuned Stable Diffusion VAE.
It maps a $256\times256$ image to a $32\times32$ latent with four channels and uses its standard latent scaling of $0.18215$.
Grouping happens in pixel space, before the encoder.
Three neighboring B-scans are stacked as the three input channels of one VAE call.
A 60-B-scan volume is encoded as 20 three-channel inputs and becomes 20 latent slices, and a 240-B-scan volume becomes 80.
The VAE's 2D convolutions therefore mix the three B-scans of a group directly.

\begin{figure}[!htbp]
  \centering
  \includegraphics[width=\linewidth]{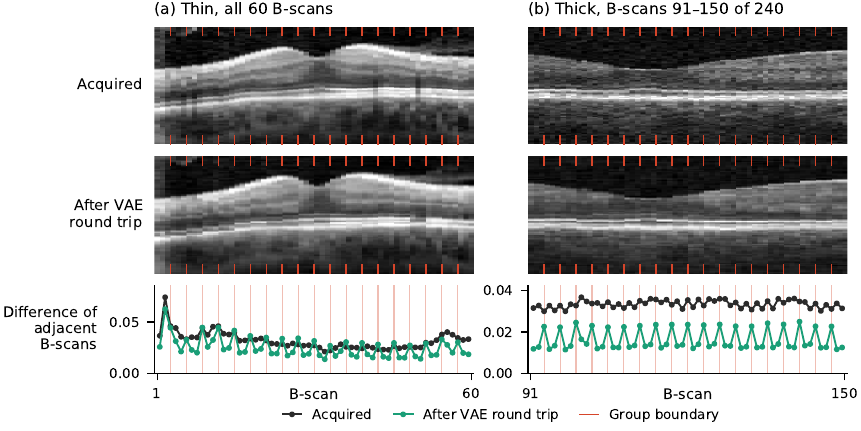}
  \caption{\textbf{One volume per protocol before and after the VAE round trip, in a section across the B-scans.} Each section takes the central column of every B-scan and is cropped in depth to the retina.
  Depth runs down, and the B-scans run from left to right.
  Red ticks mark the group boundaries, after every third B-scan.
  (a) A thin volume, all $60$ B-scans.
  (b) A thick volume, B-scans $91$ to $150$ of $240$.
  The bottom row is the mean absolute difference between each pair of adjacent B-scans of the same volume, on intensities in $[0,1]$.
  In each volume, the shift that the round trip adds at group boundaries is near the median for the held-out volumes of its protocol.}
  \label{fig:app_vae_example}
\end{figure}

\begin{figure}[!htbp]
  \centering
  \includegraphics[width=\linewidth]{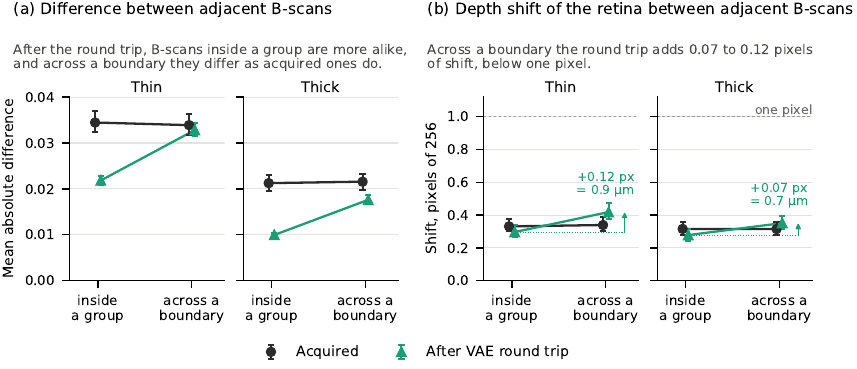}
  \caption{\textbf{Continuity across VAE group boundaries in the 100 held-out volumes per protocol, before and after the VAE round trip.} Each line joins the pairs of adjacent B-scans inside a group to the pairs across a group boundary, so a flat line means the boundary changes nothing.
  (a) Mean absolute difference between adjacent B-scans, on intensities in $[0,1]$.
  After the round trip, pairs inside a group differ less than acquired pairs, and pairs across a boundary differ no more than acquired pairs do.
  (b) Shift of the whole retina in depth between adjacent B-scans, in pixels of the $256$-pixel depth grid.
  One pixel is $7.5$~$\mu$m on thin volumes and $7.8$ to $10.2$~$\mu$m on thick.
  After the round trip, pairs across a boundary shift $0.12$ pixels more than pairs inside a group on thin volumes and $0.07$ pixels more on thick.
  The dashed line marks one pixel.
  Points are means over the $100$ volumes per protocol, with $95\%$ bootstrap intervals.}
  \label{fig:app_vae_boundary}
\end{figure}

\paragraph{Continuity across group boundaries.}
We test whether encoding three B-scans together leaves a discontinuity where two groups meet.
The test uses $100$ held-out thin volumes and $100$ held-out thick volumes from Table~\ref{tab:app_vae_recon}.
We compare each volume before and after the VAE round trip.
In a thin volume, $19$ of the $59$ pairs of adjacent B-scans straddle a group boundary.
A thick volume has $239$ such pairs, and $79$ of them straddle a group boundary.
Across a group boundary, reconstructed neighbors differ by no more than acquired neighbors do.
On intensities in $[0,1]$, the mean absolute difference is $0.033$ against $0.034$ on thin volumes and $0.018$ against $0.022$ on thick (Figure~\ref{fig:app_vae_boundary}a).
Inside a group, the three B-scans encoded together come back more alike than acquired neighbors.
Their mean absolute difference is $0.022$ against $0.034$ on thin volumes and $0.010$ against $0.021$ on thick.
The round trip therefore gives the differences between adjacent B-scans a period of three.
The period comes from smoothing within a group, and pairs across a boundary stay at or below the acquired level.
In one volume per protocol (Figure~\ref{fig:app_vae_example}), the retinal layers continue across every group boundary both before and after the round trip.
After the round trip, the difference between adjacent B-scans falls inside each group and rises again at each boundary.
We also measure how far the retina shifts in depth between adjacent B-scans by aligning their depth profiles column by column.
In acquired volumes the shift is $0.3$ pixels of the $256$-pixel depth grid.
This shift is the same inside a group and across a boundary.
After the round trip, pairs across a boundary shift $0.12$ pixels more than pairs inside a group on thin volumes and $0.07$ pixels more on thick (Figure~\ref{fig:app_vae_boundary}b).
These differences are about $0.9$ and $0.7$~$\mu$m.
The inner limiting membrane and the retinal pigment epithelium jump $0.3$ to $0.5$ pixels more across a group boundary.
This extra jump is $2$ to $4$~$\mu$m.
For comparison, one pixel of the depth grid is $7.5$ to $10.2$~$\mu$m.
All of these shifts are below one pixel and below the $5$ to $8$~$\mu$m axial resolution of the scanners.

\paragraph{Volume standardization.}
Volumes are resampled along the B-scan axis to a fixed number of B-scans by linear interpolation between neighboring B-scans.
The fixed number is $60$ for the thin protocol and $240$ for the thick protocol.
The first and last acquired B-scans are kept, and the interior B-scans are blended.
Thin volumes with fewer B-scans than the target are excluded, and thick volumes are resampled in either direction.
B-scans are resized in-plane to $256\times256$ bicubically and center-cropped.

\paragraph{Intensity normalization.}
Intensities are min--max normalized to $[0,1]$ against the data's own extremes, with no dataset-level statistics.
The scope of the normalization depends on the acquisition.
The extremes are taken over the whole volume for the thick cohort and over each B-scan for the thin cohort.
Most thick volumes come from Topcon and Zeiss devices.
Their detectors differ from the Heidelberg Spectralis of the thin cohort in gain and in how much of the dynamic range a single frame occupies.
Each cohort therefore needs its own scope.
Within each cohort every volume is normalized the same way, and the shape-specific embedders let one model take both cohorts.

\paragraph{Paired en-face images.}
The data manifest fixes which 2D image belongs to a volume.
The same-eye and same-visit constraints are therefore settled before training, and so is any ambiguity between candidates.
The paired en-face image is registered to the volume before use.
OCT DICOMs record where each B-scan falls on the en-face image, and the first and last B-scans therefore delimit the region the volume swept.
For the internal volumes the four corners of this region define a perspective transform, and we warp the en-face image through it so that the region fills the $256\times256$ frame.
The en-face images of AI-READI come at several fields of view.
For AI-READI we therefore take the region from the acquisition geometry, so that every field of view is handled the same way.
The region is then a box centered on the image, and its side in pixels is the field of view in millimeters divided by the DICOM pixel spacing.
A pixel of the en-face image and the matching column of the matching B-scan then refer to the same retinal location.
A mask records which pixels fall inside the source image, since the warp can reach beyond it.
If no pair exists, or the location metadata is missing, the 2D input is zeroed and flagged absent.
The loss terms that involve the 2D input are skipped for that sample, and the volume is kept.
The volume-only conditional tasks therefore run on the same checkpoints as the paired tasks.

\subsection{Model and optimization settings}
\label{sec:app_impl}

\begin{table}[t]
\centering
    \caption{Model configurations.
    Table~\ref{tab:app_sizes} gives parameter counts measured from the evaluated checkpoints.}
\label{tab:app_model}
{\footnotesize
\begin{tabular}{@{}lcccc@{}}
\toprule
Model & Depth & Hidden & Heads & Patch \\
\midrule
SiT-B/2 & 12 & 768 & 12 & 2 \\
\textbf{SynOphsis-B/2} & 12 & 768 & 12 & 2 \\
SiT-XL/2 & 28 & 1152 & 16 & 2 \\
\textbf{SynOphsis-XL/2} & 28 & 1152 & 16 & 2 \\
\bottomrule
\end{tabular}
}
\end{table}

\begin{table}[t]
\centering
    \caption{Optimization settings, as passed in the training scripts.
    Both scales share every value in this table, and batch composition and hardware are given in the text.}
\label{tab:app_optim}
{\footnotesize
\begin{tabular}{@{}lcc@{}}
\toprule
Setting & SynOphsis-B & SynOphsis-XL \\
\midrule
Learning rate & \multicolumn{2}{c}{$5\times10^{-5}$} \\
Precision & \multicolumn{2}{c}{fp16} \\
Optimizer & \multicolumn{2}{c}{AdamW, weight decay $0$} \\
Image resolution / patch & \multicolumn{2}{c}{$256$ / $2$} \\
Alignment loss weight & \multicolumn{2}{c}{$0.5$} \\
Alignment layer $\ell_{\mathrm{rep}}$ (SiT block) & \multicolumn{2}{c}{$8$} \\
\bottomrule
\end{tabular}
}
\end{table}

\paragraph{Training recipe.}
{\color{black}
SynOphsis trains one 3D-aware SiT on all of its modalities and dimensionalities at once.
The training set holds $4.75$ million 2D images of fourteen modalities and the thin, thick and OCTA volumes of Appendix~\ref{sec:app_data}, and each global batch combines volumes and 2D images (sizes below).
Every input passes through the frozen VAE, and a volume enters it three neighboring B-scans at a time (Appendix~\ref{sec:app_latent}).
A sample may observe a subset of its latent slices or its paired en-face image, so every conditioning task of Section~\ref{sec:method} is trained with the same weights.
The objective is the interpolant loss on the generated tokens of every branch, plus the same-branch, paired and cross-dimensional alignment terms against the two ophthalmic DINOv3 teachers (Appendix~\ref{sec:app_dino}).
Metadata and text are each dropped with probability $0.1$, so the model also learns the unconditional branch that guidance uses.
SynOphsis-B and -XL share this recipe, and the SiT-B and SiT-XL variants use it with the joint tokens removed.
}

\paragraph{Optimization and hardware.}
SynOphsis-B and SynOphsis-XL have the same depth, width and number of attention heads as SiT-B/2 and SiT-XL/2 (Table~\ref{tab:app_model}).
Both scales use AdamW at $5\times10^{-5}$ on a cosine schedule after a $1{,}000$-step warmup, fp16, and no weight decay (Table~\ref{tab:app_optim}).
SynOphsis-XL trains on a global batch of $32$ volumes and $256$ 2D images with two gradient accumulation steps, and SynOphsis-B on $16$ volumes and $128$ 2D images with no accumulation.
Alignment coefficients are $\lambda_{same}=\lambda_{p}=\lambda_{cross}=0.5$ and the paired-2D denoising coefficient is $1.0$.
At both scales the selected layer \(\ell_{\mathrm{rep}}\) is the eighth SiT block.
Training runs on $32$ A100-40GB GPUs under a distributed launcher for up to $300{,}000$ steps.
The volume branch runs at $256\times256$ resolution with patch size two.
We estimate the compute budget at up to $8{,}000$ GPU hours.
Elapsed time on a shared cluster might be several times longer.

\paragraph{Sampler.}
The sampler and guidance settings are the same as in Appendix~\ref{sec:app_eval}.

\subsection{Baseline configurations}
\label{sec:app_baselines}

\paragraph{2D LDM.}
The 2D LDM is a latent diffusion model~\citep{rombach2022highresolution} in the original authors' codebase.
The first stage is a frozen VQ-$f4$ autoencoder at $256\times256$.
The U-Net denoiser has $128$ base channels, multipliers $(1,2,4,4)$, two residual blocks per resolution and spatial-transformer cross-attention at strides $2$, $4$ and $8$.
Conditioning is a jointly trained class-and-text embedder over the modality labels.
The 2D LDM is trained on \emph{the same} 2D corpus, table of images and split as our models.
Unlike our models, it sees no volumes at all.
In contrast, the conditional variant of the 2D LDM in Table~\ref{tab:cond_2d_results} generates the en-face image from the observed B-scans through cross-attention.

\paragraph{3D LDM.}
The 3D LDM runs Medical Diffusion~\citep{khader2023medicaldiffusion} as a two-stage pipeline.
The first stage is a 3D VQ-GAN over the raw volume, and the second stage is a DDPM over its latent grid.
The DDPM uses a 3D U-Net denoiser at $128$ base channels, multipliers $(1,2,4,4)$, eight attention heads, $200$ diffusion steps and an $L_1$ objective.
Two separate models are trained, one per protocol, because the two protocols differ in the number of B-scans.
The thin volumes enter at $60$ B-scans and the thick volumes at $240$.
The first stage reduces both kinds of volume to a $15\times64\times64$ latent grid.
The thin model trains on the same table of the internal volumes as our models.
Both 3D LDM models are evaluated against the same reference volumes as every other model in Table~\ref{tab:uncond_results}.
Each protocol's model has two conditional variants.
3D LDM Ctrl takes the observed slices through a ControlNet, and 3D LDM Cross takes the en-face image through cross-attention.

\paragraph{Plain SiT.}
The plain SiT rows are our own model with the joint tokens removed.
They use the same code, the same three data tables, and the same optimizer, learning rate, schedule, precision, and batch composition as the joint-token models at the matching scale.
They build a separate sequence for each branch, and therefore lack the loss terms that exist only when a volume and its paired en-face image share a sequence.

\paragraph{Model sizes.}
Table~\ref{tab:app_sizes} counts the parameters that are actually sampled from.
The count excludes the frozen autoencoder, the frozen text encoder and the alignment heads.
The alignment heads are used to compute \(\mathcal{L}_{\text{REPA}}\) and are discarded at sampling time.
In Table~\ref{tab:uncond_results} the baseline closest in size is the 2D LDM.
Its $169.6$M parameters are within fifteen percent of the parameter count of SynOphsis-B.
The 2D LDM spends them on 2D images alone, while SynOphsis-B covers eleven 2D modalities and three volume protocols with a similar number.

The last four rows set each SynOphsis model beside the plain SiT of its size.
Joint tokenization adds three embedding tables for the token type, the modality of the paired en-face image and whether that image is observed.
At XL scale the tables hold $21{,}888$ parameters against a backbone of $918$M, and at B scale they hold $14{,}592$ against $197$M.
These counts are $0.002\%$ of the XL backbone and $0.007\%$ of the B backbone.
The two models in each pair therefore have the same capacity to within a hundredth of a percent.
Their comparison in Table~\ref{tab:uncond_results} measures the sequence construction together with the loss terms that this construction allows.

\begin{table}[t]
\centering
    \caption{Parameters in the sampling path, counted from the evaluated checkpoints.
    Frozen autoencoders are listed separately and are not counted in the sampled parameters of any model.
    Alignment heads are excluded from the counts of our models because they are not used at sampling time.}
\label{tab:app_sizes}
{\footnotesize
\renewcommand{\arraystretch}{0.88}
\begin{tabular}{@{}lrr@{}}
\toprule
Model & Sampled parameters & Frozen autoencoder \\
\midrule
3D LDM (thin) & $82{,}381{,}064$ & $1{,}530{,}345$ \\
3D LDM (thick) & $82{,}381{,}064$ & $6{,}105{,}561$ \\
2D LDM & $169{,}608{,}861$ & $55{,}322{,}782$ \\
\midrule
SiT-B & $197{,}231{,}712$ & SD-VAE \\
SynOphsis-B & $197{,}246{,}304$ & SD-VAE \\
SiT-XL & $917{,}759{,}328$ & SD-VAE \\
SynOphsis-XL & $917{,}781{,}216$ & SD-VAE \\
\bottomrule
\end{tabular}
}
\end{table}

\paragraph{Differences between SynOphsis and the 3D LDM.}
The 3D LDM baseline and our model differ in several components.
The baseline follows Medical Diffusion~\citep{khader2023medicaldiffusion} and is a discrete-time convolutional U-Net over a native 3D VQ-GAN latent without representation alignment.
Ours is a continuous-time interpolant transformer over slice-wise SD-VAE latents with \(\mathcal{L}_{\mathrm{REPA}}\).
Transport, backbone, autoencoder, training objective \emph{and scale} differ together.
The baseline's denoiser has $82$M parameters.
SiT-B has $197$M parameters, and the XL models have $918$M (Table~\ref{tab:app_sizes}).
The $3.28$~dB of SiT-B Ctrl over 3D LDM Ctrl therefore measures the replacement of the whole stack under identical conditioning.
We do not attribute it to any one component.
REPA~\citep{yu2024repa} aligns an intermediate representation to a pretrained encoder to accelerate convergence, and we follow it with an ophthalmic encoder as the target.
We do not claim a direct gain in final quality from the REPA alignment.
However, we found that the alignment substantially reduces the GPU hours that our model needs to reach a similar quality.
The alignment is therefore part of our standard objective.

\paragraph{The two internal conditioning variants.}
\textbf{SiT-B Ctrl} copies the backbone into a parallel control branch of the same depth and injects it through linear projections whose weights and biases are zero-initialized, so the branch contributes nothing at initialization.
The observed-frame mask enters as a per-slice condition channel, following SparseCtrl~\citep{guo2023sparsectrl}.
\textbf{SiT-B Inpaint} adds cross-attention blocks whose keys and values are a linear projection of the ophthalmic DINOv3 encoding of the paired en-face image.
It performs sparse 3D inpainting by holding the observed latent slices clean throughout denoising.
Both keep the backbone unchanged, so they isolate how conditioning enters.

\subsection{Generation time}
\label{sec:app_latency}

Table~\ref{tab:latency} reports generation time on an H100 and an A4000 for every model of Table~\ref{tab:uncond_results} and for SiT-B Ctrl and SiT-B Inpaint.
On an H100, SynOphsis-B produces a $256^2$ image in $0.64$~s against $2.38$~s for the 2D LDM.
It produces a 60-B-scan volume with its paired en-face image in $1.48$~s against $2.99$~s for the 3D LDM, which generates the volume without the en-face image.
Decoding the en-face image accounts for $0.0084$~s.
On thin volumes SynOphsis-B is $7.8\%$ faster than the same backbone with the joint tokens removed, and it produces one output more.
On the same volumes it is two to three times faster than SiT-B Ctrl and SiT-B Inpaint.
SynOphsis-XL takes $5.35$~s against the 3D LDM's $2.99$~s.
The extra time is the price of the larger model behind SynOphsis-XL's results in Table~\ref{tab:cond_results}.
The A4000 columns are about two to five times slower, and every ordering between a SynOphsis model and an LDM baseline is the same on both GPUs.

\input{tables/latency}

\section{Extended related work}
\label{sec:app_related}

\paragraph{2D ophthalmic generation.}
Most 2D ophthalmic generation targets data augmentation for a downstream segmentation or grading task, and its conditioning is accordingly an annotation of the image being generated.
Our conditional tasks supply no mask or grade of the image being generated, so these methods cannot be run as baselines here.

\paragraph{Cascaded latent diffusion for OCT volumes.}
CA-LDM~\citep{huang2024caldm} synthesizes $512^3$ OCT volumes within 24\,GB using cascaded latent diffusion and a non-holistic autoencoder.
Its released implementation takes the perceptual loss, the codebook and the VQ-GAN of Medical Diffusion~\citep{khader2023medicaldiffusion} and extends the VQ-GAN.
Its non-holistic autoencoder is therefore an extension of the Medical Diffusion VQ-GAN.
CA-LDM releases no weights, and its published model was trained on OCTA-500.
Running that model here would compare our models against a checkpoint fitted to a different corpus.
Medical Diffusion is the non-cascaded formulation that CA-LDM builds on.
We therefore train Medical Diffusion on our corpus with the same preprocessing and budget as our models, and Appendix~\ref{sec:app_baselines} gives its configuration.

\paragraph{Volumetric backbones and conditioning modules.}
MAISI~\citep{guo2024maisi} scales latent diffusion to whole-body CT with a ControlNet branch over organ masks, and MAISI-v2~\citep{zhao2025maisiv2} moves to rectified flow.
DiT~\citep{peebles2023dit} replaced the convolutional U-Net with a transformer over latent patches and showed that diffusion inherits transformer scaling.
SiT is a 2D model.
Its patch embedding and positional scheme are built for one image, and its interpolant runs over a single latent tensor.
We extend SiT to thin and thick volumes, and every SiT row in our tables uses this extension.
SynOphsis goes further and uses sequences that mix 2D and 3D tokens.

\paragraph{Modality translation.}
Translation between ophthalmic modalities is a developed line of work, and most of the pairs an examination contains have been attempted.
A color fundus photograph has been mapped to fluorescein angiography~\citep{tavakkoli2020fundus2angio,shi2023cfp2fa}, to indocyanine green angiography~\citep{chen2024cfp2icga}, to autofluorescence~\citep{song2023cfp2faf}, to an ultra-widefield angiogram~\citep{chen2026uwffa} and to an angiographic video~\citep{zhang2026ffavideo}, and OCT has been mapped to OCTA~\citep{badhon2025oct2octa}.
The angiographic sequence has also been generated from a report alone by a diffusion transformer over a video latent~\citep{wu2024ffasora}.
This model needs no image to start from.
A world model has been proposed to hold several of these directions in one latent state~\citep{gao2026eyeworld}.
\citet{ma2026structuralguidance} take two acquisitions at once and guide fundus-to-angiography synthesis with sparse OCT scans.
They project the depth-resolved features of these scans onto the fundus plane.
Their output is a 2D angiogram, and the OCT scans serve only as conditioning.
In each image-conditioned case, the conditioning image must already exist.
One output modality is produced, and the source fixes the anatomy.
In our setting both views can be sampled from noise, so no conditioning image is needed.
Two modalities are produced, and the anatomy is generated.

\paragraph{Multi-output generation in general vision.}
Sampling more than one output together is established in general vision.
A text-to-RGBD model generates an image and its depth map from one prompt, and it concatenates the two as extra channels of a single autoencoder input~\citep{stan2023ldm3d}.
MVDream~\citep{shi2024mvdream} draws several views of one object and lets them attend to each other inside one denoiser.
We use the mechanism of MVDream for a volume and its paired en-face image.
The outputs of the text-to-RGBD model and of MVDream share a geometry.
A depth map is registered to its image pixel for pixel, and the views of an object are renderings of one scene at known poses.
In contrast, an OCT volume and the en-face image acquired with it describe the same eye on different grids, so the model learns the pairing from data.
Within ophthalmology the nearest case synthesizes several fundus fields of view of one eye together from a single image~\citep{demirci2025multiview}.
This method has one output modality and takes an existing acquisition as its input.

Mixing 2D and 3D tokens in one attention sequence is established in general vision as well.
FLUX3D concatenates image tokens and sparse volumetric latents into a single stream under joint attention~\citep{ji2026flux3d}.
Its modality-aware positional encoding places the image on a virtual plane outside the volume.
There the 2D side is the condition and the 3D asset is the only output.
Omni123 represents text, images and 3D shapes as discrete tokens in one autoregressive sequence and learns text-to-image, text-to-3D, image-to-3D and 3D-to-image generation~\citep{ye2026omni123}.
Omni123 generates token by token, so a shape that follows an image in the sequence is conditioned on that image.
In our sequence the volume and its paired en-face image of the same eye can both be generated, and they are sampled together along one trajectory.

\paragraph{Generation from sparse measurements.}
Recovering a volume from a few observed slices is an inverse problem.
Outside ophthalmology, such problems are solved with a diffusion prior over the image, and the measurement model is applied at sampling time.
\citet{song2022inverse} and \citet{chung2022scoremri} reconstruct sparse-view CT and undersampled MRI that way.
Our seven conditional tasks have that shape.
In CT and MRI the measurement operator is a physical projection or Fourier subsampling, and the target is one modality.
Our operator selects latent slices.
Each sample is one sequence that holds a volume and the en-face image acquired with it.
Those methods are built for their own operators, so we adopt their framing of the problem and condition through the token mask.

\paragraph{Volume generation conditioned on an en-face image.}
\Citet{devente2024enface} super-resolve an acquired volume from its en-face image, so the volume is an input there and an output here.
Their model takes the en-face image and a sparse volume of $30$ evenly spaced B-scans, and it upsamples the volume to $240$ B-scans.
The upsampling factor of eight is fixed in training, and the paper describes no other set of observed slices and no use of the en-face image alone.
No implementation is released.
The comparison for our 2D-to-3D task is therefore internal.
SiT-B Inpaint keeps the backbone, the data and the budget fixed and changes only how the en-face image enters the model.
The comparison with SiT-B Inpaint thus isolates the formulation.
However, the difficulty of the task is measured against our own variant alone.

A parallel line generates the volume from a color fundus photograph.
Fundus2OCT produces volumes of $32$ B-scans with a two-stage latent diffusion model trained on paired UK~Biobank data~\citep{liu2025fundus2oct}, and the APTOS-2024 challenge benchmarked that task across $342$ teams with nine finalists~\citep{liu2025aptos3doct}.
The conditioning image there comes from a separate instrument, and the volume is the only output.
Those results therefore measure fundus-to-volume generation.
The paired en-face image in our setting is recorded with the volume and is generated alongside it.

\paragraph{Ophthalmic encoders.}
RETFound~\citep{zhou2023retfound} is a masked autoencoder pretrained on 1.6 million retinal images, and FLAIR~\citep{silvarodriguez2025flair} is a vision-language model trained on fundus images with expert text.
The ophthalmic DINOv3 encoders we align to also supply the domain-specific features in our metrics, and Appendix~\ref{sec:app_dino} describes their pretraining corpora.

\section{Training data}
\label{sec:app_data}

Table~\ref{tab:app_data2d} gives the modality composition of the 2D training set.
OCT is the majority modality at $56.8\%$, and each remaining modality is much sparser.
The non-OCT results in Section~\ref{sec:results_uncond} therefore come from far fewer training images per modality.

\begin{table}[t]
\centering
    \caption{Modality composition of the 2D training set.
    The set holds $4{,}752{,}726$ images in total, and each OCT B-scan and OCTA frame counts as one image.}
\label{tab:app_data2d}
{\footnotesize
\begin{tabular}{@{}lrrl@{}}
\toprule
Modality & Images & Share & Where it appears \\
\midrule
OCT & 2{,}701{,}450 & 56.84\,\% & Table~\ref{tab:uncond_results}, OCT half \\
IR & 996{,}328 & 20.96\,\% & main text \\
CFP & 406{,}639 & 8.56\,\% & main text \\
OCTA & 237{,}402 & 5.00\,\% & main text \\
FFA & 120{,}937 & 2.54\,\% & main text \\
FAF & 80{,}895 & 1.70\,\% & main text \\
External eye & 60{,}191 & 1.27\,\% & Table~\ref{tab:app_uncond_nonretinal} \\
ICGA & 53{,}072 & 1.12\,\% & main text \\
OCTA en-face & 41{,}984 & 0.88\,\% & main text \\
AS-OCT & 40{,}055 & 0.84\,\% & Table~\ref{tab:app_uncond_nonretinal} \\
MRI & 11{,}356 & 0.24\,\% & Table~\ref{tab:app_uncond_nonretinal} \\
Slit lamp & 1{,}874 & 0.04\,\% & not evaluated \\
Ultrasound & 489 & 0.01\,\% & not evaluated \\
Other$^{\dagger}$ & 54 & $<0.01$\,\% & not evaluated \\
\midrule
OCT & 2{,}701{,}450 & 56.84\,\% \\
All non-OCT & 2{,}051{,}276 & 43.16\,\% & \\
\bottomrule
\end{tabular}
}
\vspace{0.3em}\par\noindent{\footnotesize $^{\dagger}$One residual modality label
in the source metadata, 54 images. It is kept as its own class in training
and makes up under $0.01$\,\% of the corpus.}
\end{table}

\paragraph{The 2D collection.}
The training set, the non-OCT evaluation and the main table cover different numbers of modalities, and the last column of Table~\ref{tab:app_data2d} gives each modality's role.
Training uses all fourteen: color fundus photography (CFP), fundus autofluorescence (FAF), fluorescein angiography (FFA), indocyanine green angiography (ICGA), infrared reflectance and scanning laser ophthalmoscopy (IR/SLO), OCT angiography as volumes (OCTA) and as en-face projections (OCTA en-face), anterior-segment OCT (AS-OCT, including corneal and iris sections), external eye photography, orbital magnetic resonance imaging (MRI), slit-lamp photography, ultrasound, one residual label, and OCT itself at $56.8\%$ of the images.
Training samples every modality in proportion to its share of the corpus.

The non-OCT evaluation covers ten of the thirteen non-OCT modalities and drops slit lamp, ultrasound and the residual label.
The dropped classes together come to about $0.05\%$ of the corpus and are too few to estimate a distributional metric from.
Those ten together with OCT are the eleven 2D modalities the paper reports.
Each of the ten is scored on $1{,}000$ generated samples, except AS-OCT at $746$, and every model is scored on the same set.
OCT has seven benchmarks of its own, and each is a column in the OCT half of Table~\ref{tab:uncond_results}.
Four of them come from three external collections that no model trains on (OCTDL, OCTID and the Kermany collection).
Two are the internal splits, and the seventh is AI-READI.
The models train on its thick volumes, and its test split is partitioned by participant.
Table~\ref{tab:uncond_results} prints seven of the ten, and Table~\ref{tab:app_uncond_nonretinal} complements it with the other three in the same layout and from the same evaluation.
These three, AS-OCT, external eye photography and orbital MRI, lie furthest from retinal imaging.

\paragraph{Volume census.}
Table~\ref{tab:app_volume_census} counts the volumes that these models were trained and evaluated on.
These volumes are a subset of each cohort.
The thin protocol uses one device throughout.
Every volume is a Heidelberg Spectralis acquisition of $61$ B-scans, and left and right eyes appear in even proportion.
Of these volumes, $99.9\%$ carry the paired infrared en-face image that the joint tokens need.
The Spectralis records the scanned extent of each acquisition, and the fields of view cluster around $7.5\times8.9$\,mm.
Fewer than $4\%$ of the volumes use smaller or larger scan patterns.
The thick protocol has four devices from three manufacturers and four scan geometries.
The geometries range from $6\times6$\,mm at the macula out to $20\times20$\,mm.
The device and geometry enter the model as metadata conditioning.

Both splits are partitioned by patient.
No patient in the thin training set appears in its test set, and no participant in the thick training set appears in its test set.
We checked both conditions against the tables themselves.
A random volume-level split would have leaked across the fellow eye and across repeat visits.
The leak would have been largest in the thin cohort, where one patient contributes eight volumes on average.

\begin{table}[t]
\centering
    \caption{The volumetric training and evaluation data.
    Thin is the internal cohort and thick is AI-READI.
    Counts are acquisitions.
    A thick acquisition carries the structural volume and also the OCTA flow cube and its en-face projections when these exist.}
\label{tab:app_volume_census}
{\footnotesize
\renewcommand{\arraystretch}{0.88}
\begin{tabular}{@{}llrr@{}}
\toprule
 & & Train & Test \\
\midrule
\multirow{4}{*}{Thin (internal)}
 & Volumes & $236{,}188$ & $59{,}649$ \\
 & Patients & $29{,}733$ & $7{,}434$ \\
 & With a paired en-face image & $236{,}041$ & $59{,}613$ \\
 & Device & \multicolumn{2}{c}{Heidelberg Spectralis, $61$ B-scans} \\
\midrule
\multirow{7}{*}{Thick (AI-READI)}
 & Acquisitions & $20{,}777$ & $3{,}777$ \\
 & Participants & $1{,}917$ & $347$ \\
 & Topcon Triton & $7{,}548$ & $1{,}331$ \\
 & Zeiss Cirrus & $7{,}454$ & $1{,}376$ \\
 & Topcon Maestro2 & $3{,}792$ & $713$ \\
 & Heidelberg Spectralis & $1{,}983$ & $357$ \\
 & Macula $6{\times}6$ / $12{\times}12$ / $20{\times}20$ / disc $6{\times}6$
   & \multicolumn{2}{c}{$11{,}263$ / $3{,}798$ / $1{,}983$ / $3{,}733$ (train)} \\
\bottomrule
\end{tabular}
}
\end{table}

\paragraph{The non-OCT evaluation splits.}
Each non-OCT modality is scored on a held-out split of the same aggregated corpus that the models are trained on.
These splits are sampled to $n{=}1000$, or to $746$ for AS-OCT.
OCTA and OCTA en-face are drawn from AI-READI~\citep{aireadi2024rethinking}.
CFP is drawn from the FLAIR assembly~\citep{silvarodriguez2025flair}, EDDFS~\citep{xia2022eddfs} and other public fundus collections.
FFA and ICGA come chiefly from the third APTOS angiographic competition dataset~\citep{xu2025angioreport}, and FFA also draws on FFA-IR~\citep{li2021ffair} and MM-Retinal~\citep{wu2024mmretinal}.
FAF and IR/SLO come in part from AI-READI retinal photography.
Every evaluation split is held out from the diffusion training and from the pretraining of both DINOv3 teachers.
OCT is evaluated differently, because four of its seven benchmarks in Table~\ref{tab:uncond_results} come from collections that no model trains on.

\paragraph{Splits.}
Training, validation and evaluation splits are partitioned at the patient level, so every eye and visit of an evaluation split is held out from training.
The pretraining corpora of the ophthalmic DINOv3 teachers are likewise disjoint from every evaluation split used here.

\paragraph{Data sources, provenance and use.}
The thin OCT volumes and part of the 2D collection come from an \textbf{internal ophthalmology cohort}.
This cohort is a retrospective collection acquired at the University of Washington.
The thin protocol is acquired on Heidelberg Spectralis instruments at $61$ B-scans per volume.
The thick volumes come from AI-READI~\citep{aireadi2024rethinking,owsley2025crosssectional}.
Further 2D images come from AI-READI and from public datasets.

Use of the internal cohort was approved by the University of Washington Institutional Review Board, with a waiver of informed consent for the retrospective analysis of de-identified imaging.
AI-READI is used under its data use agreement.
All procedures adhered to the tenets of the Declaration of Helsinki.
No image in this work is presented as belonging to an identifiable individual, and the clinical text and acquisition metadata used as conditioning are drawn from the de-identified record.

\section{Limitations}
\label{sec:limitations}
\paragraph{Volume autoencoder.}
{\color{black}
The frozen 2D autoencoder encodes a volume in groups of three B-scans.
Continuity across group boundaries stays at the acquired level, while neighboring B-scans within a group come out smoother than acquired ones (Appendix~\ref{sec:app_latent}).
An autoencoder trained for OCT volumes, for example over overlapping groups or whole volumes, could remove the resulting three-slice period of smoothing.
}

\paragraph{Unscored results.}
Text conditioning enters every number in Table~\ref{tab:cond_results}, since each model is run with the clinical description recorded for the case.
However, the 2D images that Figure~\ref{fig:capabilities} generates from a description alone carry no fidelity number.
Measuring the fidelity of these 2D images would need a text-conditioned baseline on the same modalities.
Among published text-conditioned models, RetinaLogos~\citep{ning2025retinalogos} generates fundus photographs only.
EyeDiff~\citep{chen2026eyediff} covers fourteen modalities but has not released its weights at the time of writing.
For OCT volumes generated from a disease name, Appendix~\ref{sec:app_utility} makes such a comparison against the 3D LDM given the same prompts.
There, classifiers trained on acquired volumes recognize the prompted disease better in SynOphsis-XL's volumes than in the 3D LDM's volumes.
The same holds for an OCT vision-language model trained by another group.
A glaucoma prompt also thins the retinal layers that glaucoma thins.
Those prompts are disease names and diagnosis lists of the kind seen in training, and free-text descriptions of other kinds remain unscored.

\paragraph{Scope of the comparisons.}
We report the 2D-to-3D task as a capability of the formulation.
This task gives only an en-face image, so the depth structure of the output is left entirely to the model.
PSNR is therefore low for every method, including ours (Appendix~\ref{sec:app_2a}).
On this task, SynOphsis-XL's PSNR margin over the strongest other method does not reach significance on either protocol.
We expect this outcome when no B-scan is observed.
The volumes of SynOphsis-XL and SynOphsis-B still agree with the given en-face image more closely than the volumes of SiT-B Inpaint and 3D LDM Cross (Appendix~\ref{sec:app_xmodal_eye}).
The comparison against matched task-specific variants runs at B scale and measures whether the broader interface costs volumetric reconstruction accuracy.
SynOphsis-B holds parity with SiT-B Inpaint there.
Its average margin over the fourteen cells is $0.03$~dB and lies inside the per-case variability reported below.
Neither SiT-B variant generates the en-face image that the joint models generate with the volume.
We therefore compare that image against the 2D LDM.
The 2D LDM is the closest method that generates a 2D image from 3D evidence.
Over the same fourteen cells, scale adds $0.58$~dB on average from SynOphsis-B to SynOphsis-XL.
SiT-B Ctrl exceeds 3D LDM Ctrl by $3.28$~dB, and SynOphsis-B exceeds it by $3.39$~dB.
Both comparisons change the transport, backbone, autoencoder, training objective and scale at once (Appendix~\ref{sec:app_baselines}), so we attribute these margins to the whole stack.
In contrast, the joint tokens contribute the unification of these tasks in one model.
That model keeps the accuracy of the matched variants above and also generates the en-face image.

\paragraph{Metrics and scope.}
Half the numbers in Tables~\ref{tab:uncond_results} to~\ref{tab:cond_2d_results} are computed in the ophthalmic encoder that our alignment loss targets.
The external baselines were never trained toward this encoder.
We report both feature spaces for every row.
Appendix~\ref{sec:app_uncond} repeats the unconditional evaluation in four ophthalmic encoders that no model was aligned to.
The conditional comparison is repeated in the two of these encoders that read OCT (Appendix~\ref{sec:app_cond_indep}).
Reconstruction margins are small against the volume-to-volume spread, so we test them pairwise on the same volumes (Table~\ref{tab:app_cond_dispersion}).
A reader study would ask whether generated images are taken for acquired images and whether their pathology is credible.
We leave such a study to future work.
Appendix~\ref{sec:app_utility} reports one downstream experiment, in which volumes generated from a disease name train a volumetric classifier.
On the internal test set, these generated volumes raise the AUROC of the classifier built on each of three pretrained OCT encoders.
The gain appears at every budget up to $200$ acquired volumes per class and shrinks as acquired volumes are added.
Larger experiments are needed to test whether the gain extends to larger acquired training sets and to downstream tasks we have not evaluated, such as segmentation.

All models are trained and evaluated mainly on the retinal imaging described in Section~\ref{sec:experiments}.
We make no claim about ocular structures that Appendix~\ref{sec:app_uncond} does not score.
We also make no claim about generating images of acquisition devices absent from the training distribution, or about use in patient care.
The classifier of Appendix~\ref{sec:app_utility} is trained on data from one device.
On scanners from two other vendors, SynOphsis-XL's volumes raise the AUROC of this classifier for AMD when each class has few acquired volumes.
The same volumes also let the classifier recognize CSC with no acquired CSC volume.
These results are early and positive signals for using volumes generated from a disease name to train diagnostic models.
With small external test sets and a few diseases, the signals need confirmation at a larger scale.
Further empirical study is needed before synthetic ophthalmic images can stand in for acquired images in diagnosis.
That study needs to include an assessment by readers.

%% file: tables/app_vae_recon.tex
\begin{table}[t]
\centering
\caption{\textbf{Reconstruction through the frozen autoencoder.} Held-out images and volumes are encoded and decoded by the Stable Diffusion VAE and scored against the input. PSNR is higher-better, LPIPS lower-better; each is a mean with its standard deviation.}
\label{tab:app_vae_recon}
{\scriptsize
\setlength{\tabcolsep}{5pt}
\renewcommand{\arraystretch}{0.95}
\begin{tabular}{@{}lcc@{}}
\toprule
& PSNR $\uparrow$ & LPIPS $\downarrow$ \\
\midrule
\multicolumn{3}{@{}l}{\itshape 2D images} \\
CFP & $37.02 \pm 3.23$ & $0.083 \pm 0.024$ \\
OCT & $27.70 \pm 2.68$ & $0.141 \pm 0.029$ \\
FAF & $28.69 \pm 2.13$ & $0.156 \pm 0.024$ \\
FFA & $30.63 \pm 2.77$ & $0.126 \pm 0.026$ \\
ICGA & $31.23 \pm 2.50$ & $0.148 \pm 0.029$ \\
IR & $32.65 \pm 2.84$ & $0.140 \pm 0.028$ \\
OCTA & $23.46 \pm 1.96$ & $0.136 \pm 0.069$ \\
OCTA en-face & $21.28 \pm 3.25$ & $0.249 \pm 0.040$ \\
AS-OCT & $35.52 \pm 1.75$ & $0.084 \pm 0.011$ \\
External & $34.83 \pm 1.56$ & $0.120 \pm 0.011$ \\
MRI & $31.29 \pm 6.65$ & $0.075 \pm 0.034$ \\
\midrule
\multicolumn{3}{@{}l}{\itshape Volumes} \\
Thin OCT & $28.08 \pm 1.77$ & $0.190 \pm 0.030$ \\
Thick OCT & $31.85 \pm 2.68$ & $0.198 \pm 0.045$ \\
OCTA & $25.72 \pm 2.04$ & $0.136 \pm 0.085$ \\
\bottomrule
\end{tabular}
}
\end{table}

%% file: tables/app_uncond_nonretinal.tex
\begin{table}[t]
\centering
\caption{Unconditional 2D generation on the three modalities left out of Table~\ref{tab:uncond_results}: anterior-segment OCT, external eye photography and orbital MRI. The evaluation, samples and layout are the same as in the non-OCT half of Table~\ref{tab:uncond_results}. The Standard rows give Inception FID, and the DINO rows give ophthalmic DINOv3-Large FID. Lower is better. Bold marks the best value in a column, and underline marks the second. $n{=}1000$ generated samples per modality, 746 for AS-OCT.}
\label{tab:app_uncond_nonretinal}
{\footnotesize
\setlength{\tabcolsep}{6pt}
\renewcommand{\arraystretch}{0.95}
\begin{tabular}{@{}llccc@{}}
\toprule
Model & Feature & AS-OCT & External & MRI \\
\midrule
LDM & Standard & 184.4 & 91.1 & 145.1 \\
 & DINO & 10.75 & 4.80 & 6.70 \\
SiT-B & Standard & 188.7 & 123.3 & 142.5 \\
 & DINO & 10.68 & 5.64 & 4.78 \\
\textbf{SynOphsis-B} & Standard & 185.1 & 105.6 & 144.5 \\
 & DINO & 10.94 & 5.18 & 5.86 \\
SiT-XL & Standard & \underline{138.9} & \underline{44.9} & \underline{80.4} \\
 & DINO & \underline{10.30} & \underline{2.88} & \underline{3.38} \\
\textbf{SynOphsis-XL} & Standard & \textbf{133.5} & \textbf{44.4} & \textbf{79.7} \\
 & DINO & \textbf{10.27} & \textbf{1.86} & \textbf{3.32} \\
\bottomrule
\end{tabular}
}
\end{table}

%% file: tables/app_uncond_kid.tex
\begin{table}[t]
\centering
\caption{Kernel Inception Distance on the non-OCT modalities, $\times 10^{3}$, lower better. Table~\ref{tab:uncond_results} reports FID on the same generated samples in the same two feature spaces. KID is reported here because it is unbiased at these sample sizes and FID is not. Bold best in column, underline second. Ext.\ is external eye photography; OCTA-enf is OCTA en-face.}
\label{tab:app_uncond_kid}
{\scriptsize
\setlength{\tabcolsep}{2pt}
\renewcommand{\arraystretch}{0.95}
\begin{tabular}{@{}llcccccccccc@{}}
\toprule
Model & Feature & CFP & FAF & FFA & ICGA & IR/SLO & OCTA & OCTA-enf & AS-OCT & Ext. & MRI \\
\midrule
LDM & Standard & 17.3 & 37.1 & 34.5 & 21.9 & 31.5 & 16.6 & 41.4 & 136.8 & 48.5 & 121.2 \\
 & DINO & 9.5 & 7.5 & 17.6 & 12.5 & 7.0 & 8.7 & \textbf{8.9} & 15.1 & 7.2 & 10.7 \\
SiT-B & Standard & 26.5 & 51.8 & 39.9 & 38.1 & 48.3 & 27.5 & 47.8 & 151.2 & 102.7 & 85.0 \\
 & DINO & 12.7 & 12.2 & 31.5 & 30.1 & 15.5 & 10.5 & 21.9 & \textbf{13.2} & 13.7 & 8.0 \\
\textbf{SynOphsis-B} & Standard & 14.7 & 78.4 & 45.7 & 53.3 & 94.7 & 25.4 & 61.9 & 140.7 & 74.6 & 94.5 \\
 & DINO & 10.2 & 8.3 & 24.5 & 24.7 & 9.9 & 8.6 & 22.5 & \underline{14.2} & 10.2 & 12.1 \\
SiT-XL & Standard & \textbf{5.0} & \textbf{5.9} & \textbf{7.2} & \textbf{7.9} & \textbf{8.0} & \textbf{3.4} & \textbf{16.4} & \underline{103.3} & \underline{15.1} & \textbf{37.0} \\
 & DINO & \textbf{5.7} & \underline{3.5} & \textbf{8.4} & \underline{6.4} & \underline{3.6} & \underline{5.5} & 10.3 & 14.9 & \underline{2.4} & \textbf{6.1} \\
\textbf{SynOphsis-XL} & Standard & \underline{5.3} & \underline{8.0} & \underline{7.7} & \underline{8.2} & \underline{8.8} & \underline{4.0} & \underline{21.8} & \textbf{93.0} & \textbf{14.7} & \underline{38.1} \\
 & DINO & \underline{5.8} & \textbf{3.3} & \underline{8.6} & \textbf{6.0} & \textbf{3.0} & \textbf{5.4} & \underline{10.2} & 14.4 & \textbf{1.6} & \underline{6.3} \\
\bottomrule
\end{tabular}
}
\end{table}

%% file: tables/app_uncond_prdc.tex
\begin{table}[t]
\centering
\caption{Mean precision, recall, density and coverage over the ten non-OCT modalities of Table~\ref{tab:app_uncond_kid}. All four use $k{=}5$ nearest neighbors. Higher is better. Standard rows use Inception-v3 features and DINO rows our ophthalmic DINOv3-Large features, exactly as for FID. The two feature spaces largely agree on the ranking and disagree on the fidelity--diversity split. Bold best in column, underline second.}
\label{tab:app_uncond_prdc}
{\footnotesize
\setlength{\tabcolsep}{8pt}
\renewcommand{\arraystretch}{0.95}
\begin{tabular}{@{}llcccc@{}}
\toprule
Model & Feature & Precision & Recall & Density & Coverage \\
\midrule
LDM & Standard & 0.445 & 0.663 & 0.281 & 0.390 \\
 & DINO & 0.466 & \textbf{0.612} & 0.264 & 0.284 \\
SiT-B & Standard & 0.392 & 0.348 & 0.226 & 0.270 \\
 & DINO & 0.329 & 0.201 & 0.161 & 0.109 \\
\textbf{SynOphsis-B} & Standard & 0.328 & 0.425 & 0.180 & 0.234 \\
 & DINO & 0.331 & 0.220 & 0.143 & 0.122 \\
SiT-XL & Standard & \textbf{0.640} & \textbf{0.680} & \underline{0.571} & \underline{0.630} \\
 & DINO & \underline{0.579} & 0.474 & \underline{0.382} & \underline{0.406} \\
\textbf{SynOphsis-XL} & Standard & \underline{0.637} & \underline{0.679} & \textbf{0.577} & \textbf{0.632} \\
 & DINO & \textbf{0.590} & \underline{0.490} & \textbf{0.383} & \textbf{0.414} \\
\bottomrule
\end{tabular}
}
\end{table}

%% file: tables/app_prdc_permod.tex
\begin{table}[t]
\centering
\caption{Precision and recall per modality, $k{=}5$, higher is better. Only the two XL models and two of the four PRDC quantities are shown. Table~\ref{tab:app_uncond_prdc} gives all four quantities averaged over the ten modalities. The full grid is $400$ numbers. Each cell is
precision\,/\,recall. \textbf{The two feature spaces disagree about the
fidelity--diversity split, and the disagreement is not a constant offset}.
On CFP SynOphsis-XL reads $0.79/0.79$ in the Standard row and $0.92/0.40$ in the DINO row. Our encoder therefore judges the same samples far less diverse. On OCTDL (Table~\ref{tab:app_oct_extra}) the sign reverses.
Both spaces agree on the ranking of the models.}
\label{tab:app_prdc_permod}
{\scriptsize
\setlength{\tabcolsep}{2pt}
\renewcommand{\arraystretch}{0.95}
\begin{tabular}{@{}llcccccccccc@{}}
\toprule
Model & Feature & CFP & FAF & FFA & ICGA & IR/SLO & OCTA & OCTA-enf & AS-OCT & Ext. & MRI \\
\midrule
SiT-XL & Standard & 0.79/0.78 & 0.72/0.77 & 0.86/0.60 & 0.79/0.63 & 0.71/0.76 & 0.80/0.75 & 0.79/0.64 & 0.23/0.81 & 0.32/0.58 & 0.40/0.48 \\
 & DINO & 0.91/0.38 & 0.82/0.51 & 0.82/0.20 & 0.62/0.41 & 0.72/0.34 & 0.76/0.71 & 0.53/0.43 & 0.12/0.88 & 0.26/0.64 & 0.22/0.25 \\
\textbf{SynOphsis-XL} & Standard & 0.79/0.79 & 0.72/0.75 & 0.88/0.60 & 0.78/0.62 & 0.69/0.73 & 0.80/0.75 & 0.75/0.65 & 0.23/0.85 & 0.34/0.59 & 0.39/0.45 \\
 & DINO & 0.92/0.40 & 0.82/0.52 & 0.81/0.20 & 0.64/0.43 & 0.74/0.43 & 0.79/0.72 & 0.52/0.42 & 0.14/0.85 & 0.31/0.71 & 0.19/0.23 \\
\bottomrule
\end{tabular}
}
\end{table}

%% file: tables/app_oct_extra.tex
\begin{table}[t]
\centering
\caption{KID and precision/recall on the OCT benchmarks. Table~\ref{tab:uncond_results} reports neither metric. Same runs, same samples, same
two feature spaces. KID is $\times 10^{3}$, and lower is better. Precision and recall use $k{=}5$, and higher is better. Precision and recall are given as precision\,/\,recall. KID is reported for the 2D splits and for both volume
cohorts.}
\label{tab:app_oct_extra}
{\scriptsize
\setlength{\tabcolsep}{2pt}
\renewcommand{\arraystretch}{0.95}
\begin{tabular}{@{}llccccccc@{}}
\toprule
 & & \multicolumn{7}{c}{\textit{KID, $\times 10^{3}$}} \\
\cmidrule(l){3-9}
Model & Feature & OCTDL & OCTID & Kermany-T & Kermany-H & Internal OCT & AI-READI & Internal OCT 3D \\
\midrule
LDM & Standard & 92.3 & \underline{92.2} & 64.3 & 74.6 & 34.0 & 246.1 & 104.8 \\
 & DINO & 20.6 & 15.7 & 8.5 & 13.9 & 4.9 & 4.4 & 2.8 \\
SiT-B & Standard & 92.7 & 119.2 & 52.5 & 58.1 & 35.3 & 188.8 & 109.8 \\
 & DINO & \textbf{17.4} & \underline{13.7} & 8.0 & 7.6 & 1.2 & 2.5 & 0.4 \\
\textbf{SynOphsis-B} & Standard & 81.5 & \textbf{92.1} & \underline{39.2} & 42.9 & 16.3 & 181.5 & \underline{77.6} \\
 & DINO & 19.1 & \textbf{12.4} & \textbf{7.7} & \underline{7.5} & \underline{0.8} & \textbf{1.0} & \underline{0.3} \\
SiT-XL & Standard & \underline{71.6} & 121.0 & \textbf{38.1} & \underline{36.0} & \underline{6.6} & \underline{105.0} & 89.5 \\
 & DINO & 19.3 & 14.5 & \underline{7.8} & 7.8 & \textbf{0.5} & 1.6 & \underline{0.3} \\
\textbf{SynOphsis-XL} & Standard & \textbf{67.3} & 115.3 & 45.1 & \textbf{31.9} & \textbf{5.7} & \textbf{98.6} & \textbf{44.9} \\
 & DINO & \underline{18.0} & 21.5 & \underline{7.8} & \textbf{7.2} & \textbf{0.5} & \underline{1.5} & \textbf{0.2} \\
\midrule[0.08em]
 & & \multicolumn{7}{c}{\textit{Precision\,/\,recall}} \\
\cmidrule(l){3-9}
Model & Feature & OCTDL & OCTID & Kermany-T & Kermany-H & Internal OCT & AI-READI & Internal OCT 3D \\
\midrule
LDM & Standard & 0.27/0.37 & 0.21/0.36 & 0.17/0.35 & 0.21/0.66 & 0.54/0.77 & 0.25/0.61 & 0.75/0.78 \\
 & DINO & 0.07/0.61 & 0.07/0.91 & 0.19/0.71 & 0.28/0.91 & 0.80/0.92 & 0.74/0.90 & 0.77/0.94 \\
SiT-B & Standard & 0.50/0.11 & 0.56/0.08 & 0.39/0.13 & 0.47/0.39 & 0.75/0.45 & 0.45/0.32 & 0.87/0.58 \\
 & DINO & 0.11/0.56 & 0.15/0.79 & 0.20/0.61 & 0.46/0.91 & 0.91/0.85 & 0.84/0.78 & 0.97/0.85 \\
\textbf{SynOphsis-B} & Standard & 0.51/0.28 & 0.47/0.14 & 0.38/0.25 & 0.60/0.52 & 0.77/0.65 & 0.39/0.58 & 0.89/0.84 \\
 & DINO & 0.11/0.76 & 0.14/0.83 & 0.23/0.69 & 0.43/0.97 & 0.90/0.90 & 0.90/0.92 & 0.98/0.92 \\
SiT-XL & Standard & 0.47/0.38 & 0.55/0.21 & 0.35/0.41 & 0.47/0.65 & 0.77/0.76 & 0.63/0.74 & 0.79/0.82 \\
 & DINO & 0.09/0.77 & 0.18/0.87 & 0.20/0.73 & 0.42/0.93 & 0.90/0.92 & 0.83/0.88 & 0.97/0.95 \\
\textbf{SynOphsis-XL} & Standard & 0.43/0.54 & 0.45/0.20 & 0.33/0.46 & 0.44/0.78 & 0.74/0.79 & 0.56/0.83 & 0.80/0.89 \\
 & DINO & 0.10/0.90 & 0.13/0.86 & 0.19/0.68 & 0.39/0.97 & 0.90/0.92 & 0.89/0.91 & 0.93/0.95 \\
\bottomrule
\end{tabular}
}
\end{table}

%% file: sections_arxiv/tables/app_octa_uncond.tex
\begin{table}[t]
\centering
\caption{\textbf{Unconditional generation on OCTA volumes.} Each model generates one volume for each of the $100$ OCTA reference volumes (Table~\ref{tab:app_eval_counts}), and the evaluation is the same as for the volume columns of Table~\ref{tab:uncond_results}. Standard is FVD in R3D-18 features, and DINO is FVD in our ophthalmic DINOv3-Large features. Lower is better. Bold marks the best value in a column, and underline marks the second. The w/o $\lambda_{cross}$ row is not ranked. The floor scores real against real (Table~\ref{tab:app_floor}).}
\label{tab:app_octa_uncond}
{\footnotesize
\begin{tabular}{@{}lcc@{}}
\toprule
Model & Standard & DINO \\
\midrule
3D LDM & \textbf{37.4} & 16.97 \\
SiT-B & \underline{168.3} & 9.48 \\
SiT-XL & 169.9 & \underline{9.39} \\
SynOphsis-B & 184.6 & \textbf{8.22} \\
SynOphsis-B w/o $\lambda_{cross}$ & 173.5 & 6.25 \\
SynOphsis-XL & 171.3 & 9.68 \\
\midrule
Floor & 19.2 & 0.87 \\
\bottomrule
\end{tabular}}
\end{table}

%% file: sections_arxiv/tables/app_foundation_fid.tex
\begin{table}[t]
\centering
\caption{\textbf{Unconditional FID and KID on the non-OCT modalities, computed with existing ophthalmic foundation models.} Four encoders that other groups trained on their own data: FLAIR~\citep{silvarodriguez2025flair}, RETFound~\citep{zhou2023retfound} in both its masked-autoencoder and its DINOv2-pretrained~\citep{oquab2024dinov2} releases, and VisionFM~\citep{qiu2024visionfm}. Column groups are the encoders, and the row beneath names the benchmark that each encoder was run on. Lower is better for both. Bold best in column, underline second. Feature width runs from 512 to 3072, and FID runs from $0.06$ to $2.5\times10^4$. Magnitudes are therefore not comparable between columns, and only the ordering within a column carries meaning. Unlike in Table~\ref{tab:app_uncond_kid}, KID is unscaled here. These encoders do not normalize their features, so no one multiplier suits all four.}
\label{tab:app_foundation_fid}
{\scriptsize
\setlength{\tabcolsep}{2pt}
\renewcommand{\arraystretch}{0.95}
\begin{tabular}{@{}llc@{\hspace{0.55em}}c@{\hspace{0.55em}}c@{\hspace{0.55em}}cccc@{}}
\toprule
  &   & \multicolumn{1}{c}{FLAIR} & \multicolumn{1}{c}{RETFound-MAE} & \multicolumn{1}{c}{RETFound-DINOv2} & \multicolumn{4}{c}{VisionFM} \\
\cmidrule(lr){3-3}\cmidrule(lr){4-4}\cmidrule(lr){5-5}\cmidrule(lr){6-9}
Model & Metric & CFP & CFP & CFP & CFP & FFA & External & MRI \\
\midrule
LDM & FID & \textbf{0.061} & 25.6 & 852.4 & 8\,896 & 6\,221 & 7\,278 & 4\,964 \\
  & KID & \textbf{0.0002} & 0.096 & 0.240 & 17.4 & 13.6 & 29.1 & 31.9 \\
SiT-B & FID & 0.172 & 64.4 & 970.3 & 10\,766 & 7\,448 & 7\,929 & 5\,080 \\
  & KID & 0.0006 & 0.256 & 0.400 & 26.5 & 24.5 & 48.8 & 27.1 \\
\textbf{SynOphsis-B} & FID & 0.175 & 14.3 & 1\,010 & 9\,401 & 7\,580 & 9\,773 & 5\,429 \\
  & KID & 0.0007 & 0.033 & 0.509 & 18.4 & 24.5 & 62.6 & 30.7 \\
SiT-XL & FID & 0.104 & \textbf{7.87} & \textbf{751.6} & \textbf{6\,976} & \textbf{3\,527} & \underline{3\,593} & \underline{2\,676} \\
  & KID & \underline{0.0004} & \textbf{0.015} & \textbf{0.094} & \underline{7.19} & \textbf{4.85} & \textbf{9.94} & \underline{12.0} \\
\textbf{SynOphsis-XL} & FID & \underline{0.101} & \underline{9.27} & \underline{760.4} & \underline{7\,011} & \underline{3\,628} & \textbf{3\,434} & \textbf{2\,638} \\
  & KID & \underline{0.0004} & \underline{0.021} & \underline{0.103} & \textbf{7.11} & \underline{5.30} & \underline{9.99} & \textbf{11.5} \\
\bottomrule
\end{tabular}
}
\end{table}

\begin{table}[t]
\centering
\caption{\textbf{Unconditional FID and KID on the 2D OCT benchmarks}, in RETFound-MAE~\citep{zhou2023retfound} and VisionFM~\citep{qiu2024visionfm}. These are two widely used foundation models with OCT-pretrained weights, and each is run on the same five benchmarks. Lower is better for both metrics. Bold marks the best value in a column, and underline marks the second. Magnitudes are not comparable between columns, and Table~\ref{tab:app_foundation_fid} gives these conventions in full.}
\label{tab:app_foundation_fid_oct}
{\scriptsize
\setlength{\tabcolsep}{1.5pt}
\renewcommand{\arraystretch}{0.95}
\begin{tabular}{@{}llccccc@{\hspace{0.55em}}ccccc@{}}
\toprule
  &   & \multicolumn{5}{c}{RETFound-MAE} & \multicolumn{5}{c}{VisionFM} \\
\cmidrule(lr){3-7}\cmidrule(lr){8-12}
Model & Metric & Kermany-H & Kermany-T & OCTDL & OCTID & Internal OCT & Kermany-H & Kermany-T & OCTDL & OCTID & Internal OCT \\
\midrule
LDM & FID & 110.4 & 95.2 & 228.0 & 164.9 & 63.0 & 25\,414 & 12\,452 & 15\,758 & 33\,445 & 4\,115 \\
  & KID & 0.229 & \textbf{0.146} & 0.545 & 0.251 & 0.163 & 585.7 & \textbf{410.1} & 603.5 & 729.7 & 56.7 \\
SiT-B & FID & 56.0 & 100.7 & \textbf{86.4} & \textbf{39.5} & 31.9 & 13\,268 & 13\,458 & \textbf{11\,383} & 33\,713 & 3\,660 \\
  & KID & 0.191 & 0.406 & \textbf{0.304} & \textbf{0.112} & 0.105 & 480.1 & 599.8 & \textbf{448.6} & 739.5 & 102.0 \\
\textbf{SynOphsis-B} & FID & 56.1 & 104.6 & 93.2 & \underline{73.5} & 24.4 & \textbf{11\,830} & 10\,948 & 12\,688 & 32\,710 & 2\,330 \\
  & KID & 0.186 & 0.419 & 0.327 & \underline{0.231} & 0.083 & \underline{389.7} & 481.2 & 523.0 & 716.0 & 40.1 \\
SiT-XL & FID & \textbf{50.4} & \textbf{88.2} & 98.6 & 114.9 & \textbf{17.9} & 13\,019 & \textbf{10\,175} & 12\,541 & \textbf{27\,729} & \underline{1\,935} \\
  & KID & \textbf{0.157} & \underline{0.347} & 0.353 & 0.480 & \textbf{0.058} & \textbf{382.1} & 414.3 & 503.5 & \underline{384.0} & \textbf{23.7} \\
\textbf{SynOphsis-XL} & FID & \underline{52.5} & \underline{89.9} & \underline{88.7} & 129.6 & \underline{21.6} & \underline{12\,867} & \underline{10\,203} & \underline{12\,052} & \underline{28\,377} & \textbf{1\,856} \\
  & KID & \underline{0.162} & 0.348 & \underline{0.310} & 0.523 & \underline{0.072} & 394.1 & \underline{411.0} & \underline{473.2} & \textbf{358.3} & \underline{23.8} \\
\bottomrule
\end{tabular}
}
\end{table}

\begin{table}[t]
\centering
\caption{\textbf{Unconditional FID and KID on generated OCT volumes}, in the same two OCT-pretrained foundation models. Each entry averages per-volume scores over the hundred volumes. Each per-volume score uses the ten slices extracted from that volume, so it carries a small-sample bias that inflates its magnitude. Every model is scored on the same ten slice positions. Lower is better for both metrics. Bold marks the best value in a column, and underline marks the second. The w/o $\lambda_{cross}$ row is not ranked. Magnitudes are not comparable between columns, and Table~\ref{tab:app_foundation_fid} gives these conventions in full.}
\label{tab:app_foundation_fid_3d}
{\scriptsize
\setlength{\tabcolsep}{2pt}
\renewcommand{\arraystretch}{0.95}
\begin{tabular}{@{}llcc@{\hspace{0.55em}}cc@{}}
\toprule
  &   & \multicolumn{2}{c}{RETFound-MAE} & \multicolumn{2}{c}{VisionFM} \\
\cmidrule(lr){3-4}\cmidrule(lr){5-6}
Model & Metric & Thin OCT & Thick OCT & Thin OCT & Thick OCT \\
\midrule
LDM & FID & \underline{49.8} & 77.4 & 5\,397 & 12\,240 \\
  & KID & \textbf{0.064} & \textbf{0.179} & \underline{42.8} & 133.5 \\
SiT-B & FID & 55.2 & \textbf{68.9} & \underline{2\,763} & 8\,083 \\
  & KID & 0.213 & 0.286 & 55.8 & 64.0 \\
\textbf{SynOphsis-B} & FID & 59.9 & 122.2 & 3\,135 & 8\,417 \\
  & KID & 0.224 & 0.516 & 88.9 & 91.4 \\
SynOphsis-B w/o $\lambda_{cross}$ & FID & 67.4 & 62.9 & 3\,744 & 10\,932 \\
 & KID & 0.235 & 0.228 & 135.9 & 167.9 \\
SiT-XL & FID & 59.3 & 74.6 & 2\,773 & \underline{7\,159} \\
  & KID & 0.235 & 0.303 & 56.1 & \underline{38.6} \\
\textbf{SynOphsis-XL} & FID & \textbf{46.4} & \underline{70.6} & \textbf{2\,450} & \textbf{6\,829} \\
  & KID & \underline{0.172} & \underline{0.270} & \textbf{35.2} & \textbf{32.4} \\
\bottomrule
\end{tabular}
}
\end{table}

%% file: tables/app_cond_indep.tex
\begin{tabular}{lcccc}
\toprule
SynOphsis-XL against & per B-scan & per B-scan, matched & mean feature & mean feature, matched \\
\midrule
3D LDM Ctrl & 16/16 & 16/16 & 16/16 & 16/16 \\
3D LDM Cross & 4/4 & 4/4 & 4/4 & 4/4 \\
SiT-B Inpaint & 24/28 (1) & 18/28 (3) & 19/28 (1) & 16/28 (5) \\
SiT-B Ctrl & 10/16 & 7/16 & 8/16 (3) & 7/16 (4) \\
SynOphsis-B & 13/28 (1) & 14/28 & 13/28 (4) & 13/28 (7) \\
\bottomrule
\end{tabular}

%% file: tables/cond_budget.tex
\begin{table}[t]
\centering
\caption{\textbf{Effect of the number and placement of the given B-scans on the quality of SynOphsis-XL's generated volumes and en-face images.} Each row gives SynOphsis-XL some of the 60 B-scans of each of \emph{100 thin volumes}, and the SDE sampler runs at 100 steps. \emph{Given} counts the given B-scans. For a contiguous block at the center, \emph{Where} gives the B-scans that the block covers, and for B-scans spread evenly across the volume, it gives the approximate spacing between them. Only B-scans are given, so the paired en-face columns score an image that the model generated. Volume PSNR and SSIM are over the unobserved B-scans alone, and D-LPIPS is $10^{3}\!\times$DINO-LPIPS, as in Table~\ref{tab:cond_results}. PSNR rises by $1.76$~dB when the block grows fourteenfold from 3 to 42 of the 60 B-scans. In contrast, moving the same twelve B-scans from a block to a spread raises PSNR by $2.68$~dB ($20.14 \to 22.82$), and for thirty B-scans the same move raises it by $4.03$~dB ($20.88 \to 24.91$).}
\label{tab:app_budget}
{\scriptsize
\setlength{\tabcolsep}{2.0pt}
\renewcommand{\arraystretch}{1.02}
\begin{tabular}{@{}rrccc@{\hspace{0.55em}}ccc@{}}
\toprule
 & & \multicolumn{3}{c}{\textit{Volume}} & \multicolumn{3}{c}{\textit{Generated paired en-face}} \\
\cmidrule(lr){3-5}\cmidrule(l){6-8}
Given & Where & PSNR~$\uparrow$ & SSIM~$\uparrow$ & D-LPIPS~$\downarrow$ & PSNR~$\uparrow$ & SSIM~$\uparrow$ & D-LPIPS~$\downarrow$ \\
\midrule
\multicolumn{8}{@{}l}{\textit{Contiguous block at the center}} \\
3 of 60 & 30--32 & 19.57 & 0.480 & 1.5 & 14.35 & 0.362 & 13.8 \\
6 of 60 & 27--32 & 19.87 & 0.485 & 1.4 & 14.44 & 0.363 & 13.7 \\
12 of 60 & 24--35 & 20.14 & 0.487 & 1.1 & 14.58 & 0.366 & 13.1 \\
24 of 60 & 18--41 & 20.60 & 0.488 & 0.8 & 14.82 & 0.371 & 12.2 \\
30 of 60 & 15--44 & 20.88 & 0.489 & 0.7 & 14.96 & 0.374 & 11.7 \\
36 of 60 & 12--47 & 21.10 & 0.489 & 0.5 & 15.06 & 0.377 & 11.7 \\
42 of 60 & 9--50 & 21.33 & 0.489 & 0.5 & 15.15 & 0.377 & 11.1 \\
\midrule
\multicolumn{8}{@{}l}{\textit{Spread across the volume}} \\
12 of 60 & $\sim$15 & 22.82 & 0.555 & 0.7 & 15.19 & 0.381 & 12.3 \\
15 of 60 & $\sim$12 & 23.39 & 0.567 & 0.7 & 15.25 & 0.385 & 12.2 \\
21 of 60 & $\sim$9 & 24.27 & 0.585 & 0.5 & 15.34 & 0.386 & 11.6 \\
30 of 60 & $\sim$6 & 24.91 & 0.594 & 0.4 & 15.43 & 0.385 & 11.0 \\
\bottomrule
\end{tabular}
}
\end{table}

%% file: tables/app_cond_dispersion.tex
\begin{table}[t]
\centering
\caption{\textbf{Spread and paired tests on the conditional tasks.} Per-volume PSNR over the $100$ evaluation volumes of each protocol. SynOphsis-XL is given as mean\,$\pm$\,standard deviation. $\Delta$ is the paired mean margin of SynOphsis-XL over the strongest other method on each task. Each $\Delta$ comes with a $95\%$ bootstrap interval and a Wilcoxon signed-rank $p$. The per-volume values come from a re-run of the evaluation behind Table~\ref{tab:cond_results}, so the thin means differ from that table by at most $0.26$~dB.}
\label{tab:app_cond_dispersion}
{\scriptsize
\setlength{\tabcolsep}{5pt}
\renewcommand{\arraystretch}{0.95}
\begin{tabular}{@{}llccr@{}}
\toprule
Task & SynOphsis-XL & Strongest other & $\Delta$ [95\% CI] & $p$ \\
\midrule
\multicolumn{5}{@{}l}{\itshape Thin OCT} \\
Mid & $19.64 \pm 1.49$ & SynOphsis-B & $+0.29$ $[+0.22, +0.37]$ & $<$\,$10^{-4}$ \\
Span & $21.73 \pm 1.59$ & SynOphsis-B & $+0.28$ $[+0.22, +0.34]$ & $<$\,$10^{-4}$ \\
First & $17.91 \pm 1.57$ & SynOphsis-B & $+0.15$ $[+0.04, +0.26]$ & $0.009$ \\
Last & $18.27 \pm 1.39$ & SynOphsis-B & $+0.16$ $[+0.06, +0.27]$ & $0.001$ \\
2D & $13.91 \pm 1.51$ & SynOphsis-B & $-0.04$ $[-0.15, +0.07]$ & $0.770$ \\
2D+Mid & $19.73 \pm 1.53$ & SynOphsis-B & $+0.40$ $[+0.30, +0.49]$ & $<$\,$10^{-4}$ \\
2D+Sparse & $24.27 \pm 1.70$ & SiT-B Inpaint & $+0.38$ $[+0.32, +0.43]$ & $<$\,$10^{-4}$ \\
\midrule
\multicolumn{5}{@{}l}{\itshape Thick OCT} \\
Mid & $23.25 \pm 2.14$ & SiT-B Ctrl & $+0.36$ $[+0.12, +0.60]$ & $0.004$ \\
Span & $26.36 \pm 2.30$ & SiT-B Ctrl & $+0.95$ $[+0.76, +1.12]$ & $<$\,$10^{-4}$ \\
First & $22.24 \pm 2.13$ & SynOphsis-B & $+0.31$ $[+0.13, +0.48]$ & $<$\,$10^{-4}$ \\
Last & $21.96 \pm 2.04$ & SynOphsis-B & $+0.25$ $[+0.07, +0.43]$ & $0.005$ \\
2D & $19.94 \pm 1.99$ & SynOphsis-B & $+0.01$ $[-0.13, +0.14]$ & $0.541$ \\
2D+Mid & $23.46 \pm 2.25$ & SiT-B Inpaint & $+0.76$ $[+0.45, +1.05]$ & $<$\,$10^{-4}$ \\
2D+Sparse & $26.83 \pm 1.43$ & SiT-B Inpaint & $+2.24$ $[+2.01, +2.47]$ & $<$\,$10^{-4}$ \\
\bottomrule
\end{tabular}
}
\end{table}

%% file: sections_arxiv/tables/app_cond_ssim.tex
\begin{table}[t]
\centering
\caption{SSIM for the models and conditional tasks of Tables~\ref{tab:cond_results}
and~\ref{tab:cond_2d_results}, and for SynOphsis-B trained without $\lambda_{cross}$ (Appendix~\ref{sec:app_cross_ablation}) in the unranked w/o $\lambda_{cross}$ rows. The volumetric results are above, and the paired
en-face results are below. Higher is better. Apart from the w/o $\lambda_{cross}$ rows, SSIM orders the methods as PSNR
does, except where two SSIM values differ by $0.001$ or less.}
\label{tab:app_cond_ssim}
\renewcommand{\arraystretch}{0.9}
{\scriptsize
\setlength{\tabcolsep}{2.0pt}
\renewcommand{\arraystretch}{0.9}
\begin{tabular}{@{}llccccccc@{\hspace{0.55em}}ccccccc@{}}
\toprule
 & & \multicolumn{7}{c}{\textit{Thin OCT}} & \multicolumn{7}{c}{\textit{Thick OCT}} \\
\cmidrule(lr){3-9}\cmidrule(l){10-16}
Model & Metric & Mid & Span & First & Last & 2D & 2D+Mid & 2D+Sparse & Mid & Span & First & Last & 2D & 2D+Mid & 2D+Sparse \\
\midrule
\multicolumn{16}{@{}l}{\itshape Existing methods}\\
\midrule
3D LDM Ctrl & PSNR & 15.49 & 16.84 & 14.46 & 14.87 & / & / & / & 19.46 & 21.65 & 19.28 & 18.81 & / & / & / \\
 & SSIM & 0.251 & 0.279 & 0.212 & 0.227 & / & / & / & 0.513 & 0.559 & 0.499 & 0.492 & / & / & / \\
\midrule
3D LDM Cross & PSNR & / & / & / & / & 12.64 & / & / & / & / & / & / & 16.74 & / & / \\
 & SSIM & / & / & / & / & 0.175 & / & / & / & / & / & / & 0.453 & / & / \\
\specialrule{0.08em}{1pt}{1pt}
\multicolumn{16}{@{}l}{\itshape Ours: 3D SiT, alternative conditioning}\\
\midrule
SiT-B Ctrl & PSNR & 19.14 & 20.98 & 17.60 & 17.86 & / & / & / & \underline{22.89} & \underline{25.41} & 21.55 & 21.64 & / & / & / \\
 & SSIM & 0.468 & 0.514 & 0.423 & 0.433 & / & / & / & \underline{0.643} & 0.676 & 0.628 & 0.630 & / & / & / \\
\midrule
SiT-B Inpaint & PSNR & 19.18 & 21.24 & \underline{17.81} & 17.86 & 13.87 & 19.20 & \underline{23.88} & 22.71 & 25.24 & 21.68 & 21.62 & \underline{19.67} & \underline{22.71} & \underline{24.59} \\
 & SSIM & 0.470 & 0.525 & \textbf{0.435} & 0.440 & \underline{0.302} & 0.474 & \underline{0.575} & 0.642 & \underline{0.677} & 0.630 & 0.630 & \underline{0.604} & \underline{0.642} & \underline{0.695} \\
\specialrule{0.08em}{1pt}{1pt}
\multicolumn{16}{@{}l}{\itshape Ours: joint-token}\\
\midrule
\textbf{SynOphsis-B} & PSNR & \underline{19.24} & \underline{21.48} & 17.70 & \underline{18.04} & \underline{14.15} & \underline{19.45} & 23.83 & 22.57 & 25.33 & \underline{21.93} & \underline{21.71} & \textbf{19.94} & \underline{22.71} & 23.54 \\
 & SSIM & \underline{0.473} & \underline{0.528} & 0.432 & \underline{0.442} & \textbf{0.311} & \underline{0.480} & 0.574 & 0.640 & 0.676 & \underline{0.632} & \underline{0.631} & \textbf{0.607} & 0.641 & 0.681 \\
\quad w/o $\lambda_{cross}$ & PSNR & 17.24 & 19.22 & 16.03 & 16.46 & 13.72 & 17.37 & 21.51 & 20.53 & 21.72 & 20.13 & 19.64 & 19.55 & 20.58 & 23.34 \\
 & SSIM & 0.422 & 0.463 & 0.382 & 0.404 & 0.323 & 0.416 & 0.458 & 0.609 & 0.629 & 0.605 & 0.598 & 0.595 & 0.613 & 0.675 \\
\midrule
\textbf{SynOphsis-XL} & PSNR & \textbf{19.59} & \textbf{21.74} & \textbf{17.83} & \textbf{18.28} & \textbf{14.17} & \textbf{19.78} & \textbf{24.29} & \textbf{23.25} & \textbf{26.36} & \textbf{22.24} & \textbf{21.96} & \textbf{19.94} & \textbf{23.46} & \textbf{26.83} \\
 & SSIM & \textbf{0.481} & \textbf{0.535} & \underline{0.434} & \textbf{0.446} & \textbf{0.311} & \textbf{0.487} & \textbf{0.585} & \textbf{0.647} & \textbf{0.685} & \textbf{0.636} & \textbf{0.632} & \textbf{0.607} & \textbf{0.648} & \textbf{0.718} \\
\bottomrule
\end{tabular}
}
\vspace{0.3em}
{\scriptsize
\setlength{\tabcolsep}{5pt}
\renewcommand{\arraystretch}{0.9}
\begin{tabular}{@{}llcccc@{\hspace{1.2em}}cccc@{}}
\toprule
 & & \multicolumn{4}{c}{\textit{Thin OCT paired en-face}} & \multicolumn{4}{c}{\textit{Thick OCT paired en-face}} \\
\cmidrule(lr){3-6}\cmidrule(l){7-10}
Model & Metric & Mid & Span & First & Last & Mid & Span & First & Last \\
\midrule
\multicolumn{10}{@{}l}{\itshape Existing methods}\\
\midrule
2D LDM & PSNR & 13.28 & 13.50 & 12.54 & 13.52 & 14.92 & 15.41 & 15.50 & 15.68 \\
 & SSIM & 0.315 & 0.322 & 0.312 & 0.320 & 0.602 & 0.605 & 0.599 & 0.619 \\
\specialrule{0.08em}{1pt}{1pt}
\multicolumn{10}{@{}l}{\itshape Ours: joint-token}\\
\midrule
\textbf{SynOphsis-B} & PSNR & \underline{14.31} & \underline{14.64} & \underline{14.03} & \underline{13.72} & \underline{18.63} & \underline{18.42} & \underline{17.81} & \underline{18.18} \\
 & SSIM & \underline{0.355} & \underline{0.362} & \underline{0.356} & \underline{0.351} & \underline{0.679} & \underline{0.670} & \underline{0.670} & \underline{0.671} \\
\quad w/o $\lambda_{cross}$ & PSNR & 13.23 & 13.88 & 12.76 & 12.48 & 17.68 & 17.30 & 18.23 & 16.88 \\
 & SSIM & 0.319 & 0.332 & 0.333 & 0.314 & 0.653 & 0.651 & 0.667 & 0.637 \\
\midrule
\textbf{SynOphsis-XL} & PSNR & \textbf{14.42} & \textbf{15.12} & \textbf{14.46} & \textbf{13.85} & \textbf{19.43} & \textbf{19.88} & \textbf{18.92} & \textbf{19.15} \\
 & SSIM & \textbf{0.362} & \textbf{0.378} & \textbf{0.367} & \textbf{0.359} & \textbf{0.691} & \textbf{0.683} & \textbf{0.679} & \textbf{0.682} \\
\bottomrule
\end{tabular}
}
\end{table}

%% file: tables/app_cond_octa.tex
\begin{table}[t]
\centering
\caption{\textbf{Conditional generation on OCTA volumes.} The tasks and the model rows are the same as in Table~\ref{tab:cond_results}. PSNR is higher-better and D-LPIPS is lower-better. Bold marks the best value in a column, and underline marks the second. Table~\ref{tab:app_octa_paired} reports the paired en-face output for this protocol.}
\label{tab:app_cond_octa}
{\scriptsize
\setlength{\tabcolsep}{2.0pt}
\renewcommand{\arraystretch}{0.9}
\begin{tabular}{@{}llccccccc@{}}
\toprule
 & & \multicolumn{7}{c}{\textit{OCTA volume}} \\
\cmidrule(l){3-9}
Model & Metric & Mid & Span & First & Last & 2D & 2D+Mid & 2D+Sparse \\
\midrule
\multicolumn{9}{@{}l}{\itshape Existing methods}\\
\midrule
3D LDM Ctrl & PSNR & 19.54 & 21.11 & 18.78 & 19.26 & / & / & / \\
 & D-LPIPS & 17.0 & 11.1 & 19.3 & 20.0 & / & / & / \\
\midrule
3D LDM Cross & PSNR & / & / & / & / & \textbf{19.09} & / & / \\
 & D-LPIPS & / & / & / & / & 18.8 & / & / \\
\specialrule{0.08em}{1pt}{1pt}
\multicolumn{9}{@{}l}{\itshape Ours: 3D SiT, alternative conditioning}\\
\midrule
SiT-B Ctrl & PSNR & 21.21 & 22.63 & 20.61 & 20.26 & / & / & / \\
 & D-LPIPS & 4.0 & 3.3 & \underline{5.7} & 6.4 & / & / & / \\
\midrule
SiT-B Inpaint & PSNR & 21.36 & 22.65 & 20.45 & 20.43 & \underline{18.90} & 21.18 & 23.56 \\
 & D-LPIPS & 3.8 & 3.1 & 6.2 & 5.9 & \textbf{9.1} & 4.1 & \underline{0.9} \\
\specialrule{0.08em}{1pt}{1pt}
\multicolumn{9}{@{}l}{\itshape Ours: joint-token}\\
\midrule
\textbf{SynOphsis-B} & PSNR & \underline{21.44} & \underline{22.81} & \underline{21.06} & \underline{20.59} & 18.68 & \underline{21.31} & \underline{23.61} \\
 & D-LPIPS & \underline{3.4} & \underline{2.5} & 6.0 & \textbf{5.4} & \textbf{9.1} & \underline{3.5} & 1.0 \\
\midrule
\textbf{SynOphsis-XL} & PSNR & \textbf{21.59} & \textbf{22.92} & \textbf{21.24} & \textbf{20.62} & 18.58 & \textbf{21.58} & \textbf{23.81} \\
 & D-LPIPS & \textbf{2.9} & \textbf{2.2} & \textbf{5.5} & \underline{5.5} & \underline{9.4} & \textbf{3.2} & \textbf{0.7} \\
\bottomrule
\end{tabular}
}
\end{table}

%% file: tables/app_octa_paired.tex
\begin{table}[t]
\centering
\caption{\textbf{The paired en-face output on OCTA, beside the thick structural case.} The tasks come from Table~\ref{tab:cond_results}, and the model rows come from Table~\ref{tab:cond_2d_results}. The table shows the four tasks that produce a paired en-face image. PSNR and SSIM are higher-better. D-LPIPS is $10^3\!\times$DINO-LPIPS and is lower-better. Bold marks the best value in a column, and underline marks the second.}
\label{tab:app_octa_paired}
{\footnotesize
\setlength{\tabcolsep}{5pt}
\renewcommand{\arraystretch}{0.9}
\begin{tabular}{@{}llcccc@{\hspace{1.2em}}cccc@{}}
\toprule
 & & \multicolumn{4}{c}{\textit{Thick OCT paired en-face}} & \multicolumn{4}{c}{\textit{OCTA paired en-face}} \\
\cmidrule(lr){3-6}\cmidrule(l){7-10}
Model & Metric & Mid & Span & First & Last & Mid & Span & First & Last \\
\midrule
\multicolumn{10}{@{}l}{\itshape Existing methods}\\
\midrule
2D LDM & PSNR & 14.92 & 15.41 & 15.50 & 15.68 & 15.39 & 15.28 & 15.37 & 15.28 \\
 & SSIM & 0.602 & 0.605 & 0.599 & 0.619 & 0.550 & 0.548 & 0.555 & 0.549 \\
 & D-LPIPS & 21.0 & 22.0 & 22.5 & 23.2 & 16.6 & \textbf{15.3} & 16.7 & \textbf{15.3} \\
\specialrule{0.08em}{1pt}{1pt}
\multicolumn{10}{@{}l}{\itshape Ours: joint-token}\\
\midrule
\textbf{SynOphsis-B} & PSNR & \underline{18.63} & \underline{18.42} & \underline{17.81} & \underline{18.18} & \underline{18.36} & \underline{17.44} & \underline{17.76} & \underline{18.59} \\
 & SSIM & \underline{0.679} & \underline{0.670} & \underline{0.670} & \underline{0.671} & \underline{0.686} & \underline{0.678} & \underline{0.674} & \underline{0.691} \\
 & D-LPIPS & \underline{13.6} & \underline{13.3} & \underline{15.0} & \underline{13.8} & \textbf{16.1} & \underline{15.7} & \underline{15.5} & \underline{15.5} \\
\midrule
\textbf{SynOphsis-XL} & PSNR & \textbf{19.43} & \textbf{19.88} & \textbf{18.92} & \textbf{19.15} & \textbf{18.47} & \textbf{17.81} & \textbf{18.13} & \textbf{18.72} \\
 & SSIM & \textbf{0.691} & \textbf{0.683} & \textbf{0.679} & \textbf{0.682} & \textbf{0.696} & \textbf{0.685} & \textbf{0.687} & \textbf{0.699} \\
 & D-LPIPS & \textbf{12.3} & \textbf{11.9} & \textbf{12.8} & \textbf{13.1} & \underline{16.4} & 16.8 & \textbf{15.4} & \textbf{15.3} \\
\bottomrule
\end{tabular}
}
\end{table}

%% file: tables/app_cfg_sweep.tex
\begin{table}[t]
\centering
\caption{\textbf{Guidance scale.} SynOphsis-XL sampled unconditionally at four classifier-free guidance scales. FID and KID on 2D OCT, FVD and KID on thin volumes; the DINO-prefixed columns compute the same metrics in our ophthalmic encoder. All are lower-better and KID is $\times 10^{3}$; bold is best in column. Guidance uses the encoding of the empty string as its null condition. The model was trained against this null. The text input is the dataset prompt. $^{\dagger}$Every benchmark number in the paper is at scale $1$. The scale-$1$ row here comes from a separate unconditional draw in half precision, so its values differ from the entries of Table~\ref{tab:uncond_results}.}
\label{tab:app_cfg_sweep}
{\scriptsize
\setlength{\tabcolsep}{4pt}
\renewcommand{\arraystretch}{0.95}
\begin{tabular}{@{}lcccc@{\hspace{0.55em}}cccc@{}}
\toprule
 & \multicolumn{4}{c}{\textit{2D OCT}} & \multicolumn{4}{c}{\textit{3D thin OCT}} \\
\cmidrule(lr){2-5}\cmidrule(l){6-9}
Guidance & FID & DINO-FID & KID & DINO-KID & FVD & DINO-FVD & KID & DINO-KID \\
\midrule
$1.0^{\dagger}$ & \textbf{29.56} & \textbf{1.401} & \textbf{6.21} & \textbf{0.80} & \textbf{36.32} & 1.304 & 91.4 & 0.420 \\
$1.5$ & 30.20 & 1.442 & 6.83 & 0.86 & 36.88 & \textbf{1.268} & 89.3 & 0.362 \\
$2.0$ & 30.75 & 1.485 & 7.29 & 0.88 & 37.20 & 1.404 & \textbf{82.1} & 0.428 \\
$3.0$ & 31.60 & 1.586 & 7.92 & 1.02 & 37.93 & 1.343 & 92.0 & \textbf{0.315} \\
\bottomrule
\end{tabular}
}
\end{table}

%% file: sections_arxiv/tables/xmodal_consistency.tex
\begin{table}[t]
\centering
\caption{\textbf{Agreement between the volume and the en-face image generated
with it.} Averaging each B-scan of a volume along its depth axis gives its
en-face projection. Each generated en-face image is correlated against the
en-face projection of all $100$ generated volumes, and the table
gives the position of the case's own volume in the resulting ranking. A lower
rank is better. The real row repeats the measurement on volumes and en-face images acquired together. This row gives the position that a real acquisition reaches.
Held-out thick OCT, $n{=}100$. Top $10$
is the share of cases whose own volume lands in the first ten. $z$ measures
the mean rank against its chance distribution.}
\label{tab:app_xmodal}
{\footnotesize
\setlength{\tabcolsep}{5pt}
\renewcommand{\arraystretch}{0.9}
\begin{tabular}{@{}llccc@{}}
\toprule
Model & Condition & Median rank & Top $10$ & $z$ \\
\midrule
\emph{Real co-acquired pair} &  & 19.5 & 34\% & 8.76 \\
\midrule
SynOphsis-XL & Mid & 18.0 & 33\% & 9.20 \\
SynOphsis-XL & Span & 17.5 & 36\% & 9.02 \\
SynOphsis-XL & First & 22.0 & 29\% & 7.58 \\
SynOphsis-XL & Last & 20.5 & 36\% & 8.08 \\
SynOphsis-B & Mid & 21.0 & 25\% & 8.10 \\
SynOphsis-B & Span & 21.0 & 26\% & 8.00 \\
SynOphsis-B & First & 24.5 & 29\% & 6.58 \\
SynOphsis-B & Last & 18.5 & 27\% & 6.72 \\
SynOphsis-B w/o $\lambda_{cross}$ & Mid & 23.0 & 22\% & 6.64 \\
SynOphsis-B w/o $\lambda_{cross}$ & Span & 26.0 & 17\% & 6.88 \\
SynOphsis-B w/o $\lambda_{cross}$ & First & 28.0 & 24\% & 5.69 \\
SynOphsis-B w/o $\lambda_{cross}$ & Last & 35.5 & 21\% & 3.61 \\
\midrule
\emph{Chance} &  & 50.5 & 10\% & 0.00 \\
\bottomrule
\end{tabular}
}
\end{table}

%% file: sections_arxiv/tables/app_xmodal_eye.tex
\begin{table}[t]
\centering
\caption{\textbf{Per-eye agreement between the generated en-face image and volume.}
For each en-face image, AUROC takes the fraction of other eyes' volumes that score below the image's own volume. AUROC then averages this fraction over eyes ($0.5$ is chance). R@$k$ is the percentage of en-face images whose own volume ranks within the first $k$.
$\Delta$AUROC is the paired difference from SiT-B Inpaint. SiT-B Inpaint is the stronger 2D-to-3D baseline. The 95\% interval of $\Delta$AUROC comes from 2{,}000 bootstrap resamples of the eyes. The resampling holds the trained models fixed. The acquired row scores volumes and
en-face images acquired together. Of the methods compared, only SynOphsis generates the en-face image and the volume together. SynOphsis is also the only method compared that generates an en-face image from a volume. SiT-B Ctrl conditions on B-scans only (N/A). The $178$ held-out eyes
and how they are ranked are given in the text.}
\label{tab:app_xmodal_eye}
{\footnotesize
\setlength{\tabcolsep}{3.5pt}
\renewcommand{\arraystretch}{0.9}
\begin{tabular}{@{}lcccccc@{}}
\toprule
Model & AUROC [95\% CI] & R@1 & R@3 & R@5 & R@10 & $\Delta$AUROC [95\% CI] \\
\midrule
\emph{Acquired pair (same eye)} & 0.973 $[0.958, 0.986]$ & 79.2\% & 87.1\% & 90.4\% & 96.1\% & -- \\
\midrule
\multicolumn{7}{@{}l}{\itshape Joint generation, Mid condition (three central B-scans given)} \\
\textbf{SynOphsis-XL} & 0.887 $[0.863, 0.910]$ & 36.5\% & 51.1\% & 59.0\% & 70.2\% & -- \\
\textbf{SynOphsis-B} & 0.806 $[0.779, 0.833]$ & 9.6\% & 24.2\% & 37.1\% & 54.5\% & -- \\
SynOphsis-B w/o $\lambda_{cross}$ & 0.640 $[0.596, 0.683]$ & 5.1\% & 11.2\% & 18.5\% & 32.0\% & -- \\
\multicolumn{7}{@{}l}{\itshape Joint generation, no image given} \\
\textbf{SynOphsis-XL} & 0.896 $[0.873, 0.918]$ & 34.3\% & 48.9\% & 64.0\% & 76.4\% & -- \\
\textbf{SynOphsis-B} & 0.756 $[0.719, 0.791]$ & 7.9\% & 23.6\% & 33.1\% & 54.5\% & -- \\
SynOphsis-B w/o $\lambda_{cross}$ & 0.637 $[0.595, 0.677]$ & 3.9\% & 10.1\% & 16.9\% & 30.3\% & -- \\
\multicolumn{7}{@{}l}{\itshape 2D $\to$ 3D, en-face image given} \\
\textbf{SynOphsis-XL} & 0.809 $[0.778, 0.839]$ & 12.9\% & 27.5\% & 38.2\% & 62.4\% & $+0.153$ $[+0.105, +0.196]$ \\
\textbf{SynOphsis-B} & 0.729 $[0.689, 0.768]$ & 8.4\% & 22.5\% & 34.8\% & 52.2\% & $+0.072$ $[+0.019, +0.122]$ \\
SynOphsis-B w/o $\lambda_{cross}$ & 0.658 $[0.615, 0.699]$ & 6.7\% & 15.2\% & 18.5\% & 34.8\% & $+0.002$ $[-0.050, +0.052]$ \\
3D LDM Cross & 0.643 $[0.601, 0.684]$ & 5.1\% & 13.5\% & 24.7\% & 38.2\% & -- \\
SiT-B Inpaint & 0.657 $[0.619, 0.696]$ & 1.7\% & 11.8\% & 19.7\% & 38.2\% & -- \\
SiT-B Ctrl & \multicolumn{5}{c}{N/A} & -- \\
\multicolumn{7}{@{}l}{\itshape 3D $\to$ 2D, volume given} \\
\textbf{SynOphsis-XL} & 0.955 $[0.940, 0.969]$ & 60.1\% & 73.0\% & 78.7\% & 84.8\% & -- \\
\textbf{SynOphsis-B} & 0.888 $[0.865, 0.909]$ & 32.0\% & 47.2\% & 56.2\% & 70.8\% & -- \\
SynOphsis-B w/o $\lambda_{cross}$ & 0.735 $[0.700, 0.768]$ & 7.3\% & 19.7\% & 28.7\% & 42.7\% & -- \\
\midrule
\emph{Chance} & $0.500$ & 2.2\% & 6.7\% & 11.2\% & 22.5\% & -- \\
\bottomrule
\end{tabular}
}
\end{table}

%% file: tables/app_cross2d.tex
\begin{table}[t]
\centering
\caption{\textbf{Generation between 2D modalities, six representative directions per region.}
PSNR (dB) and SSIM are higher for a better image and D-LPIPS is lower. Each score is averaged over four samples per eye and then over the test eyes.
Bold marks the better of the two models where the $95\%$ interval of their paired difference excludes zero.
The average image is the pixelwise mean of $600$ training images of the target camera in the region and ignores the input. The wrong eye scores SynOphsis-B's output against another participant's target image.}
\label{tab:app_cross2d}
{\scriptsize
\setlength{\tabcolsep}{2.6pt}
\begin{tabular*}{\linewidth}{@{\extracolsep{\fill}}llcccccccc@{}}
\toprule
 & & \multicolumn{3}{c}{SynOphsis-B} & \multicolumn{3}{c}{2D LDM} & Average image & Wrong eye \\
\cmidrule(lr){3-5}\cmidrule(lr){6-8}
Given & Target & PSNR & SSIM & D-LPIPS & PSNR & SSIM & D-LPIPS & PSNR & PSNR \\
\midrule
\multicolumn{10}{@{}l}{\itshape Macula} \\
Aurora & Maestro2 & \textbf{26.78} & \textbf{0.905} & \textbf{5.0} & 20.92 & 0.867 & 7.1 & 21.33 & 20.35 \\
Triton & Maestro2 & \textbf{27.38} & \textbf{0.915} & \textbf{4.2} & 21.43 & 0.876 & 6.1 & 20.69 & 18.87 \\
Spectralis IR & Maestro2 & \textbf{23.25} & \textbf{0.865} & \textbf{6.9} & 19.82 & 0.852 & 8.8 & 20.64 & 19.11 \\
Eidon IR & Eidon CFP & \textbf{19.69} & \textbf{0.537} & \textbf{7.2} & 17.70 & 0.504 & 9.1 & 19.07 & 17.23 \\
Maestro2 & Cirrus IR & \textbf{17.22} & \textbf{0.502} & \textbf{9.6} & 15.29 & 0.445 & 11.6 & 17.78 & 15.85 \\
Spectralis IR & Cirrus IR & \textbf{17.22} & \textbf{0.544} & \textbf{8.8} & 15.72 & 0.479 & 10.3 & 17.89 & 15.93 \\
\addlinespace[2pt]
\multicolumn{10}{@{}l}{\itshape Optic disc} \\
Aurora & Maestro2 & \textbf{24.09} & \textbf{0.880} & \textbf{5.3} & 20.38 & 0.837 & 6.9 & 20.83 & 18.71 \\
Triton & Maestro2 & \textbf{24.43} & \textbf{0.894} & \textbf{4.1} & 20.49 & 0.853 & 6.0 & 20.31 & 17.76 \\
Spectralis IR & Maestro2 & \textbf{21.25} & \textbf{0.852} & \textbf{6.6} & 19.69 & 0.840 & 7.6 & 20.38 & 17.91 \\
Cirrus IR & Eidon CFP & \textbf{18.52} & \textbf{0.531} & \textbf{7.6} & 16.97 & 0.481 & 8.6 & 17.99 & 15.83 \\
Maestro2 & Cirrus IR & \textbf{17.66} & \textbf{0.578} & \textbf{8.5} & 15.94 & 0.512 & 10.1 & 17.03 & 14.81 \\
Spectralis IR & Cirrus IR & \textbf{17.49} & \textbf{0.590} & \textbf{8.8} & 16.05 & 0.523 & 10.1 & 16.94 & 14.59 \\
\bottomrule
\end{tabular*}
}
\end{table}

%% file: tables/app_cross2d_multi.tex
\begin{table}[t]
\centering
\caption{\textbf{Generating several images in one pass, and giving SynOphsis-B more images.} (a) From one Aurora image, SynOphsis-B generates four images of the same eye in one pass. Each cell is the score of the one-pass image minus the score of the same image generated alone, so a positive PSNR difference and a negative D-LPIPS difference favor the one pass. (b) The PSNR gain on Maestro2 as the given images of the eye grow from 1 to 4 and from 3 to 4. The gain from 1 to 4 is also split by whether the first given image is IR or CFP. Brackets are $95\%$ bootstrap intervals over participants.}
\label{tab:app_cross2d_multi}
{\scriptsize
\setlength{\tabcolsep}{4pt}
\begin{tabular}{@{}llcc@{}}
\multicolumn{4}{@{}l}{\textbf{(a)} Four images in one pass, minus each image generated alone} \\
\toprule
Region & Generated image & PSNR difference (dB) & D-LPIPS difference \\
\midrule
Macula, 110 eyes & Maestro2 & $+$0.10 [$-$0.06, $+$0.25] & $-$0.08 [$-$0.21, $+$0.05] \\
 & Eidon CFP & $+$0.04 [$-$0.03, $+$0.11] & $-$0.01 [$-$0.18, $+$0.16] \\
 & Cirrus IR & $+$0.05 [$-$0.08, $+$0.17] & $+$0.05 [$-$0.28, $+$0.35] \\
 & Spectralis IR & $+$0.02 [$-$0.07, $+$0.10] & $-$0.17 [$-$0.45, $+$0.11] \\
\addlinespace
Optic disc, 107 eyes & Maestro2 & $+$0.14 [$-$0.08, $+$0.38] & $-$0.17 [$-$0.31, $-$0.02] \\
 & Eidon CFP & $+$0.09 [0.00, $+$0.18] & 0.00 [$-$0.17, $+$0.18] \\
 & Cirrus IR & $-$0.04 [$-$0.24, $+$0.16] & $+$0.24 [$-$0.07, $+$0.55] \\
 & Spectralis IR & 0.00 [$-$0.13, $+$0.13] & $-$0.02 [$-$0.24, $+$0.22] \\
\bottomrule
\end{tabular}

\medskip

\begin{tabular}{@{}llcc@{}}
\multicolumn{4}{@{}l}{\textbf{(b)} More given images, with Maestro2 as the generated image} \\
\toprule
Region & Given images & Eyes & PSNR gain (dB) \\
\midrule
Macula & from 1 to 4 & 110 & $+$1.92 [$+$1.25, $+$2.63] \\
 & from 1 to 4, IR first & 56 & $+$3.61 [$+$2.65, $+$4.59] \\
 & from 1 to 4, CFP first & 54 & $+$0.16 [$-$0.44, $+$0.76] \\
 & from 3 to 4 & 110 & $+$0.02 [$-$0.37, $+$0.41] \\
\addlinespace
Optic disc & from 1 to 4 & 106 & $+$2.22 [$+$1.57, $+$2.85] \\
 & from 1 to 4, IR first & 42 & $+$3.53 [$+$2.46, $+$4.58] \\
 & from 1 to 4, CFP first & 64 & $+$1.35 [$+$0.57, $+$2.17] \\
 & from 3 to 4 & 106 & 0.00 [$-$0.39, $+$0.37] \\
\bottomrule
\end{tabular}
}
\end{table}

%% file: tables/latency.tex
\begin{table}[t]
\centering
\caption{\textbf{Generation time.} End-to-end seconds for one sample, mean of 30 repetitions at 100 sampling steps. For our models, the volume columns include decoding the paired en-face image. The baselines do not produce this image, and its decode takes $0.0084$~s. Each model is timed at the settings that its evaluation used. Our models therefore sample with SDE Euler-Maruyama, and the latent diffusion baselines sample with DDIM. Both samplers use one network evaluation per step. $^{\ast}$The same backbone with the joint tokens removed.}
\label{tab:latency}
{\small
\setlength{\tabcolsep}{5pt}
\begin{tabular}{@{}lccc@{\hspace{0.55em}}ccc@{}}
\toprule
 & \multicolumn{3}{c}{\textit{H100}} & \multicolumn{3}{c}{\textit{RTX A4000}} \\
\cmidrule(lr){2-4}\cmidrule(l){5-7}
Model & 2D & Thin & Thick & 2D & Thin & Thick \\
\midrule
2D LDM & 2.38 & -- & -- & 4.69 & -- & -- \\
3D LDM & -- & 2.99 & 3.44 & -- & 9.61 & 10.86 \\
SiT-B$^{\ast}$ & 0.63 & 1.60 & 1.89 & 1.49 & 6.87 & 8.30 \\
\textbf{SynOphsis-B} & 0.64 & 1.48 & 1.74 & 1.25 & 6.44 & 7.71 \\
SiT-XL$^{\ast}$ & 1.39 & 5.81 & 6.18 & 3.00 & 26.96 & 28.28 \\
\textbf{SynOphsis-XL} & 1.37 & 5.35 & 5.61 & 2.67 & 25.63 & 26.90 \\
SiT-B Ctrl & -- & 4.70 & 4.97 & -- & 16.38 & 17.80 \\
SiT-B Inpaint & -- & 2.89 & 3.16 & -- & 10.04 & 11.47 \\
\bottomrule
\end{tabular}
}
\end{table}

%% file: sections_arxiv/statements.tex
\section*{Use of generative AI}
\addcontentsline{toc}{section}{\protect\numberline{}Use of generative AI}

We used generative AI tools to draft and edit parts of this paper, including
Appendix~\ref{sec:app_xmodal}, and to shorten and edit the main text for
readability. We used them to design the paired-view ranking measurement that
appendix reports, and to write the code that computed its ranks from the generated
volumes and their en-face projections. We also used them to write the code that formats the
evaluation outputs into the result tables in this paper. We used them to search
for related work and to check each bibliography entry against its publisher
record, and we read every entry we kept. We used AI
coding assistants while implementing the model, for autocompletion and for
individual modules, and we reviewed and tested what they produced. We did not use them to generate synthetic datasets, to
formulate or prove mathematical claims, or to design the model, the training
objective or the training procedure. We have
reviewed all AI-assisted work, and we take responsibility for the final content of
this paper, including every claim, number and artifact in it.